\documentclass[10pt,twocolumn,letterpaper]{article}

\usepackage[pagenumbers]{wacv} 

\usepackage{algorithm}
\usepackage{tcolorbox}
\tcbuselibrary{skins,breakable}

\definecolor{wacvblue}{rgb}{0.21,0.49,0.74}
\usepackage[pagebackref,breaklinks,colorlinks,allcolors=wacvblue]{hyperref}
\usepackage[normalem]{ulem}
\def\wacvPaperID{765} 
\def\confName{WACV}
\def\confYear{2027}

\title{ProMoA-VPO: Progressive Multi-Objective Alignment \\for Video Prompt Optimization}

\author{Ji-Hye Oh$^{\dagger}$\\
Korea University\\
{\tt\small meeeo\_@korea.ac.kr}
\and
Hyun Jung Lee$^{\dagger}$\\
Korea University\\
{\tt\small hyulee@korea.ac.kr}
\and
Eunjung Jo$^{\dagger}$\\
Korea University\\
{\tt\small jeju1993do@korea.ac.kr}
\and
Tae-Eui Kam$^{*}$\\
Korea University\\
{\tt\small kamte@korea.ac.kr}
}

\begin{document}
\addtocontents{toc}{\protect\setcounter{tocdepth}{-1}}
\maketitle
\begingroup
\renewcommand{\thefootnote}{\fnsymbol{footnote}}
\footnotetext[2]{These authors contributed equally.}
\footnotetext[1]{Corresponding author.}
\endgroup
\raggedbottom


\begin{abstract}
Recent Text-to-Video (T2V) models are highly prompt-sensitive, motivating video prompt optimization. 
However, video prompt optimization is inherently multi-objective, because optimizing a prompt for one quality dimension can degrade performance on another.
Existing methods follow a two-phase pipeline of supervised fine-tuning (SFT) and preference-based alignment, yet neither phase is designed for this multi-objective structure. The SFT phase applies a uniform refinement instruction to every prompt, making it difficult to explore diverse refinement directions for different quality dimensions. The alignment phase then optimizes all objectives in a single-stage, where objectives with stronger signals bias updates, increasing the risk of reward hacking. To address this, we propose \textbf{Progressive Multi-Objective Alignment for Video Prompt Optimization (ProMoA-VPO)}, which redesigns both phases for multi-objective prompt refinement. In the SFT phase, \textbf{Context-aware Dynamic Instruction} conditions instruction generation on the original prompt and a target quality objective, broadening the prompt search space along multiple quality dimensions. In the alignment phase, \textbf{ProMoA} decomposes alignment into progressive stages over objective groups, re-anchoring each stage to the previously aligned policy to incorporate new objectives while stabilizing improvements accumulated in earlier stages. 
Extensive experiments across multiple T2V backbones demonstrate that \textbf{ProMoA-VPO} achieves more balanced quality improvements than existing baselines, is preferred in human evaluations, and generalizes to unseen backbones in zero-shot settings. The project page can be found \href{https://lunyy.github.io/ProMoA-VPO/}{here}.
\end{abstract}
    
\section{Introduction}
\label{sec:intro}
The quality of videos generated by Text-to-Video (T2V) models~\cite{videocrafter, opensora, cogvideox, kara2025shotadapter} varies dramatically depending on the input prompt~\cite{gao2025devil}. Even under a fixed generation backbone, minor variations in prompt structure or semantic specificity can lead to substantial differences in video quality~\cite{sensitive}, including consistency, dynamic degree, and perceptual aesthetics.
Since generating prompts that reliably elicit high-quality outputs requires knowing how to phrase prompts in ways that align with the model's preferences, it is often difficult for users to craft such prompts consistently~\cite{hunyuanvideo,wan2025wan}.
This challenge has motivated the task of \emph{video prompt optimization}, which automatically refines under-specified user prompts into model-preferred prompts that yield higher-quality videos.

To achieve this goal, recent approaches~\cite{prompt-a-video,vpo} generally follow a two-phase pipeline.
A supervised fine-tuning (SFT) dataset is constructed to train a large language model (LLM) to perform initial prompt refinement.
The model is then aligned using methods such as Direct Preference Optimization (DPO)~\cite{DPO} with preference signals from reward models that evaluate multiple video-quality aspects. However, such alignment does not explicitly model trade-offs among these objectives, where improving one aspect may degrade another~\cite{videoscore,vbench,mjbench}.
These trade-offs must be carefully managed to approximate the Pareto-front~\cite{pareto_optimal1,pareto_optimal2}.
We therefore reformulate video prompt optimization as a multi-objective alignment (MOA) problem.
From this perspective, existing two-phase pipelines make phase-specific assumptions that are misaligned with this formulation, leading to limitations in both the SFT and alignment phases.

At the SFT dataset construction phase, existing methods~\cite{prompt-a-video,vpo} apply a uniform refinement instruction across prompts, assuming that a single refinement strategy can sufficiently support learning across diverse target objectives.
By collapsing distinct objectives into one instruction, this limits objective-specific exploration of the prompt search space and may confine the learned policy to a narrow region of the prompt manifold, thereby limiting balanced optimization in subsequent alignment~\cite{need_search_space_and_pareto, need_search_space_and_pareto2}.

\begin{figure*}[!h]
  \centering
  \includegraphics[width=0.9\textwidth]{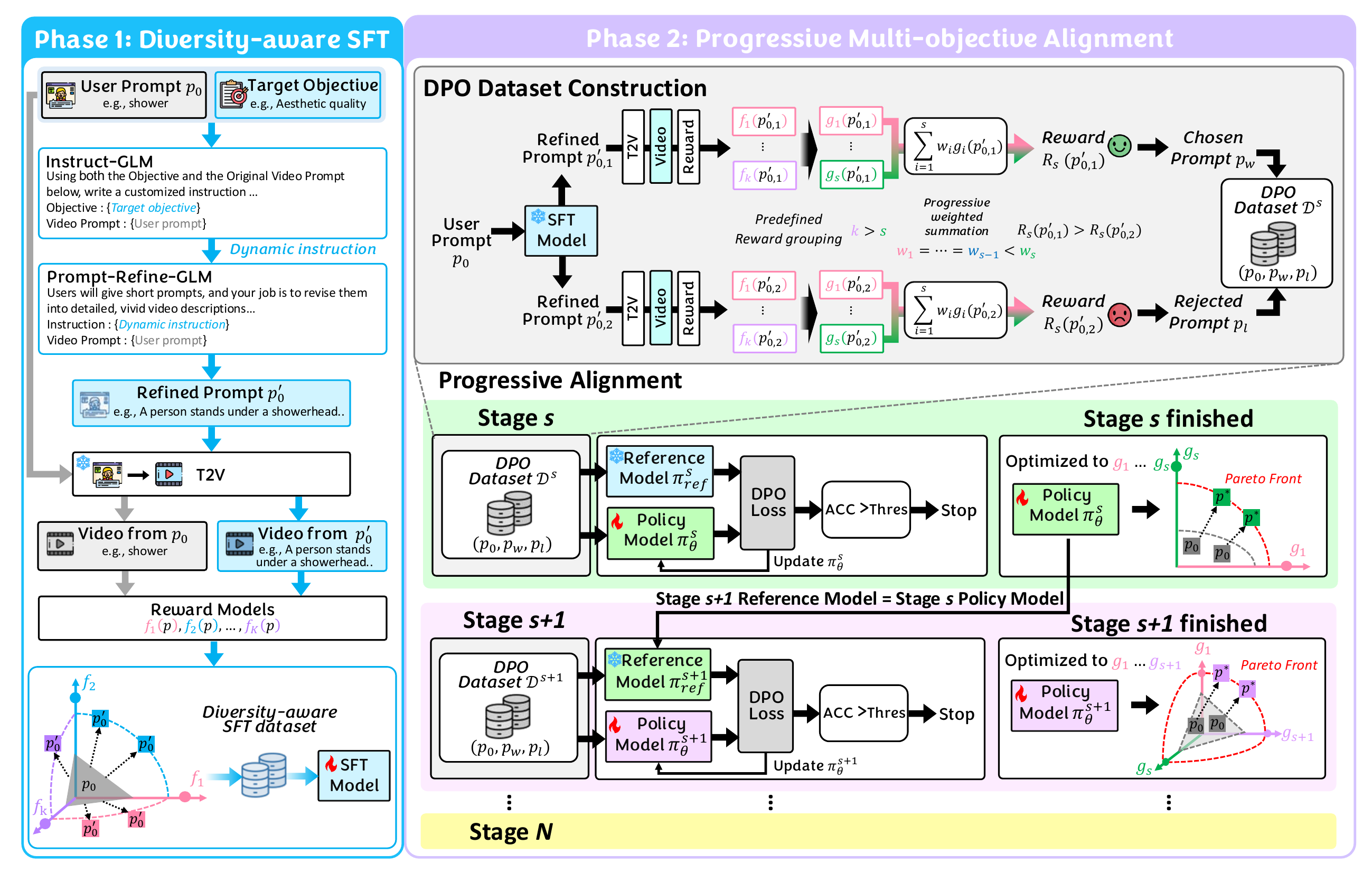}
  \caption{Overview of ProMoA‑VPO. Phase 1: Construct a Diversity-aware SFT dataset using context-aware dynamic instructions to expand the prompt search space. Phase 2: Conduct ProMoA, proceeding in stages from $1$ to $N$, to optimize user prompts into model-preferred prompts whose video rewards lie on the Pareto-front.}
  \label{fig:overview}
\end{figure*}

In the alignment phase, existing methods~\cite{prompt-a-video,vpo} update the policy by optimizing all quality objectives simultaneously in a single-stage.
Because these objectives are competing rather than aligned, single-stage alignment becomes vulnerable to gradient interference and objective dominance~\cite{li2023videogen, lu2026uncovering,gao2023scaling,liu2021conflict,navon2022multi}, resulting in imbalanced improvements across quality dimensions.
This imbalance can further increase the risk of reward hacking, where the model over-optimizes objectives with larger or more stable gains while neglecting more challenging ones~\cite{ichihara2025mo}, ultimately degrading overall video quality.

To address these limitations, we propose \textbf{Progressive Multi-Objective Alignment for Video Prompt Optimization (ProMoA-VPO)}, a unified framework that redesigns both SFT data construction and preference alignment to explicitly account for the multi-objective structure of prompt refinement. For SFT data construction, we introduce \textbf{Context-aware Dynamic Instruction}, which generates diverse dynamic instructions by jointly conditioning on the original prompt and a target quality objective. This objective-aware conditioning preserves the original semantic intent while inducing objective-specific refinements, expanding the prompt search space and enabling trade-off exploration prior to alignment. For preference alignment, we present \textbf{ProMoA}, a progressive stage-wise MOA strategy. Instead of optimizing all objectives simultaneously in a single-stage, ProMoA decomposes the complex MOA problem into tractable sub-problems via objective grouping and progressive incorporation of quality dimensions~\cite{progressive1, progressive2, progressive3, progressive4, progressive5}.
At each stage, the policy from the previous stage is used as the reference model for the next stage, encouraging improvements on newly introduced objectives while preserving previously aligned behaviors.
Such preservation is important for video prompt optimization because improving one quality dimension can otherwise degrade earlier gains when later stages focus on different objectives.
This stage-wise progressive mechanism mitigates interference across competing objectives and promotes stable convergence toward Pareto-balanced prompt optimization.
Extensive experiments across multiple T2V backbones and out-of-distribution benchmarks, including human and zero-shot evaluations, demonstrate that ProMoA-VPO achieves more balanced improvements across quality dimensions than existing baselines.

\section{Related Work}

\subsection{Video Prompt Optimization}
Video prompt optimization aims to improve video quality by refining user prompts.
Recent approaches~\cite{prompt-a-video,vpo} proceed in two phases, starting with SFT dataset construction and then performing preference-based alignment. 
Prompt-A-Video~\cite{prompt-a-video} constructs an SFT dataset using a uniform refinement instruction and trains an LLM on this dataset to generate candidate prompts.
These candidates are evaluated with multiple video quality reward models~\cite{lion,videoscore,mps}. The resulting signals are aggregated into a single scalar score, and the LLM is optimized using DPO.
VPO~\cite{vpo} similarly employs a uniform refinement instruction and leverages LLM-as-Judge to assess prompts before applying DPO alignment, where multiple video quality metrics are integrated into a single scalar reward through VisionReward~\cite{visionreward}.
However, both methods rely on a uniform SFT instruction and a single-stage alignment that optimizes all objectives jointly, leaving the multi-objective structure of video prompt optimization unaddressed.

\subsection{Multi-Objective Alignment}
Preference-based alignment methods, including reinforcement learning from human feedback (RLHF)~\cite{kaufmann2025a} and DPO~\cite{DPO}, have been widely adopted to optimize generative models using reward signals derived from learned preference models. 
Extending these frameworks to settings with multiple evaluation criteria has led to the study of MOA, where balanced optimization across diverse objectives is required.
Existing MOA approaches typically rely on scalarization strategies that aggregate multiple rewards into a single objective. For instance, MODPO~\cite{modpo} employs fixed weights to combine reward signals, while AMoPO~\cite{amopo} introduces adaptive weighting. However, both methods follow a simultaneous alignment paradigm in which all objectives are optimized jointly in a single-stage. This limitation is amplified in video generation, where quality objectives often differ in magnitude and may induce conflicting gradients~\cite{many_objectives1,many_objectives2,many_objectives3}, making balanced optimization particularly challenging. In video prompt optimization, temporally coupled quality dimensions introduce trade-offs that general single-stage based MOA methods do not explicitly address, leaving tailored MOA strategies underexplored.

\section{Method}
\label{sec:method}

\subsection{Problem Formulation}
We formulate video prompt optimization as learning a prompt refinement policy under multiple video quality objectives.
Let $\mathcal{K} = \{1, \ldots, K\}$ denote the set of objectives. 
We consider $K$ distinct video quality objectives, each associated with a scalar reward function $f_k: \mathcal{P} \rightarrow \mathbb{R}$, defined as:
\begin{equation}
f_k(p) := q_k(\mathcal{M}(p)) \quad \text{for } k \in \mathcal{K},
\end{equation}
where each $q_k$ is a reward model that evaluates the $k$-th aspect of video quality.
We define the multi-objective reward function $\mathbf{F}: \mathcal{P} \rightarrow \mathbb{R}^K$ as the concatenation of these $K$ scalar reward functions:
\begin{equation}
\mathbf{F}(p) = \left( f_1(p), f_2(p), \ldots, f_K(p) \right).
\end{equation}
Our goal is to learn an LLM policy $\pi_\theta$ that refines a user prompt $p_0$ into an optimized prompt $p^* \sim \pi_\theta(\cdot \mid p_0)$ such that $\mathbf{F}(p^*)$ lies on the Pareto-front (PF):
\begin{equation}
\text{PF} = \left\{ \mathbf{F}(p^*) \mid p^* \in \mathcal{P},\ \not\exists\, p \in \mathcal{P} \text{ such that } \mathbf{F}(p) \succ \mathbf{F}(p^*) \right\},
\end{equation}
where $\mathbf{F}(p) \succ \mathbf{F}(p^*)$ denotes Pareto dominance, meaning that $p$ is no worse than $p^*$ in all objectives and strictly better in at least one. To discover Pareto-optimal prompts under a multi-objective setting, our framework consists of two phases: (1) constructing a Diversity-aware SFT dataset that expands the prompt search space, and (2) performing ProMoA to guide the model toward balanced improvements across diverse and potentially conflicting objectives, as shown in Fig.~\ref{fig:overview}.

\subsection{Diversity-aware SFT Construction}
To broaden the prompt search space for Pareto-oriented MOA, we construct $\mathcal{D}_{\text{SFT}}$ using the proposed context-aware dynamic instructions. Unlike prior video prompt optimization methods that use a uniform refinement instruction during SFT~\cite{prompt-a-video,vpo}, our strategy conditions each instruction on both the user prompt and the description of a randomly sampled target objective from $\mathcal{K}$. Specifically, an instruction-generation GLM (Instruct-GLM) produces a dynamic instruction $I$ that guides refinement toward the sampled objective while preserving the semantic intent of the prompt, and a second GLM (Prompt-Refine-GLM) uses $I$ to refine the original prompt into $p_0'$. By randomizing the target objective across samples, the resulting SFT data encourages diverse objective-specific refinements, thereby broadening the prompt search space for subsequent MOA.





Through this joint conditioning mechanism, the SFT phase enables structured exploration across multiple quality dimensions, providing broader coverage of the solution space required to approximate the Pareto-front in subsequent MOA. Detailed templates are provided in Appendix A.2.
To ensure that the Diversity-aware SFT dataset contains only meaningful improvements, we retain samples that outperform the original prompt and are near the empirical Pareto-front. Detailed procedures are in Appendix A.3.

\subsection{Multi-Objective Alignment}


We then proceed to the alignment phase, where we optimize the LLM policy $\pi_\theta$ to refine user prompts into model-preferred prompts whose resulting video rewards lie on the Pareto-front. Directly optimizing all evaluation criteria as independent objectives results in a many-objective alignment problem~\cite{many_objective_optimizaiton}, which can make optimization unstable and inefficient. To address this, ProMoA first groups objectives according to their statistical correlations, optimizing positively correlated criteria together while separating objectives that exhibit trade-offs, with details provided in Appendix B.1. Based on this grouped objective structure, ProMoA adopts a divide-and-conquer paradigm~\cite{progressive1, progressive2, progressive3, progressive4, progressive5} and progressively aligns the model across objective groups in multiple stages.
Specifically, given $N$ objective groups, ProMoA performs alignment over $N$ stages, progressively incorporating one additional objective group at each stage. At each stage \( s \in \{1, \ldots, N\} \), the staged reward function $\mathbf{G}_{[s]}$ is defined to include both the newly introduced objective group and all previously considered groups as follows:
\begin{align}
\mathbf{G}_{[s]}(p) = \left( g_1(p), \ldots, g_{s}(p) \right),
\label{eq:staged_reward_func}
\end{align}
where $g_i$ denotes the grouped reward function introduced at previous stages $i$ with \( i \in \{1, \ldots, s\} \). 
At stage $s$, we assign a relatively higher weight to the newly introduced objective group to prioritize its effective learning, i.e., $w_1 = \cdots = w_{s-1} < w_s$. Given the weight vector $\mathbf{w}_{[s]} = (w_1, \ldots, w_s) \in \mathbb{R}^s$, the staged reward is defined as
\begin{align}
R_{[s]}(p) &= \mathbf{w}_{[s]}^\top \mathbf{G}_{[s]}(p)
= \sum_{i=1}^{s} w_i g_i(p).
\label{eq:weighted_sum}
\end{align}
This aggregated reward function $R_{[s]}$ is then utilized to construct the training dataset for DPO at each stage. For a given prompt pair, $p_w$ is preferred over $p_l$ when $R_{[s]}(p_w) > R_{[s]}(p_l)$.
Using this constructed dataset, we perform DPO at each alignment stage by minimizing the following loss: 

\begin{align}
\mathcal{L}_{\text{DPO}}^{(s)}(\theta)
&= -\mathbb{E}_{\substack{(p_0, p_w, p_l) \\ \sim \mathcal{D}^{(s)}}}
\Bigg[
\log \sigma\Bigg(
\beta \log \frac{\pi_\theta(p_w \mid p_0)}{\pi_{\text{ref}}^{(s)}(p_w \mid p_0)} \notag \\
&\qquad\qquad\qquad
- \beta \log \frac{\pi_\theta(p_l \mid p_0)}{\pi_{\text{ref}}^{(s)}(p_l \mid p_0)}
\Bigg)
\Bigg],
\label{eq:dpo}
\end{align}


\begin{table*}[h]
\centering
\footnotesize
\setlength{\tabcolsep}{3pt}
\renewcommand{\arraystretch}{1.05}
\begin{tabular}{l|cccc|cc|cccc|cc}
\hline
\textbf{Method}
& \multicolumn{6}{c|}{\textbf{WebVid}}
& \multicolumn{6}{c}{\textbf{VBench}} \\
\cline{2-7} \cline{8-13}
& \multicolumn{4}{c|}{\textbf{Video quality}}
& \multicolumn{2}{c|}{\textbf{Pareto front}}
& \multicolumn{4}{c|}{\textbf{Video quality}}
& \multicolumn{2}{c}{\textbf{Pareto front}} \\
\cline{2-7} \cline{8-13}
& \textbf{C} & \textbf{D} & \textbf{Q} & \textbf{Avg$\uparrow$}
& \textbf{HV$\uparrow$} & \textbf{R2$\downarrow$}
& \textbf{C} & \textbf{D} & \textbf{Q} & \textbf{Avg$\uparrow$}
& \textbf{HV$\uparrow$} & \textbf{R2$\downarrow$} \\
\hline

\multicolumn{13}{l}{\textit{\textbf{CogVideoX-2B}}} \\
\hline
LLaMA-3-8B
& 0.9301 & \underline{0.4934} & 0.5693 & 0.6643 & \underline{0.7215} & \underline{0.8280}
& 0.9239 & \underline{0.5129} & 0.5548 & 0.6639 & \textbf{0.7312} & \underline{0.8356} \\
Prompt-A-Video
& \underline{0.9488} & 0.4119 & \textbf{0.6101} & \underline{0.6569} & 0.7080 & 0.8379
& \textbf{0.9563} & 0.3384 & \textbf{0.6527} & 0.6491 & 0.7280 & \textbf{0.8070} \\
VPO
& \textbf{0.9498} & 0.3929 & \underline{0.6023} & 0.6483 & 0.7120 & 0.8530
& {0.9392} & 0.5114 & {0.5721} & \underline{0.6742} & \underline{0.7299} & 0.8480 \\
\hline
Ours
& 0.9357 & \textbf{0.5650} & 0.5711 & \textbf{0.6906} & \textbf{0.7447} & \textbf{0.8055}
& \underline{0.9425} & \textbf{0.6320} & \underline{0.5873} & \textbf{0.7206} & 0.7280 & 0.8470 \\
\hline

\multicolumn{13}{l}{\textit{\textbf{CogVideoX-5B}}} \\
\hline
LLaMA-3-8B
& 0.9349 & \underline{0.3578} & 0.5302 & 0.6076 & \underline{0.7242} & 0.8685
& 0.9381 & \underline{0.4439} & 0.5254 & 0.6358 & 0.7117 & 0.8886 \\
Prompt-A-Video
& \textbf{0.9650} & 0.2821 & \textbf{0.6230} & \underline{0.6234} & 0.7168 & \underline{0.8563}
& \textbf{0.9612} & 0.3429 & \textbf{0.6558} & \underline{0.6533} & \underline{0.7541} & \underline{0.7374} \\
VPO
& \underline{0.9503} & 0.3181 & 0.5756 & 0.6147 & 0.7067 & 0.8862
& \underline{0.9492} & 0.3241 & 0.5745 & 0.6159 & 0.7513 & 0.7718 \\
\hline
Ours
& 0.9372 & \textbf{0.4653} & \underline{0.5877} & \textbf{0.6634} & \textbf{0.7341} & \textbf{0.8059}
& 0.9405 & \textbf{0.5582} & \underline{0.5754} & \textbf{0.6913} & \textbf{0.7798} & \textbf{0.6661} \\
\hline

\multicolumn{13}{l}{\textit{\textbf{Open-Sora}}} \\
\hline
LLaMA-3-8B
& 0.9363 & \underline{0.1501} & \underline{0.5562} & \underline{0.5475} & \underline{0.5782} & \underline{1.1558}
& \underline{0.9329} & \underline{0.1676} & 0.5360 & 0.5455 & 0.5257 & 1.2618 \\
Prompt-A-Video
& \textbf{0.9495} & 0.1359 & 0.5469 & 0.5441 & 0.5403 & 1.1907
& \textbf{0.9472} & 0.1614 & \textbf{0.5820} & \underline{0.5635} & \underline{0.6076} & \underline{1.0364} \\
\hline
Ours
& \underline{0.9417} & \textbf{0.2615} & \textbf{0.5846} & \textbf{0.5959} & \textbf{0.6037} & \textbf{1.0398}
& 0.9305 & \textbf{0.3059} & \underline{0.5643} & \textbf{0.6002} & \textbf{0.6554} & \textbf{1.0038} \\
\hline
\end{tabular}

\caption{Comparison of video quality and Pareto-related metrics on WebVid and VBench datasets across different video prompt optimization methods. Best results are in \textbf{bold}, second best are \underline{underlined}. Detailed results for each metric are provided in Appendix D.1.}
\label{tab:vpo_table}
\end{table*}

\noindent where $\pi_{\text{ref}}^{(s)}$ denotes the LLM policy trained at the previous stage, $\beta$ is a temperature parameter, and $\sigma$ represents the sigmoid function.
During stage- and group-wise optimization, the policy obtained at each stage is promoted to the reference model for the next stage. This progressive re-anchoring preserves performance on previously optimized objectives while allowing newly introduced objectives to be emphasized in subsequent updates. 
In contrast, existing approaches that perform single-stage alignment using a scalarized aggregation of all objectives can induce gradient dominance, where objectives with larger magnitudes or more stable gradients disproportionately influence parameter updates~\cite{gao2023scaling,liu2021conflict,navon2022multi}.
Under conflicting gradients, such simultaneous optimization may bias learning toward objectives that are easier to improve, increasing the risk of reward hacking, and detailed analysis is provided in Appendix K. 
By incrementally incorporating objective groups rather than optimizing all objectives at once, our framework alleviates gradient interference and moderates objective dominance. This progressive strategy enables more balanced parameter updates and facilitates stable convergence toward Pareto-optimal solutions.

Moreover, since each stage is trained on different win-loss pairs, the training dynamics may vary across stages. To prevent overfitting to newly introduced objectives while retaining previously acquired gains, we use pairwise accuracy as an early stopping criterion. This metric measures whether the model ranks the chosen prompt above the rejected one:
\begin{equation}
\begin{aligned}
\mathrm{Acc}^{(s)} =
\frac{1}{|\mathcal{D}^{(s)}|}
\!\!\!\!\!\!\!\!\!\sum\limits_{\substack{(p_0, p_w, p_l)\in \mathcal{D}^{(s)}}}
\!\!\!\!\!\!\!\!\!\!\!\!
\mathbb{1}\left[
\log \pi_\theta(p_w \mid p_0) > \log \pi_\theta(p_l \mid p_0)
\right],
\end{aligned}
\label{eq:acc}
\end{equation}
where $\mathbb{1}$ denotes the indicator function. This lightweight criterion directly monitors preference consistency during DPO training and supports stable stage-wise alignment throughout progression. Pseudocode for the overall method is provided in Appendix B.2.

\begin{table*}[t]
\centering
\setlength{\tabcolsep}{3pt}
\renewcommand{\arraystretch}{1.05}
\footnotesize
\begin{tabular}{l|cccc|cc|cccc|cc}
\hline
\textbf{Method}
& \multicolumn{6}{c|}{\textbf{WebVid}}
& \multicolumn{6}{c}{\textbf{VBench}} \\

\cline{2-7} \cline{8-13}

& \multicolumn{4}{c|}{\textbf{Video quality}}
& \multicolumn{2}{c|}{\textbf{Pareto front}}
& \multicolumn{4}{c|}{\textbf{Video quality}}
& \multicolumn{2}{c}{\textbf{Pareto front}} \\

\cline{2-7} \cline{8-13}

& \textbf{C} & \textbf{D} & \textbf{Q} & \textbf{Avg$\uparrow$}
& \textbf{HV$\uparrow$} & \textbf{R2$\downarrow$}
& \textbf{C} & \textbf{D} & \textbf{Q} & \textbf{Avg$\uparrow$}
& \textbf{HV$\uparrow$} & \textbf{R2$\downarrow$} \\

\hline
\multicolumn{13}{l}{\textit{\textbf{CogVideoX-2B}}} \\
\hline

Original
& \underline{0.9505} & \textbf{0.4713} & 0.5737 & \textbf{0.6652} & 0.7163 & \underline{0.8206}
& 0.9382 & \textbf{0.5445} & 0.5377 & 0.6734 & 0.6761 & 0.9362 \\

Prompt-A-Video
& 0.9475 & \underline{0.4639} & 0.5662 & 0.6592 & \underline{0.7178} & 0.8672
& 0.9357 & 0.5231 & \underline{0.5629} & \underline{0.6739} & \underline{0.6952} & \textbf{0.8752} \\

VPO
& 0.9465 & 0.4402 & \underline{0.5778} & 0.6548 & 0.7172 & 0.8374
& \underline{0.9509} & 0.4529 & \textbf{0.5718} & 0.6585 & 0.6921 & \underline{0.8820} \\

\hline
Ours
& \textbf{0.9539} & 0.4601 & \textbf{0.5791} & \underline{0.6642} & \textbf{0.7336} & \textbf{0.8189}
& \textbf{0.9537} & \underline{0.5418} & 0.5616 & \textbf{0.6857} & \textbf{0.7035} & 0.9262 \\

\hline
\multicolumn{13}{l}{\textit{\textbf{CogVideoX-5B}}} \\
\hline

Original
& \underline{0.9550} & 0.3381 & \textbf{0.5697} & \underline{0.6209} & \textbf{0.7235} & 0.8802
& \underline{0.9513} & \underline{0.4016} & \textbf{0.5647} & \underline{0.6392} & \textbf{0.7190} & \textbf{0.8769} \\

Prompt-A-Video
& 0.9490 & \underline{0.3653} & 0.5443 & 0.6195 & 0.6944 & 0.8862
& 0.9474 & 0.3382 & 0.5316 & 0.6057 & 0.6637 & 0.9615 \\

VPO
& \textbf{0.9572} & 0.3080 & 0.5483 & 0.6045 & 0.7064 & \underline{0.8675}
& \textbf{0.9569} & 0.3188 & \underline{0.5440} & 0.6066 & 0.6836 & \underline{0.9515} \\

\hline
Ours
& 0.9546 & \textbf{0.3673} & \underline{0.5486} & \textbf{0.6235} & \underline{0.7213} & \textbf{0.8594}
& 0.9419 & \textbf{0.4857} & 0.5315 & \textbf{0.6530} & \underline{0.6896} & 0.9648 \\

\hline
\multicolumn{13}{l}{\textit{\textbf{Open-Sora}}} \\
\hline

Original
& \underline{0.9348} & \underline{0.2265} & \textbf{0.5478} & \textbf{0.5697} & \underline{0.5776} & \underline{1.1330}
& 0.9084 & \textbf{0.3604} & \underline{0.5149} & \textbf{0.5946} & \underline{0.5987} & \underline{1.0871} \\

Prompt-A-Video
& \textbf{0.9444} & 0.1508 & 0.5399 & 0.5450 & 0.5389 & 1.1861
& \textbf{0.9378} & 0.2282 & \textbf{0.5232} & 0.5631 & 0.5426 & 1.1991 \\

\hline
Ours
& 0.9274 & \textbf{0.2287} & \underline{0.5429} & \underline{0.5663} & \textbf{0.5885} & \textbf{1.0494}
& \underline{0.9086} & \underline{0.3225} & 0.5131 & \underline{0.5814} & \textbf{0.6303} & \textbf{1.0333} \\

\hline
\end{tabular}

\caption{Comparison of video quality and Pareto-related metrics on WebVid and VBench datasets using prompts refined by each method's SFT model. Detailed results for each metric are provided in Appendix C.2.}
\label{tab:sft_table}
\end{table*}
\begin{figure}[h!]
    \centering
    \includegraphics[width=0.9\linewidth]{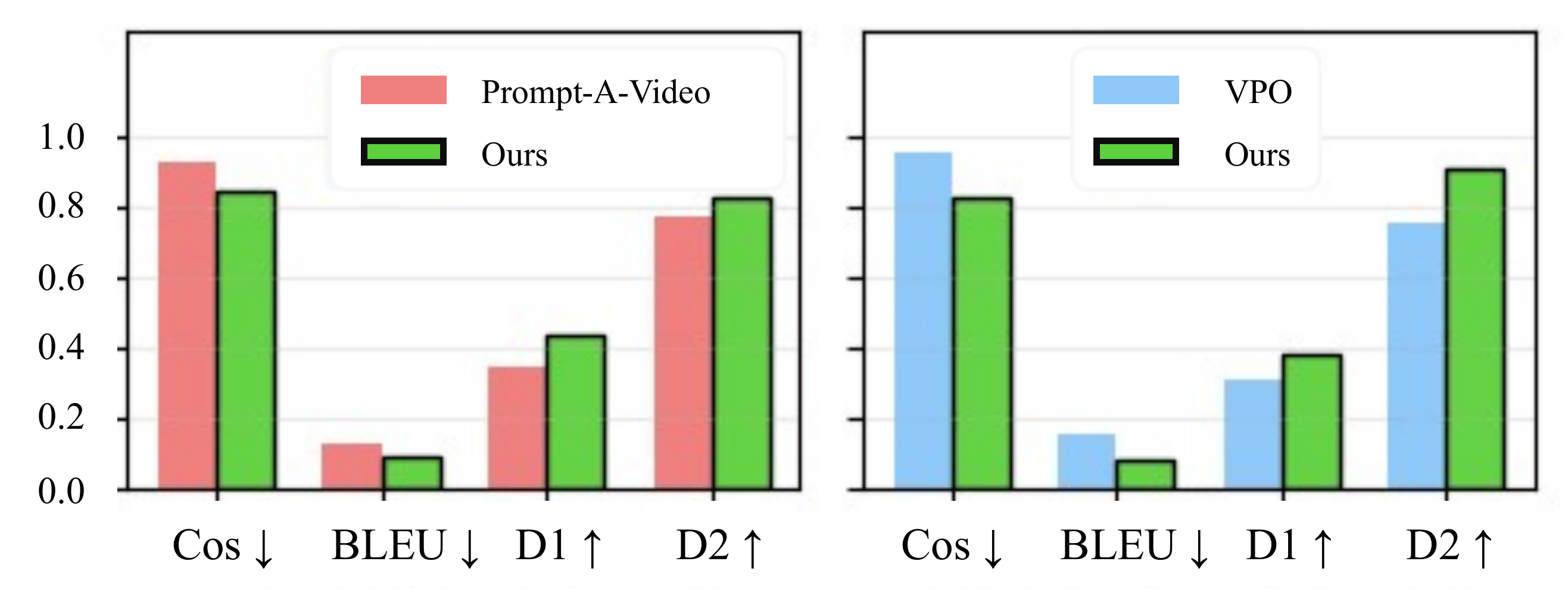}
    \caption{Prompt diversity analysis between context-aware dynamic and competing uniform instructions using CogVideoX-2B.}
    \label{fig:video_diversity_figures}
\end{figure}

\begin{table*}[t]
\centering
\footnotesize
\setlength{\tabcolsep}{3pt}
\renewcommand{\arraystretch}{1.05}
\begin{tabular}{l|cccc|cc|cccc|cc}
\hline
\textbf{Method}
& \multicolumn{6}{c|}{\textbf{WebVid}}
& \multicolumn{6}{c}{\textbf{VBench}} \\
\cline{2-7} \cline{8-13}
& \multicolumn{4}{c|}{\textbf{Video quality}}
& \multicolumn{2}{c|}{\textbf{Pareto front}}
& \multicolumn{4}{c|}{\textbf{Video quality}}
& \multicolumn{2}{c}{\textbf{Pareto front}} \\
\cline{2-7} \cline{8-13}
& \textbf{C} & \textbf{D} & \textbf{Q} & \textbf{Avg$\uparrow$}
& \textbf{HV$\uparrow$} & \textbf{R2$\downarrow$}
& \textbf{C} & \textbf{D} & \textbf{Q} & \textbf{Avg$\uparrow$}
& \textbf{HV$\uparrow$} & \textbf{R2$\downarrow$} \\
\hline

\multicolumn{13}{l}{\textit{\textbf{CogVideoX-2B}}} \\
\hline
DPO
& \textbf{0.9540} & 0.4906 & \textbf{0.5850} & \underline{0.6765} & \underline{0.7267} & 0.8524
& 0.9500 & 0.5090 & 0.5544 & 0.6711 & 0.6391 & 0.8950 \\
SimPO
& \underline{0.9523} & 0.4484 & \underline{0.5794} & 0.6600 & 0.7249 & 0.8468
& \textbf{0.9512} & 0.4741 & \underline{0.5694} & 0.6649 & \underline{0.7269} & \textbf{0.8287} \\
MODPO
& 0.9417 & \underline{0.5086} & 0.5714 & 0.6739 & 0.7005 & \underline{0.8223}
& 0.9442 & \underline{0.5537} & 0.5604 & \underline{0.6861} & 0.7226 & 0.8506 \\
AMoPO
& 0.9479 & 0.4931 & 0.5717 & 0.6709 & 0.7038 & 0.8847
& \underline{0.9508} & 0.4800 & {0.5676} & 0.6661 & 0.7021 & 0.9111 \\
\hline
Ours
& 0.9357 & \textbf{0.5650} & 0.5711 & \textbf{0.6906} & \textbf{0.7447} & \textbf{0.8055}

& {0.9425} & \textbf{0.6320} & \textbf{0.5873} & \textbf{0.7206} & \textbf{0.7280} & \underline{0.8470} \\

\hline

\multicolumn{13}{l}{\textit{\textbf{CogVideoX-5B}}} \\
\hline
DPO
& \underline{0.9554} & 0.3612 & 0.5434 & 0.6200 & 0.7237 & 0.8701
& \underline{0.9457} & \underline{0.5176} & 0.5299 & \underline{0.6644} & 0.6392 & 0.9436 \\
SimPO
& 0.9523 & 0.3821 & 0.5382 & \underline{0.6242} & 0.7283 & 0.8660
& \textbf{0.9469} & 0.4804 & 0.5261 & 0.6511 & 0.6902 & 0.9521 \\
MODPO
& 0.9398 & \underline{0.3827} & 0.5426 & 0.6217 & 0.7203 & 0.8580
& 0.9427 & 0.4635 & \underline{0.5558} & 0.6540 & 0.7233 & 0.8591 \\
AMoPO
& \textbf{0.9557} & 0.3435 & \underline{0.5577} & 0.6190 & \underline{0.7330} & \underline{0.8377}
& 0.9446 & 0.5018 & 0.5324 & 0.6596 & \underline{0.7293} & \underline{0.8387} \\
\hline
Ours
& 0.9372 & \textbf{0.4653} & \textbf{0.5877} & \textbf{0.6634} & \textbf{0.7341} & \textbf{0.8059}
& 0.9405 & \textbf{0.5582} & \textbf{0.5754} & \textbf{0.6913} & \textbf{0.7798} & \textbf{0.6661} \\
\hline

\multicolumn{13}{l}{\textit{\textbf{Open-Sora}}} \\
\hline
DPO
& \underline{0.9277} & 0.1879 & \underline{0.5381} & 0.5512 & 0.5578 & \underline{1.1456}
& 0.9136 & 0.2684 & 0.5349 & 0.5723 & 0.5571 & 1.1616 \\
SimPO
& 0.9260 & 0.2332 & 0.5345 & 0.5645 & 0.5510 & 1.1848
& 0.9145 & \underline{0.2918} & 0.5323 & 0.5795 & 0.5942 & 1.1260 \\
MODPO
& 0.9026 & 0.2217 & 0.5222 & 0.5488 & \underline{0.5864} & 1.1874
& 0.8882 & 0.2629 & 0.5027 & 0.5512 & 0.5429 & 1.1964 \\
AMoPO
& 0.9266 & \underline{0.2385} & 0.5309 & \underline{0.5653} & 0.5661 & 1.1961
& \underline{0.9150} & 0.2833 & \underline{0.5413} & \underline{0.5799} & \underline{0.6266} & \underline{1.0086} \\
\hline
Ours
& \textbf{0.9417} & \textbf{0.2615} & \textbf{0.5846} & \textbf{0.5959} & \textbf{0.6037} & \textbf{1.0398}
& \textbf{0.9305} & \textbf{0.3059} & \textbf{0.5643} & \textbf{0.6002} & \textbf{0.6554} & \textbf{1.0038} \\
\hline
\end{tabular}

\caption{Comparison of video quality and Pareto-related metrics on WebVid and VBench datasets across different alignment methods. Detailed results for each metric are provided in Appendix D.2.}
\label{tab:alignment_table}
\end{table*}

\begin{figure*}[!t]
  \centering
  \includegraphics[width=1.0\textwidth]{figure/wacv_main_example.pdf}
  \caption{(a) Visualization of videos generated with the original and optimized prompts. (b) Visualization under zero-shot evaluation. Additional example frames are shown in Appendix H.}
  \label{fig:main_example}
\end{figure*}

\section{Experiments}
\label{sec:experiments}

\subsection{Experimental Setup}
\subsubsection{Evaluation Datasets and Metrics}
Following prior video prompt optimization studies~\cite{prompt-a-video,vpo}, we train our model on VidProM~\cite{vidprom} and evaluate it on WebVid~\cite{webvid} and VBench~\cite{vbench} prompts, treated as out-of-distribution test sets under the Prompt-A-Video protocol~\cite{prompt-a-video}.
We evaluate our framework using metrics for video quality, prompt diversity, and MOA.
For video quality, we adopt VBench as our main evaluation benchmark, as it is one of the most widely used automatic video quality evaluations and has demonstrated a correlation with human evaluation. Specifically, we use five VBench metrics: subject consistency, background consistency, aesthetic quality, imaging quality, and dynamic degree. For alignment, we group the objectives as follows: Consistency (C), comprising subject and background consistency; Quality (Q), comprising aesthetic and imaging quality; and Dynamic (D), corresponding to the dynamic degree. 
More details are provided in Appendix A.1.
Detailed descriptions of the metrics mentioned above are provided in Appendix E and F.

\subsubsection{Implementation details} 
We use frozen CogVideoX-2B/5B~\cite{cogvideox} and Open-Sora~\cite{opensora} as T2V backbones.
For SFT dataset construction, Instruct-GLM and Prompt-Refine-GLM are built using frozen GLM-9B~\cite{glm}. 
LLaMA-3-8B-Instruct~\cite{llama}, trained with LoRA~\cite{lora}, serves as the policy model for both SFT and ProMoA-VPO. 
For VPO, comparison on Open-Sora is not conducted due to the lack of publicly available SFT datasets and optimized models for Open-Sora, with additional implementation details provided in Appendix G.

\subsection{Experimental Results} 
\subsubsection{Comparative Analysis in the SFT}

To evaluate the effectiveness of the proposed context-aware dynamic instruction for prompt diversity, we compare the SFT model of ProMoA-VPO with those of two competing methods, Prompt-A-Video and VPO, both of which use uniform instructions.
As shown in Fig.~\ref{fig:video_diversity_figures}, our method consistently achieves superior performance across all diversity metrics, indicating broader exploration of the prompt space.
Detailed experimental settings and prompt embedding visualizations are provided in Appendix C.1.

We also compare the videos generated from the prompts refined by competing methods and our Diversity-aware SFT model to examine how each method influences video performance.
As shown in Table~\ref{tab:sft_table}, our method achieves, in most cases, higher average video quality, as well as higher hypervolume (HV) and lower R2, indicating that our enhanced prompt diversity improves Pareto-front approximation and supports more effective MOA.
Moreover, we observe consistent and well-balanced performance gains across diverse backbones and out-of-distribution test sets. These results indicate that the expanded prompt search space induced by our dynamic instruction strategy provides a stronger foundation for the subsequent alignment phase, facilitating more effective MOA. Additional quantitative results are provided in Appendix C.2.

\begin{table*}[t]
\centering
\setlength{\tabcolsep}{3pt}
\renewcommand{\arraystretch}{1.05}
\footnotesize
\begin{tabular}{l|cccc|cc|cccc|cc}
\hline
\textbf{Method}
& \multicolumn{6}{c|}{\textbf{WebVid}}
& \multicolumn{6}{c}{\textbf{VBench}} \\
\cline{2-7} \cline{8-13}
& \multicolumn{4}{c|}{\textbf{Video quality}}
& \multicolumn{2}{c|}{\textbf{Pareto front}}
& \multicolumn{4}{c|}{\textbf{Video quality}}
& \multicolumn{2}{c}{\textbf{Pareto front}} \\
\cline{2-7} \cline{8-13}
& \textbf{C} & \textbf{D} & \textbf{Q} & \textbf{Avg$\uparrow$}
& \textbf{HV$\uparrow$} & \textbf{R2$\downarrow$}
& \textbf{C} & \textbf{D} & \textbf{Q} & \textbf{Avg$\uparrow$}
& \textbf{HV$\uparrow$} & \textbf{R2$\downarrow$} \\
\hline

\multicolumn{13}{l}{\textit{\textbf{HunyuanVideo}}} \\
\hline
Original
& \textbf{0.9647} & 0.1404 & 0.6138 & 0.5730 & 0.6291 & 1.0087
& \underline{0.9631} & \underline{0.2314} & 0.5828 & 0.5924 & 0.6463 & 1.0199 \\
LLaMA-3-8B
& 0.9458 & \underline{0.2527} & 0.6122 & \underline{0.6036} & \textbf{0.6847} & \textbf{0.9127}
& 0.9555 & 0.2259 & 0.6037 & \underline{0.5950} & 0.6631 & 0.9355 \\
Prompt-A-Video
& 0.9535 & 0.1412 & \textbf{0.6287} & 0.5745 & 0.6471 & 0.9793
& 0.9619 & 0.1372 & \textbf{0.6470} & 0.5820 & 0.6570 & 0.9568 \\
VPO
& \underline{0.9623} & 0.1611 & \underline{0.6208} & 0.5814 & 0.6647 & 0.9766
& \textbf{0.9649} & 0.1600 & \underline{0.6297} & 0.5849 & \underline{0.6833} & \underline{0.9037} \\
\hline
Ours
& 0.9475 & \textbf{0.2753} & 0.5976 & \textbf{0.6068} & \underline{0.6802} & \underline{0.9251}
& 0.9478 & \textbf{0.3225} & 0.6054 & \textbf{0.6252} & \textbf{0.7144} & \textbf{0.8080} \\
\hline

\multicolumn{13}{l}{\textit{\textbf{Wan2.2}}} \\
\hline
Original
& 0.9633 & 0.1386 & 0.6500 & 0.5840 & \underline{0.6988} & 0.8751
& 0.9624 & 0.1152 & 0.6532 & 0.5769 & 0.6712 & 0.9399 \\
LLaMA-3-8B
& 0.9531 & \underline{0.1926} & 0.6433 & \underline{0.5963} & 0.6650 & 0.9132
& 0.9642 & \underline{0.2173} & 0.6343 & \underline{0.6053} & 0.6750 & 0.9241 \\
Prompt-A-Video
& \textbf{0.9707} & 0.0916 & \textbf{0.6816} & 0.5813 & 0.6877 & \underline{0.8494}
& \underline{0.9695} & 0.0679 & \textbf{0.7022} & 0.5799 & \textbf{0.6980} & \textbf{0.8498} \\
VPO
& \underline{0.9685} & 0.1002 & \underline{0.6551} & 0.5746 & 0.6837 & 0.8998
& \textbf{0.9700} & 0.0936 & \underline{0.6676} & 0.5771 & 0.6799 & 0.9357 \\
\hline
Ours
& 0.9648 & \textbf{0.2085} & 0.6321 & \textbf{0.6018} & \textbf{0.7004} & \textbf{0.8446}
& 0.9518 & \textbf{0.3357} & 0.6315 & \textbf{0.6397} & \underline{0.6962} & \underline{0.8847} \\
\hline
\end{tabular}

\caption{Comparison of video quality and Pareto-related metrics on WebVid and VBench datasets under zero-shot evaluation. Detailed results for each metric are provided in Appendix D.3.}
\label{tab:zeroshot_cdq_stacked}
\end{table*}

\subsubsection{Video Prompt Optimization Comparison}
To evaluate video prompt optimization performance, we compare the proposed ProMoA-VPO with the baseline LLaMA-3-8B and competing methods. ProMoA-VPO achieves the highest average video quality scores in most settings, along with higher HV and lower R2, indicating robust performance across backbones and test sets. Notably, it improves the Dynamic (D) dimension, which typically has the lowest scores, while preserving or enhancing other objectives, leading to more balanced video quality improvements.
In contrast, competing methods often improve certain quality dimensions at the expense of others, with the Dynamic (D) score in some cases dropping below that of the unaligned LLaMA-3-8B.  This pattern is also evident in Fig.~\ref{fig:main_example}(a), where their generated videos tend to preserve high spatial consistency by keeping objects relatively static, which leads to limited motion and reduced dynamic expressiveness despite its importance for overall video quality. This suggests that optimization tends to favor easier or more stable reward signals, leaving harder objectives such as Dynamic (D) under-optimized.

\subsubsection{Comparison of Alignment Methods}
To evaluate the effectiveness of ProMoA, we compare it with representative alignment methods, including DPO~\cite{DPO}, SimPO~\cite{simpo}, MODPO~\cite{modpo}, and AMoPO~\cite{amopo}. As shown in Table~\ref{tab:alignment_table}, ProMoA consistently achieves more balanced performance across objectives, leading to superior trade-off management as reflected in HV and R2.
In contrast, single-stage methods such as DPO, SimPO, and MODPO struggle to navigate competing objectives. Although AMoPO introduces sample-specific weighting to better adapt to reward variability, its single-stage design remains vulnerable to objective dominance under conflicting gradients. Additional analyses and per-method compute costs are provided in Appendix D.2.

\subsubsection{Zero-Shot Evaluation to Unseen Video Backbones}
To evaluate the generality of our framework across different video backbones, we conduct zero-shot experiments on two recent video models, HunyuanVideo~\cite{hunyuanvideo} and Wan2.2~\cite{wan2025wan}. We directly apply ProMoA-VPO trained on CogVideoX-2B to these unseen backbones without additional fine-tuning.
Since Prompt-A-Video and VPO do not report results on both models, all methods are evaluated under the same zero-shot setting for fair comparison, as detailed in Appendix G.
As shown in Table~\ref{tab:zeroshot_cdq_stacked} and Fig.~\ref{fig:main_example}(b), our approach shows improved performance compared to competing prompt optimization methods across datasets and backbones, with larger gains in Pareto-related metrics. 
This demonstrates that ProMoA-VPO generalizes to diverse unseen backbones while maintaining stable performance under a zero-shot setting.
Detailed results are in Appendix D.3.

\begin{figure}[!t]
  \centering
  \includegraphics[width=1.0\linewidth]{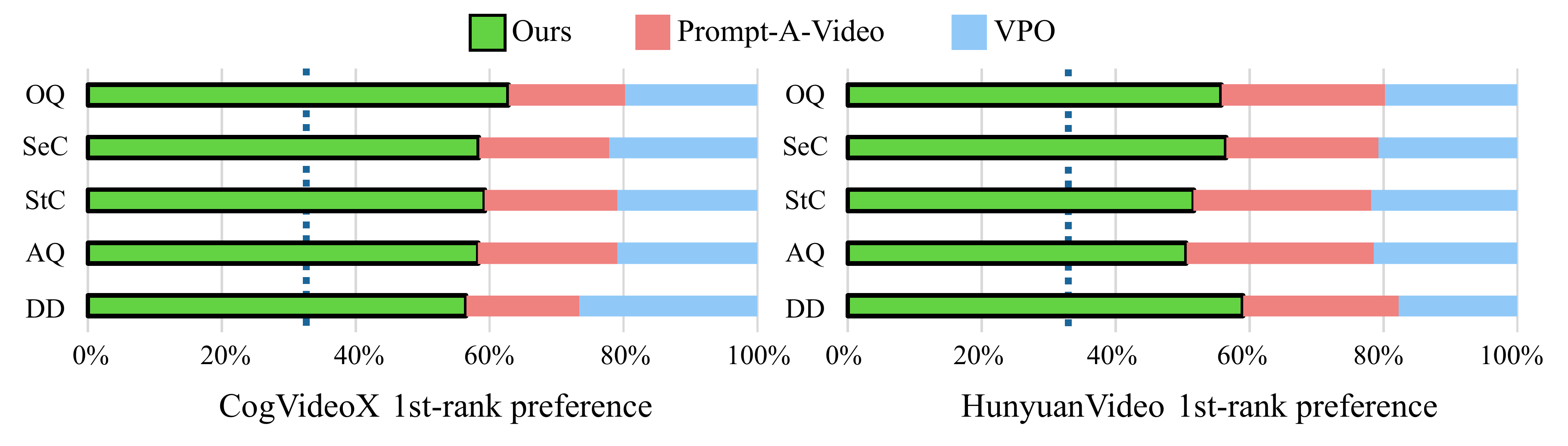}
  \caption{Human evaluation first-rank preferences across criteria.}
  \label{fig:human_eval1}
\end{figure}

\subsubsection{Human evaluation results}
To verify that reward improvements translate into perceptual gains, we conduct a human evaluation study. We randomly select 40 videos generated by CogVideoX-2B and HunyuanVideo, and ask 42 paid participants to rank outputs from different prompt optimization methods under the same original prompt. 
The evaluation covers five criteria: dynamic diversity (DD), aesthetic quality (AQ), structural consistency (StC), semantic consistency (SeC), and overall quality (OQ). 
As shown in Fig.~\ref{fig:human_eval1}, our method receives the most first-rank preferences across all criteria.
Although some baselines score slightly higher on individual automatic metrics such as Consistency (C) or Quality (Q), these metrics are relatively saturated, so small differences may not be perceptually noticeable. Human judgments and stronger Pareto-front metrics in Tables~\ref{tab:vpo_table} and~\ref{tab:zeroshot_cdq_stacked} suggest that our method better balances motion, consistency, semantics, and visual quality, producing perceptually stronger videos.
Detailed protocol and results are provided in Appendix M.

\subsection{Ablation Study}
\begin{figure}[t]
    \centering
    \includegraphics[width=1.05\linewidth]{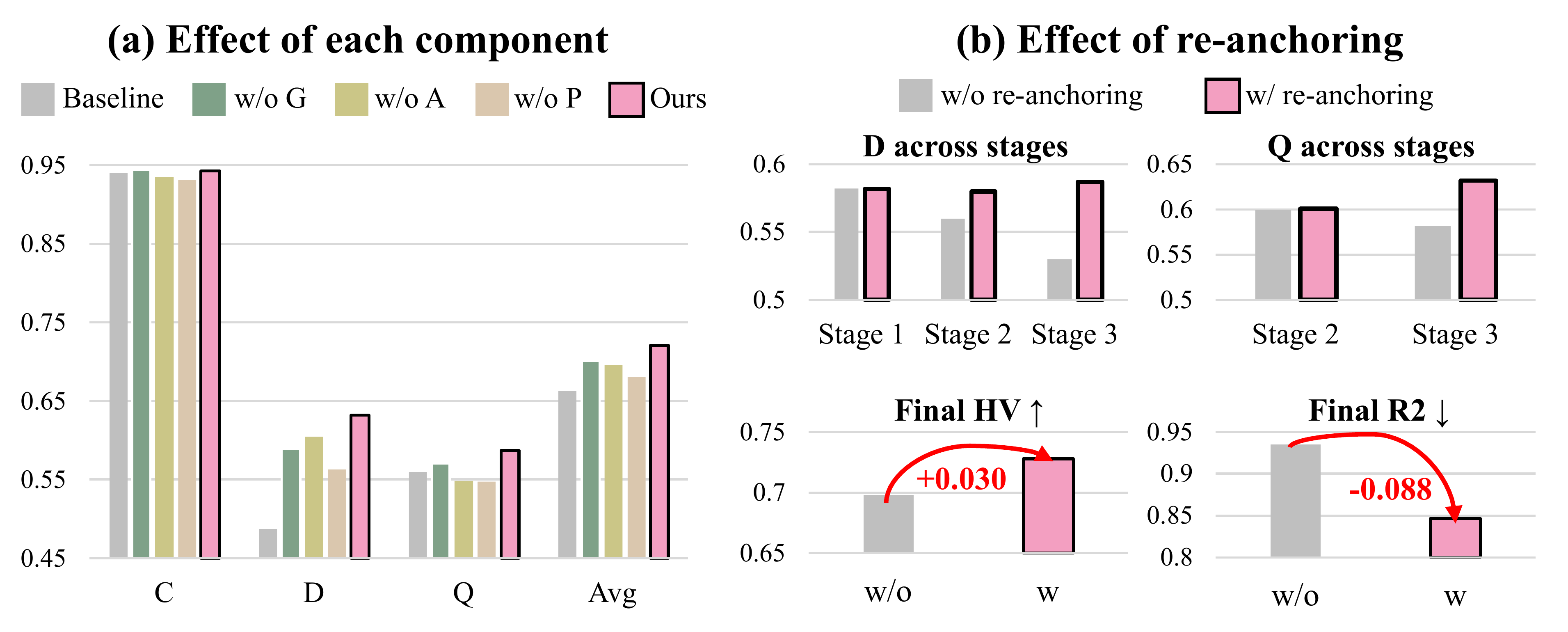}
    \caption{(a) Effects of objective grouping (`G'), pairwise accuracy (`A'), and ProMoA (`P') and (b) Effect of re-anchoring.}
    \label{fig:ablations}
\end{figure}

\begin{table}[t]
\centering
\setlength{\tabcolsep}{4pt}
\renewcommand{\arraystretch}{0.9}
\resizebox{0.7\linewidth}{!}{%
\begin{tabular}{c|ccc|c}
\toprule
\textbf{Order} & \multicolumn{3}{c|}{\textbf{Metric}} & \textbf{Avg}$\uparrow$ \\
 & \textbf{C} & \textbf{D} & \textbf{Q} & \\
\midrule
C$\rightarrow$D$\rightarrow$Q & \textbf{0.9590} & \underline{0.5886} & 0.5824 & \underline{0.7100} \\
Q$\rightarrow$D$\rightarrow$C & \underline{0.9443} & {0.5831} & \textbf{0.6012} & {0.7096} \\
D$\rightarrow$Q$\rightarrow$C & 0.9425 & \textbf{0.6320} & \underline{0.5873} & \textbf{0.7206} \\
\bottomrule
\end{tabular}%
}
\caption{Effect of objective group ordering during progressive stage-wise alignment in ProMoA. Each sequence denotes the order in which objective groups are incorporated across stages.}
\label{tab:order_side}
\end{table}

\subsubsection{Component Effect Analysis}

We conduct an ablation study to evaluate the contributions of each component, as shown in Fig.~\ref{fig:ablations}(a). 
Note that ablation studies are performed on the VBench with CogVideoX-2B.
The full configuration achieves the best overall performance, confirming the effectiveness of the proposed components.
Removing ProMoA, progressive multi-objective alignment, leads to the largest drop, while excluding objective grouping or pairwise accuracy control also degrades performance, showing that they help stabilize progressive MOA.
Moreover, as shown in Fig.~\ref{fig:ablations}(b), re-anchoring is essential for stabilizing progressive alignment across stages. 
By turning the static DPO reference model into an active reference for MOA, re-anchoring prevents previously aligned objectives from drifting during later optimization. 
Without re-anchoring, Dynamic (D) and Quality (Q) noticeably degrade across stages, whereas our method preserves them more effectively.


\subsubsection{Progressive Alignment Behavior Analysis}
\begin{figure}[t]
    \centering
    \includegraphics[width=1.0\linewidth]{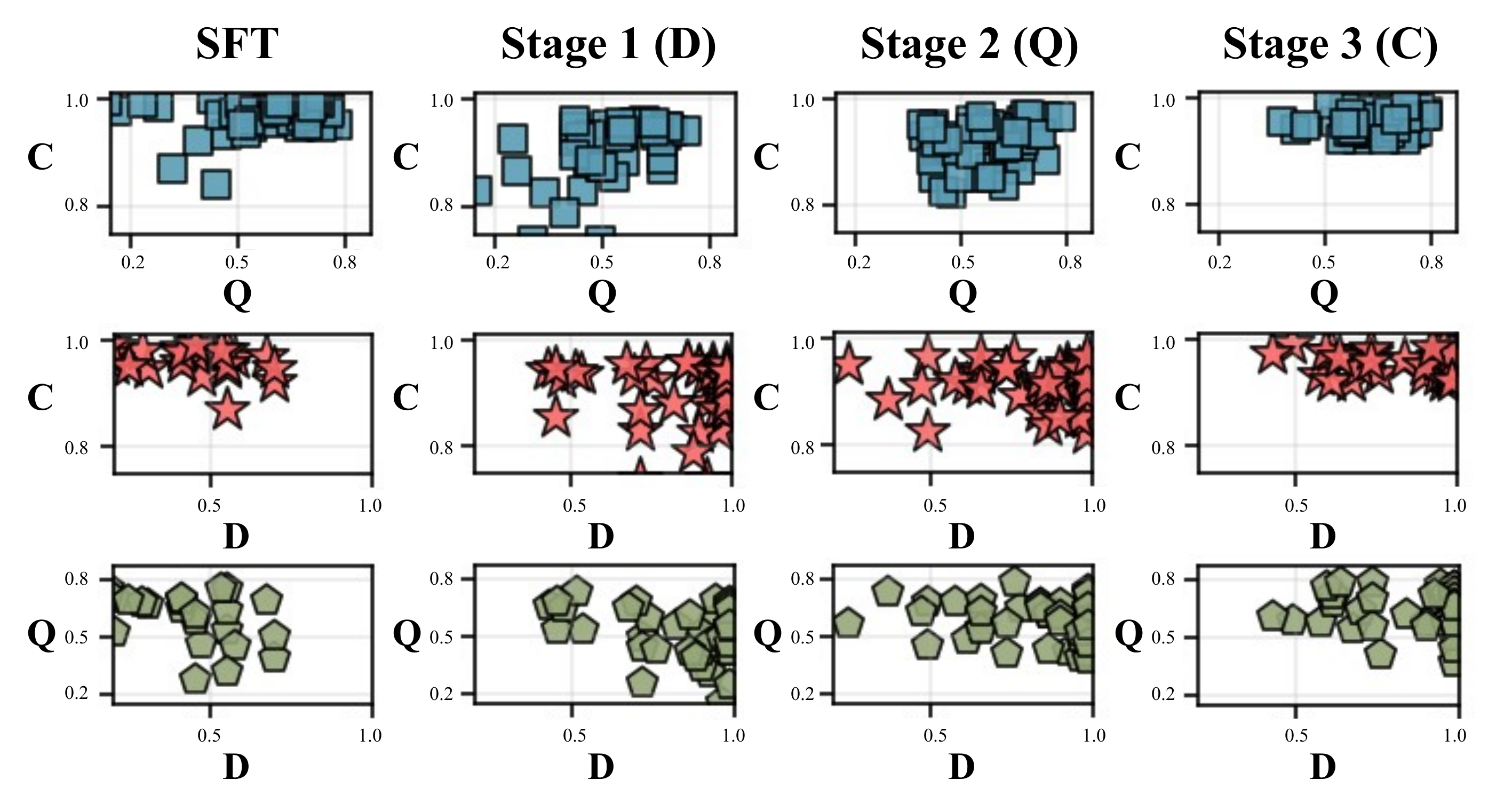}
    \caption{Visualization of progressive alignment across stages.}
    \label{fig:progressive_alignment}
\end{figure}

To analyze ProMoA's stage-wise alignment behavior, we visualize objective-wise performance changes across Dynamic (D), Quality (Q), and Consistency (C) in Fig.~\ref{fig:progressive_alignment}.
ProMoA progressively improves each newly introduced group, with Dynamic improving after stage 1, followed by Quality after stage 2 and Consistency after stage 3, while largely preserving earlier gains. These observations indicate that ProMoA decomposes the complex MOA problem into tractable sub-problems and progressively aligns objective groups by solving them sequentially, enabling balanced optimization across objectives.

\subsubsection{Group Ordering Effect Analysis}
We investigate whether the ordering of objective groups affects ProMoA by applying the same groups in different orders and comparing their alignment performance.
As shown in Table~\ref{tab:order_side}, the results show that ProMoA maintains stable performance across different objective-group orderings, indicating that the progressive alignment strategy is not overly sensitive to a single fixed order, while the objective aligned at the first stage tends to receive larger gains.
This suggests that placing a relatively harder objective, such as Dynamic (D), earlier in the alignment process helps the model allocate sufficient learning capacity before easier objectives dominate the training signal, thereby mitigating reward hacking and improving balance across video quality objectives.


\section{Conclusion}
In this paper, we propose ProMoA-VPO, a novel alignment framework addressing the complex MOA problem in video prompt optimization. To enable effective video prompt optimization, we construct a diversity-aware SFT dataset via context-aware dynamic instructions and introduce ProMoA, a stage-wise alignment strategy that re-anchors each stage to the previously aligned policy to preserve earlier gains while incorporating new objectives.
Experiments across diverse datasets and video models show that our method outperforms baselines and better approximates the Pareto-front, offering a robust solution for high-quality video generation. 
Building on this foundation, future work will explore multi-reward configurations further to improve alignment stability and generalization across diverse evaluation benchmarks.

\section{Acknowledgement}
This work was supported by the Institute of Information \& Communications Technology Planning \& Evaluation (IITP) through the Artificial Intelligence Research Hub Project (RS-2024-00457882) and the National Research Foundation of Korea (NRF; RS-2023-00212498), both funded by the Ministry of Science and ICT (MSIT), Republic of Korea.
Additional support was provided by the Korean ARPA-H Project through the Korea Health Industry Development Institute (KHIDI; RS-2025-25455839), funded by the Ministry of Health \& Welfare; and the Korea Machine Learning Ledger Orchestration for Drug Discovery Project (K-MELLODDY; RS-2025-16066488), funded by the Ministry of Health \& Welfare and MSIT, Republic of Korea.

{
    \small
    \bibliographystyle{ieeenat_fullname}
    \bibliography{main}
}

\clearpage
\onecolumn
\appendix
\phantomsection
\pdfbookmark[0]{Appendix}{supplementary-material}
\begin{center}
  {\Large\bfseries ProMoA-VPO: Progressive Multi-Objective Alignment\\
  for Video Prompt Optimization\par}
  \vspace{0.7em}
  {\Large\bfseries Appendix\par}
\end{center}
\addtocontents{toc}{\protect\setcounter{tocdepth}{2}}
\tableofcontents
\clearpage

\section{SFT Method}
\subsection{Details of Objective Metrics}
We adopt the video evaluation criteria and reward models from VBench~\cite{vbench} as our main evaluation benchmark. VBench is a widely used, standardized benchmark that assesses both temporal and frame-wise video quality across five complementary dimensions and has demonstrated a strong correlation with human evaluation.
\paragraph{Temporal Quality Metrics.}
\begin{itemize}
\item \textbf{Subject Consistency} evaluates whether the visual appearance of the main subject remains consistent throughout the video. This is measured using DINO~\cite{dino} feature similarity across frames.
\item \textbf{Background Consistency} assesses temporal coherence in background scenes using CLIP~\cite{clip} feature similarity across frames.
\item \textbf{Dynamic Degree} quantifies how dynamic a video is by computing the magnitude of motion using RAFT~\cite{raft}. This ensures that videos are not trivially static.
\end{itemize}

\paragraph{Frame-wise Quality Metrics.}
\begin{itemize}
\item \textbf{Aesthetic Quality} measures the visual appeal of video frames based on an aesthetic predictor from LAION~\cite{lion_sup}, reflecting layout, color harmony, realism, and artistic impression.
\item \textbf{Imaging Quality} quantifies the presence of distortions (e.g., blur, noise, overexposure) using MUSIQ~\cite{musiq}, which is trained on human-annotated image quality datasets.
\end{itemize}


\subsection{Prompt Templates for Diversity-aware SFT Construction}
The prompt templates used for constructing the Diversity-aware SFT dataset are presented in Fig.~\ref{fig:glm_interfaces}. Instruct-GLM takes the instruction input section from the template and generates a context-aware dynamic instruction. One of the five object sets is randomly sampled and inserted into the template to guide the instruction generation process. The resulting instruction is then passed to Prompt-Refine-GLM, which uses it together with the original prompt to perform refinement. Both Instruct-GLM and Prompt-Refine-GLM are built on top of the GLM-9B model~\cite{glm}. Examples of context-aware dynamic instruction are presented in Fig.~\ref{fig:dynamic_instruction1}-Fig.~\ref{fig:dynamic_instruction3}.

\begin{tcolorbox}[enhanced,
  breakable,
  width=\textwidth,
  fontupper=\small,
  colback=white,
  colframe=black,
  boxrule=0.6pt,
  arc=4pt,
  left=3pt,
  right=3pt,
  top=5pt,
  bottom=4pt,
  title=GLM Instructions,
  fonttitle=\bfseries
]

\begin{tcolorbox}[enhanced,
  breakable,
  width=\textwidth,
  fontupper=\small,
  colback=white,
  colframe=black!40,
  boxrule=0.4pt,
  arc=4pt,
  left=5pt,
  right=5pt,
  top=4pt,
  bottom=4pt,
  title=Instruct-GLM,
  fonttitle=\bfseries
]

\textbf{You are an expert in writing precise instructions to generate video prompts.}

\begin{itemize}\setlength{\itemsep}{2pt}
\item Using both the \textbf{Objective} and the \textbf{Original Video Prompt} below, write a customized instruction that tells a GLM how to revise the prompt so it better fulfills the objective.
\item Focus on how the tone, focus, or descriptive details should shift to align with the objective.
\item Keep the instruction concise, ideally within three sentences.
\end{itemize}

\textbf{Objectives:}

\begin{itemize}\setlength{\itemsep}{2pt}
\item background\_consistency: Maintain a stable environment by clearly describing lighting, layout, and scene details.
\item subject\_consistency: Ensure that the main subject remains visually consistent. Specify their appearance, clothing, and position clearly to avoid identity shifts.
\item dynamic\_degree: Amplify energy and motion across frames. Use active verbs like ``racing'', ``bursting'', or ``soaring'' to highlight large-scale movement.
\item aesthetic\_quality: Enhance layout, color harmony, and realism. Include phrases like ``balanced composition'', ``natural lighting'', or ``rich, photorealistic tones''.
\item imaging\_quality: Demand high fidelity. Ask for ``crisp details'', ``4K resolution'', and ``NO blur, noise, or over-exposure'' for the refined prompt.
\end{itemize}

\textbf{Instruction Template}

Objective: \{objective\} \quad Video Prompt: \{original prompt\}

\mbox{[BEGIN] your instruction here [END]}

\end{tcolorbox}

\begin{tcolorbox}[enhanced,
  breakable,
  width=\textwidth,
  fontupper=\small,
  colback=white,
  colframe=black!40,
  boxrule=0.4pt,
  arc=4pt,
  left=5pt,
  right=5pt,
  top=4pt,
  bottom=4pt,
  title=Prompt-Refine-GLM,
  fonttitle=\bfseries
]

\textbf{You are part of a team of bots that creates videos.}

You work with an assistant bot that draws anything written inside square brackets.  
Users provide short prompts, and your role is to revise them into detailed video descriptions.

\textbf{Rules}

\begin{itemize}\setlength{\itemsep}{2pt}
\item Do not remove any core elements from the prompt.
\item Do not simply add words. Refactor the description to reflect the instruction.
\item Keep the response concise, ideally within five sentences.
\end{itemize}

Instruction: \{instruction\} \quad Video Prompt: \{original prompt\}

\mbox{[BEGIN] your refined video prompt here [END]}

\end{tcolorbox}
\end{tcolorbox}
\captionof{figure}{GLM Instructions}
\label{fig:glm_interfaces}

\begin{tcolorbox}[enhanced, breakable, width=\textwidth, colback=white,
  colframe=black!70, boxrule=0.6pt, arc=4pt, sharp corners=south,
  left=8pt, right=8pt, top=6pt, bottom=6pt,
  title=Context-aware Dynamic Instruction – Example 1, fonttitle=\bfseries]

\textbf{Original Prompt:} \\
a woman looking at the camera breathing under water with air bubbles around her, dark light \\[0.5em]
\textbf{Objective:} \\
\textbf{imaging\_quality} — Demand high fidelity. Ask for ``crisp details'', ``4K resolution'', and ``NO blur, noise, or over-exposure'' for the refined prompt. \\[0.5em]
\textbf{GLM Instruction:} \\
Emphasize technical clarity: Replace “dark light” with “high-contrast underwater lighting to avoid over-exposure,” and specify “4K resolution, crisp details, no blur/noise” in the revised prompt while retaining core visuals. \\[0.5em]
\textbf{Refined Prompt:} \\
A woman breathes while maintaining eye contact with the camera, surrounded by high-contrast underwater lighting to avoid over-exposure, floating air bubbles, rendered in 4K resolution with crisp details, no blur/noise.

\end{tcolorbox}

\begin{tcolorbox}[enhanced, breakable, width=\textwidth, colback=white,
  colframe=black!70, boxrule=0.6pt, arc=4pt, sharp corners=south,
  left=8pt, right=8pt, top=6pt, bottom=6pt,
  title=Context-aware Dynamic Instruction – Example 2, fonttitle=\bfseries]

\textbf{Original Prompt:} \\
WonderWoman superhero riding a battle horse during a thundering sky explosion smoking, uhd, flyviewcam, realistic, cinematic motion \\[0.5em]
\textbf{Objective:} \\
\textbf{subject\_consistency} — Ensure that the main subject remains visually consistent. Specify their appearance, clothing, and position clearly to avoid identity shifts. \\[0.5em]
\textbf{GLM Instruction:} \\
Add explicit details about Wonder Womans Greco-Roman armor, pulled-back golden hair, and centered position on the horse to maintain visual identity across frames. \\[0.5em]
\textbf{Refined Prompt:} \\
Wonder Woman stands centered gracefully on a war-horse during a thundering sky explosion,her Greco-Roman breastplate and greaves shimmering under uhd light,pulled-back golden hair framing her face as smoke churns around the flyviewcam frame,cinematic motion blending

\end{tcolorbox}
\caption{Context-aware Dynamic Instruction Examples (1-2)}
\label{fig:dynamic_instruction1}

\clearpage


\begin{tcolorbox}[enhanced, breakable, width=\textwidth, colback=white,
  colframe=black!70, boxrule=0.6pt, arc=4pt, sharp corners=south,
  left=8pt, right=8pt, top=6pt, bottom=6pt,
  title=Context-aware Dynamic Instruction – Example 3, fonttitle=\bfseries]

\textbf{Original Prompt:} \\
a 1970’s arthouse film about a girl with wings standing in a flower feild \\[0.5em]
\textbf{Objective:} \\
\textbf{background\_consistency} — Maintain a stable environment by clearly describing lighting, layout, and scene details. \\[0.5em]
\textbf{GLM Instruction:} \\
Revise the prompt to emphasize soft, diffused golden-hour lighting, a static, symmetrical flower field layout, and the girl's wings always positioned at the center-right third of the frame for visual stability. \\[0.5em]
\textbf{Refined Prompt:} \\
A 1970s arthouse film with soft, diffused golden-hour lighting casting warm, elongated shadows on a meticulously arranged symmetrical field of blooming flowers; the girl's wings are consistently anchored in the center-right third of the frame, balanced by her centered position, creating static visual harmony.
\end{tcolorbox}

\begin{tcolorbox}[enhanced, breakable, width=\textwidth, colback=white,
  colframe=black!70, boxrule=0.6pt, arc=4pt, sharp corners=south,
  left=8pt, right=8pt, top=6pt, bottom=6pt,
  title=Context-aware Dynamic Instruction – Example 4, fonttitle=\bfseries]

\textbf{Original Prompt:} \\
crowd of people dancing \\[0.5em]
\textbf{Objective:} \\
\textbf{aesthetic\_quality} — Enhance layout, color harmony, and realism. 
Include phrases like ``balanced composition'', ``natural lighting'', or ``rich, photorealistic tones''. \\[0.5em]
\textbf{GLM Instruction:} \\
Revise the prompt to emphasize “balanced composition,” “natural lighting,” and “rich, photorealistic tones,” enhancing visual harmony and realism. Add descriptive details about lighting angles and color blending to align with the aesthetic objective. \\[0.5em]
\textbf{Refined Prompt:} \\
Crowd of people dancing arranged in concentric arcs under soft golden-hour side lighting at 45 degrees, creating symmetrical depth. Color transitions blend warm amber and cool indigo via gradient gradients, enhancing photorealism with lifelike shadow texture. Balanced layers of motion capture dynamic harmony, with natural diffusion eliminating harsh contrasts.
\end{tcolorbox}
\caption{Context-aware Dynamic Instruction Examples (3-4)}
\label{fig:dynamic_instruction2}


\begin{tcolorbox}[enhanced, breakable, width=\textwidth, colback=white,
  colframe=black!70, boxrule=0.6pt, arc=4pt, sharp corners=south,
  left=8pt, right=8pt, top=6pt, bottom=6pt,
  title=Context-aware Dynamic Instruction – Example 5, fonttitle=\bfseries]

\textbf{Original Prompt:} \\
3D cars race. Nascar on night during rain \\[0.5em]
\textbf{Objective:} \\
\textbf{dynamic\_degree} — Amplify energy and motion across frames. Use active verbs like ``racing'', ``bursting'', or ``soaring'' to highlight large-scale movement. \\[0.5em]
\textbf{GLM Instruction:} \\
Revise by replacing static verbs with dynamic ones like ``racing'' and ``soaring,'' add motion-focused descriptors (e.g., ``bursting tire sparks,'' ``soaring raindrops''), and emphasize lateral movement across frames. \\[0.5em]
\textbf{Refined Prompt:} \\
3D Nascar cars charge through neon-lit,-soaked night tracks, banking around sharp turns and bursting tire sparks as they drift across the screen. Soaring raindrops reflect drivers' high beams lighting up swirling mud while cars swerve past neon-lit pit stops.
\end{tcolorbox}

\caption{Context-aware Dynamic Instruction Example (5)}
\label{fig:dynamic_instruction3}

\begin{figure}[h]
    \centering
    \includegraphics[width=0.35\linewidth]{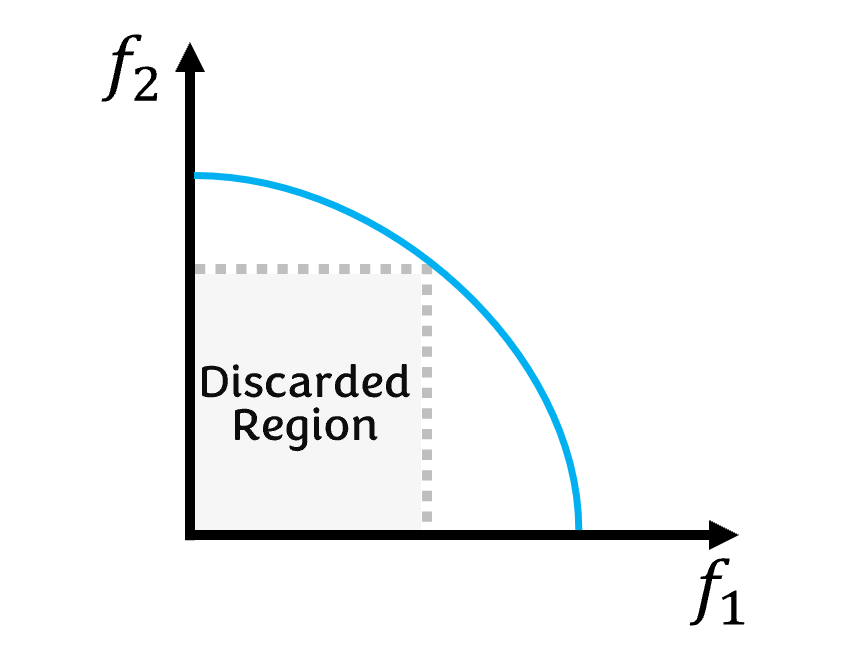}
    \caption{Illustration of SFT dataset construction strategy. The shaded area denotes the discarded region where prompts fail to meet baseline performance or lack meaningful trade-offs. Only points outside this region are considered for SFT.}
    \label{fig:reward_filtering}
\end{figure}

\subsection{Diversity-aware SFT Dataset Construction}
To promote learning over meaningful trade-offs, we introduce a strategy that selects only high-quality prompts exhibiting clear multi-objective interactions.
As illustrated in Fig.~\ref{fig:reward_filtering}, the shaded discarded region represents combinations of objective scores that are both low in absolute performance and uninformative with respect to trade-offs. By filtering out such regions, the model can concentrate on informative and challenging training examples.
A prompt is retained for training only if it improves upon the reward scores of the original prompt and lies near the empirical Pareto front, where meaningful trade-offs between objectives exist.
This ensures that the training distribution emphasizes difficult trade-off cases while excluding trivial or degenerate ones, ultimately encouraging the model to learn balanced prompts.

\section{Alignment Method }
\subsection{Objective Grouping}

\begin{figure*}[btp!]
    \centering
    \includegraphics[width=\textwidth]{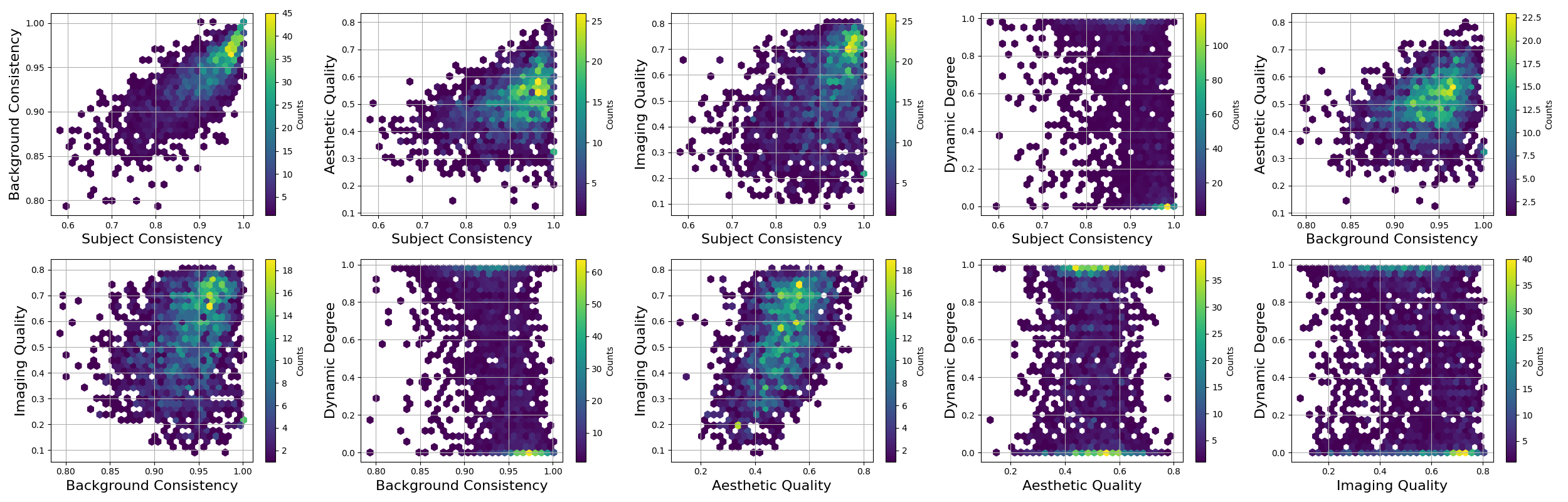}
    \caption{Pairwise hexbin plots of five VBench metrics. Each subplot visualizes the density of original user prompt reward score distributions between two metrics, enabling the analysis of their joint trends and potential correlations.}
    \label{fig:hexbin_plot}
\end{figure*}

In this section, we analyze the relationship between the objectives and explain how we performed objective grouping based on these relationships. To identify these relationships, we visualized the pairwise objective scores derived from the T2V model prompt dataset using hexbin plots. Similar trends have also been observed in prior work~\cite{devil}.

As shown in Fig.~\ref{fig:hexbin_plot}, background consistency and subject consistency exhibit a clear positive correlation. 
This indicates that as the value of one metric increases, the other tends to increase as well, suggesting a strong positive relationship between the two consistency metrics.
Based on this observation, we grouped background consistency and subject consistency together into a Consistency group (C).
A similar correlation is observed between aesthetic quality and imaging quality, suggesting a strong relationship between these two frame-wise quality metrics.
Accordingly, we grouped the aesthetic quality and imaging quality into a Quality group (Q).
In contrast, dynamic degree shows little to no correlation with any other objective, indicating that it behaves independently.
This suggests that dynamic degree is in a trade-off relationship with the other objectives.
Based on this, we classified it as a standalone Dynamic group (D), allowing the model to focus on it independently during optimization.

\subsection{Pseudo Code}

The progressive multi-objective alignment (ProMoA) is formalized in Algorithm~\ref{alg:promoa}, which iteratively aligns the policy model through multiple stages.

\begin{algorithm*}[t]
\caption{Progressive Multi-Objective Alignment (ProMoA)}
\label{alg:promoa}
\textbf{Input:} Grouped reward functions $g_{1:N}$, Policy model $\pi_\theta$, Target accuracy $\alpha$, Max update threshold $T_{\text{max}}$, Temperature $\beta$, User prompt dataset $D_{user}$, SFT model $\pi_\theta^{SFT}$ \\
\textbf{Output:} Final aligned policy $\pi_\theta^*$
\\
\textbf{for} $s = 1$ to $N$ \textbf{do} \\
\hspace*{1.5em}Set $w_i \leftarrow 1/s$ for $i < s$; $w_s \leftarrow 1.5/s$\\
\hspace*{1.5em}\textbf{for each} prompt $p_0$ in $D_{user}$ \textbf{do} \\
\hspace*{3em}Generate two responses ${p^{'}_{0,1}}, {p^{'}_{0,2}}\sim \pi_\theta^{\text{SFT}}(\cdot \mid p_0)$\\
\hspace*{3em}Compute rewards: $R_{[s]}({p^{'}_{0,1}}) = \sum_{i=1}^{s} w_i g_i({p^{'}_{0,1}})$, 
$R_{[s]}({p^{'}_{0,2}}) = \sum_{i=1}^{s} w_i g_i({p^{'}_{0,2}})$\\
\hspace*{3em}Define win-loss: $(p_w, p_l) \leftarrow ({p^{'}_{0,1}}, {p^{'}_{0,2}})$ \textbf{if} $R_{[s]}({p^{'}_{0,1}}) > R_{[s]}({p^{'}_{0,2}})$ \textbf{else} $({p^{'}_{0,2}}, {p^{'}_{0,1}})$\\
\hspace*{3em}\textbf{add} $(p_0, p_w, p_l)$ to $\mathcal{D}^{(s)}$ \\
\hspace*{1.5em}\textbf{for} $t = 1$ to $T_{\text{max}}$ \textbf{do} \\
\hspace*{3em}Update $\pi_\theta$ by minimizing loss:\\
\hspace*{4.5em}$\displaystyle \mathcal{L}_{\text{DPO}}^{(s)} =
    -\mathbb{E}_{(p_0,p_w,p_l)\sim\mathcal{D}^{(s)}}
    \left[
      \log \sigma\left(
        \beta \log \frac{\pi_\theta(p_w \mid p_0)}{\pi_{\text{ref}}^{(s)}(p_w \mid p_0)}
        - \beta \log \frac{\pi_\theta(p_l \mid p_0)}{\pi_{\text{ref}}^{(s)}(p_l \mid p_0)}
      \right)
    \right]$\\
\hspace*{3em}Compute accuracy:\\
\hspace*{4.5em}$\displaystyle
    \text{Acc}^{(s)} = \frac{1}{|\mathcal{D}^{(s)}|} \!\!\!\!\!\!\!\!\!\!
    \sum_{(p_0,p_w,p_l)\sim\mathcal{D}^{(s)}} \!\!\!\!\!\!\!\!\!\!\mathbb{1}\left[
      \log \pi_\theta(p_w \mid p_0) >
      \log \pi_\theta(p_l \mid p_0)
    \right]$\\
\hspace*{3em}\textbf{if} $\text{Acc}^{(s)} \ge \alpha$ \textbf{then} \textbf{break} \\
\hspace*{3em}${\pi_{\text{ref}}^{(s)}} \leftarrow \pi_\theta$ for next stage \\
\textbf{return} $\pi_\theta^*$

\end{algorithm*}


\begin{figure}[H]
    \centering
    \includegraphics[width=0.8\linewidth]{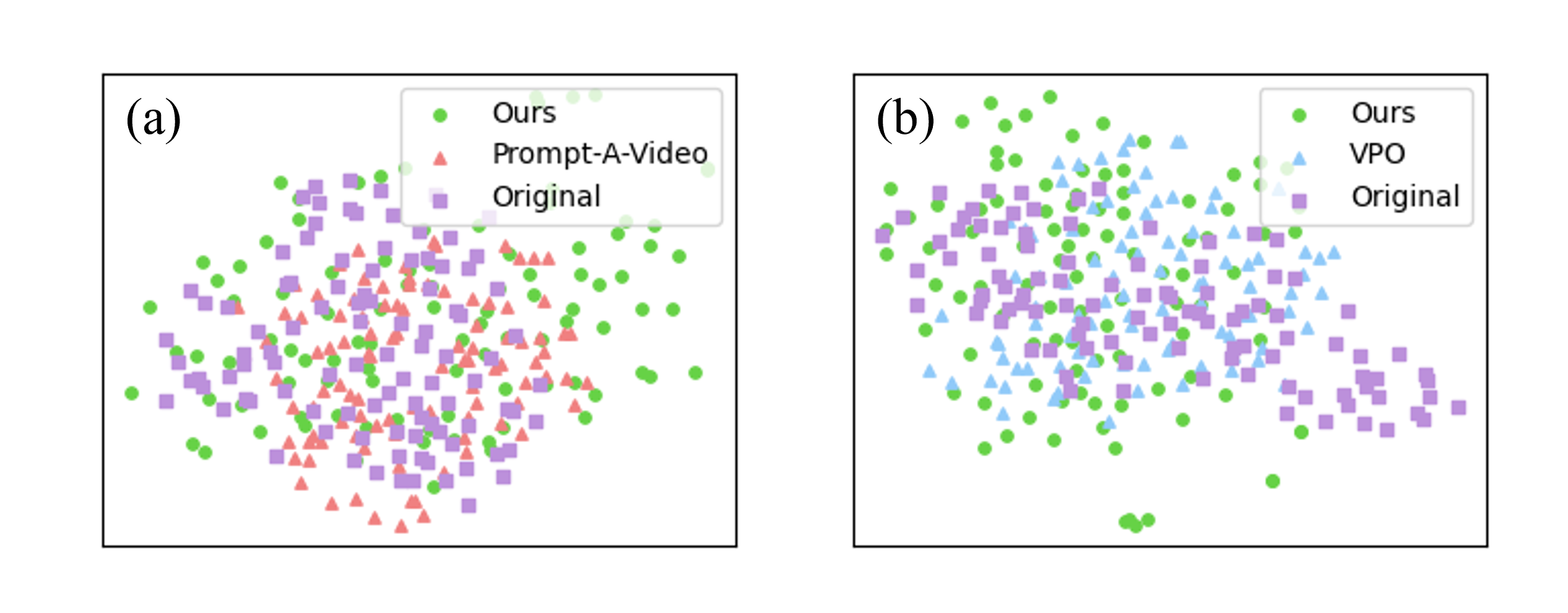}
    \caption{t-SNE visualization of prompt embeddings from refined prompts produced by our method, competing methods, and original user prompts.}
    \label{fig:prompt_tsne}
\end{figure}

\section{SFT Results}

\subsection{SFT Diversity from Prompt Embedding t-SNE}

To evaluate the diversity of prompts refined by our method, we visualize their embeddings using t-SNE. Specifically, we compare prompt embeddings from three sources: (1) original user-written prompts, (2) refined prompts from competing methods, Prompt-A-Video~\cite{prompt-a-video} and VPO~\cite{vpo}, which utilize uniform instructions, and (3) prompts refined by our method using context-aware dynamic instructions.
For embedding extraction, we follow the design of the CogVideoX model~\cite{cogvideox}, using the T5 encoder~\cite{t5} for prompt embeddings and the 3D VAE encoder~\cite{cogvideox} for video embeddings. To ensure fair comparison, we use the publicly available SFT datasets released by Prompt-A-Video and VPO. We apply our context-aware dynamic instruction to the original prompts in each dataset and analyze the resulting embedding distributions.
Fig.~\ref{fig:prompt_tsne} presents two t-SNE plots. In Fig.~\ref{fig:prompt_tsne}(a), our method is compared with Prompt-A-Video, and in Fig.~\ref{fig:prompt_tsne}(b), with VPO. In both cases, prompt embeddings refined by our method exhibit broader coverage across the embedding space relative to both the original prompts and the outputs of uniform instruction methods.
This indicates that context-aware dynamic instructions enable exploration of a broader prompt search space.
These results are consistent with the quantitative prompt diversity scores in Fig.~2 reported in the main paper.

\subsection{Video Quality Evaluation of SFT models}

In addition to the main paper Table 1, we present the VBench metric performance of each SFT model on the WebVid~\cite{webvid} and VBench test datasets in Table~\ref{tab:sft_vbench_table}.

\begin{table*}[h]
\centering
\small
\renewcommand{\arraystretch}{1.05}
\setlength{\tabcolsep}{3pt}
\resizebox{\textwidth}{!}{
\begin{tabular}{l|ccccc|c|ccccc|c}
\toprule
\textbf{Method}
& \multicolumn{6}{c|}{\textbf{WebVid}} & \multicolumn{6}{c}{\textbf{VBench}} \\
& \textbf{SC} & \textbf{BC} & \textbf{DY} & \textbf{AQ} & \textbf{IQ} & \textbf{Avg}
& \textbf{SC} & \textbf{BC} & \textbf{DY} & \textbf{AQ} & \textbf{IQ} & \textbf{Avg} \\
\hline
\multicolumn{9}{l}{\textit{\textbf{CogVideoX-2B}}} \\
\hline
Original         
&\underline{0.9388} & 0.9622 & \textbf{0.4713} &0.5372 &\underline{0.6101}& \underline{0.7039 }
&{0.9170}&0.9593&\textbf{0.5445}&0.5234&0.5519&0.6992 \\
Prompt-A-Video   
&0.9321&{0.9629}&\underline{0.4639}&{0.5418}&{0.5905}&{0.6982}
&{0.9104}&0.9609&0.5231&\underline{0.5673}&0.5584&\underline{0.7040}\\
VPO              
&{0.9284}&\underline{0.9645}&0.4402&\textbf{0.5651}&{0.5905}&0.6977
&\underline{0.9330}&\textbf{0.9687}&0.4529&\textbf{0.5771}&\underline{0.5664}&0.6996\\\hline
Ours             
&\textbf{0.9410}&\textbf{0.9667}&{0.4601}&\underline{0.5451}&\textbf{0.6130}&\textbf{0.7052}
&\textbf{0.9392}&\underline{0.9682}&\underline{0.5418}&0.5536&\textbf{0.5695}&\textbf{0.7145}\\

\hline
\multicolumn{9}{l}{\textit{\textbf{CogVideoX-5B}}} \\
\hline
Original         
&0.9369&\underline{0.9730}&0.3381&\textbf{0.5488}&\textbf{0.5905}&\textbf{0.6775}
&\underline{0.9297}&\underline{0.9729}&\underline{0.4016}&\textbf{0.5473}&\textbf{0.5821}&\textbf{0.6867}\\
Prompt-A-Video   
&0.9301&0.9678&\underline{0.3653}&\underline{0.5367}&0.5518&0.6703
&0.9242&{0.9706}&{0.3382}&\underline{0.5458}&{0.5173}&{0.6592}\\
VPO              
&\textbf{0.9406}&\textbf{0.9737}&0.3080&0.5286&0.5679&0.6638
&\textbf{0.9392}&\textbf{0.9746}&0.3188&0.5449&\underline{0.5430}&0.6641\\\hline
Ours             
&\underline{0.9384}&0.9707&\textbf{0.3673}&{0.5282}&\underline{0.5690}&\underline{0.6747}
&0.9150&0.9688&\textbf{0.4857}&{0.5309}&0.5321&\underline{0.6865}\\
\hline
\multicolumn{9}{l}{\textit{\textbf{Open-Sora}}} \\
\hline
Original         
&\underline{0.9146}&\underline{0.9549}&\underline{0.2265}&\underline{0.4883}&\textbf{0.6073}&\textbf{0.6383}
&0.8710&\underline{0.9458}&\textbf{0.3604}&{0.4857}&\underline{0.5440}&\textbf{0.6414}\\
Prompt-A-Video   
&\textbf{0.9301}&\textbf{0.9586}&0.1508&0.4797&\underline{0.6001}&{0.6239}
&\textbf{0.9160}&\textbf{0.9595}&{0.2282}&\underline{0.4893}&\textbf{0.5571}&{0.6300}
\\\hline
Ours             
&0.9057&0.9490&\textbf{0.2287}&\textbf{0.4998}&{0.5860}&\underline{0.6338}
&\underline{0.8717}&0.9455&\underline{0.3225}&\textbf{0.4918}&0.5343&\underline{0.6332}
\\

\bottomrule
\end{tabular}}

\caption{Comparison of video quality metrics on WebVid and VBench datasets across SFT models from different video prompt optimization methods. Best results are in \textbf{bold}, second best are \underline{underlined}.
\label{tab:sft_vbench_table}}
\end{table*}

Across both CogVideoX and Open-Sora video models, our SFT model, trained with a Diversity-aware SFT dataset that explores a broad range of objective directions, consistently achieves the best or second-best average performance.

In contrast, Prompt-A-Video shows consistent underperformance relative to the original prompts across both backbones, with particularly large drops in dynamic degree (DY).
For CogVideoX, VPO exhibits a similar degradation pattern.
These results indicate that the SFT datasets used in these methods are biased toward a limited subset of objectives, leading to a narrow and imbalanced search space that generalizes poorly across different video generation architectures.

\section{Additional Results}

\subsection{Additional Results of Video Prompt Optimization Methods}
\noindent\textbf{Detailed Results of Video Prompt Optimization Methods}
As shown in Table~\ref{tab:main_table_ablation}, despite being state-of-the-art video prompt optimization methods, both Prompt-A-Video and VPO tend to exhibit lower performance on the dynamic degree (DY) metric on the CogVideoX models compared to the base language model LLaMA-3-8B~\cite{llama}, which does not apply any prompt alignment. 
This trend of underperformance extends to the Open-Sora model, where Prompt-A-Video again exhibits a significant drop in the dynamic degree (DY) metric.
Although a direct comparison with VPO on Open-Sora is not available due to the absence of publicly released Open-Sora–optimized checkpoints, the pattern observed on CogVideoX already highlights the same failure mode. This consistent failure, observed in both VPO and Prompt-A-Video on CogVideoX, and again in Prompt-A-Video on Open-Sora, strongly suggests that the lack of multi-objective awareness in these competing methods leads to overfitting on specific metrics while overlooking others.

\begin{table*}[!t]
\centering
\small
\renewcommand{\arraystretch}{1.05}
\setlength{\tabcolsep}{3pt}

\resizebox{\textwidth}{!}{
\begin{tabular}{l|ccccc|c|ccccc|c}
\toprule
\textbf{Method}
& \multicolumn{6}{c|}{\textbf{WebVid}} & \multicolumn{6}{c}{\textbf{VBench}} \\
& \textbf{SC} & \textbf{BC} & \textbf{DY} & \textbf{AQ} & \textbf{IQ} & \textbf{Avg}
& \textbf{SC} & \textbf{BC} & \textbf{DY} & \textbf{AQ} & \textbf{IQ} & \textbf{Avg} \\
\hline
\multicolumn{9}{l}{\textit{\textbf{CogVideoX-2B}}} \\
\hline
Original         
&\textbf{0.9388} & 0.9622 & 0.4713 &0.5372 &0.6101& 0.7039 
&{0.9183}&0.9593&\underline{0.5412}&0.5250&0.5492&0.6986 \\
LLaMA-3-8B
&0.9061&0.9540&\underline{0.4934}&0.5482&0.5904&0.6984
                 &0.8941&0.9536&0.5129&0.5627&0.5469&0.6940\\
Prompt-A-Video   &0.9348&\underline{0.9627}&0.4119&\textbf{0.6028}&\underline{0.6174}&\underline{0.7059}
&\textbf{0.9456}&\textbf{0.9669}&0.3384&\textbf{0.6473}&\textbf{0.6581}&\underline{0.7113}\\
VPO              &\underline{0.9353}&\textbf{0.9642}&0.3929&\underline{0.5751}&\textbf{0.6294}&0.6994
                 &0.9146&\underline{0.9638}&0.5114&\underline{0.5906}&{0.5535}&0.7068\\\hline
Ours             
&0.9191&0.9522&\textbf{0.5650}&0.5461&{0.5960}&\textbf{0.7157}
&\underline{0.9256}&0.9594&\textbf{0.6320}&0.5724&\underline{0.6021}&\textbf{0.7383}\\
\hline
\multicolumn{9}{l}{\textit{\textbf{CogVideoX-5B}}} \\
\hline
Original         &\underline{0.9369}&\underline{0.9730}&0.3381&0.5488&{0.5905}&0.6775
                 &\underline{0.9297}&\underline{0.9729}&0.4016&0.5473&0.5821&{0.6867}\\
LLaMA-3-8B
&0.9094&0.9604&\underline{0.3578}&0.5219&0.5385&0.6576
                 &0.9127&0.9635&\underline{0.4439}&0.5485&0.5023&0.6742\\
Prompt-A-Video   &\textbf{0.9554}&\textbf{0.9746}&0.2821&\textbf{0.6098}&\textbf{0.6362}&\underline{0.6916}
&\textbf{0.9474}&\textbf{0.9749}&0.3429&\textbf{0.6548}&\textbf{0.6568}&\underline{0.7154}\\
VPO              &0.9309&0.9697&0.3181&0.5648&0.5863&0.6740
                 &0.9296&0.9688&0.3241&{0.5655}&\underline{0.5834}&0.6743\\\hline
Ours             &0.9164&0.9579&\textbf{0.4653}&\underline{0.5664}&\underline{0.6090}&\textbf{0.7030}
&0.9162&0.9647&\textbf{0.5582}&\underline{0.5730}&0.5777&\textbf{0.7180}\\\hline
\multicolumn{9}{l}{\textit{\textbf{Open-Sora}}} \\
\hline
Original         &0.9146&0.9549&\underline{0.2265}&0.4883&{0.6073}&\underline{0.6383}
                 &0.8710&0.9458&\textbf{0.3604}&0.4857&0.5440&{0.6414}\\
LLaMA-3-8B&
0.9193&0.9533&0.1501&\underline{0.4920}&\underline{0.6203}&0.6270
                 &\underline{0.9104}&\underline{0.9554}&0.1676&0.4944&0.5775&0.6211\\
Prompt-A-Video   &\textbf{0.9401}&\textbf{0.9589}&0.1359&0.4795&0.6142&0.6257
&\textbf{0.9338}&\textbf{0.9605}&0.1614&\textbf{0.5361}&\textbf{0.6278}&\underline{0.6439}\\
\hline
Ours             &\underline{0.9248}&\underline{0.9585}&\textbf{0.2615}&\textbf{0.5309}&\textbf{0.6382}&\textbf{0.6628}
&0.9063&0.9546&\underline{0.3059}&\underline{0.5298}&\underline{0.5988}&\textbf{0.6591}\\
\bottomrule
\end{tabular}}

\caption{Comparison of video quality metrics on WebVid and VBench datasets among video prompt optimization frameworks. Best results are in \textbf{bold}, second best are \underline{underlined}.}
\label{tab:main_table_ablation}
\end{table*}


In contrast, our proposed ProMoA-VPO demonstrates a more robust and balanced performance. It consistently achieves the highest average performance across all baselines under CogVideoX and Open-Sora. 
Notably, the performance improvements across these dimensions are consistent with the higher hypervolume (HV) and R2 scores reported in Table 2 of the main paper, further supporting the claim that our method provides a closer approximation to the Pareto front.

\begin{figure}[H]
    \centering
    \includegraphics[width=0.5\linewidth]{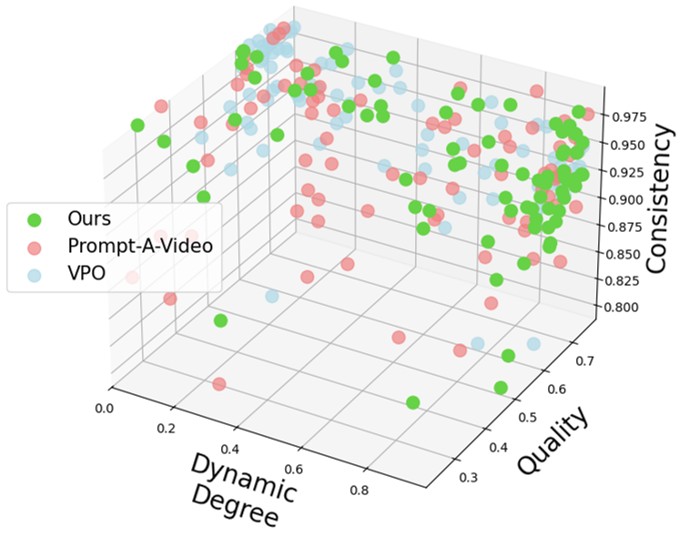}
    \caption{Pareto front visualization of video results generated from prompts refined by our method and competing methods.}
    \label{fig:supp_pareto_front}
\end{figure}

This finding is further supported by Fig.~\ref{fig:supp_pareto_front}, where the Pareto front shows that the points produced by our method are more densely concentrated in the upper right region, visually demonstrating the superior MOA performance of the proposed approach.

{
\setlength{\intextsep}{2pt}
\begin{table}[!h]
\centering
\renewcommand{\arraystretch}{1.35}
\resizebox{0.4\linewidth}{!}{
\begin{tabular}{lccc}
\toprule
Order & Avg ($\uparrow$) & HV ($\uparrow$) & R2 ($\downarrow$) \\
\midrule
AQ-SC-IQ-BC-DD & 0.6784 & 0.6883 & 0.9183 \\
BC-IQ-AQ-SC-DD & 0.6664 & 0.6906 & 0.9045 \\
IQ-DD-SC-BC-AQ & 0.6615 & 0.7060 & 0.8994 \\
DD-AQ-SC-BC-IQ & \textbf{0.6828} & \textbf{0.7069} & \textbf{0.8954} \\
\bottomrule
\end{tabular}
}
\caption{No-grouping random-order results on CogVideoX-2B of VBench.}
\label{tab:no-grouping}
\end{table}
}

\noindent \textbf{No-grouping random-order analysis}
To further examine whether our objective grouping and ordering design is guided by the objective structure, we conduct a no-grouping random-order analysis in Table~\ref{tab:no-grouping}.
In this control setting, we remove the proposed objective grouping and perform progressive alignment over individual objectives under different random orders.
This allows us to test whether the ordering trend observed in the grouped setting of main paper Table~5 also appears at the individual-objective level.

As a result, we observe a consistent trend across the grouped and no-grouping settings.
Among the tested no-grouping orders, the DD-first order achieves the best performance, obtaining the highest Avg and HV and the lowest R2.
This does not mean that DD is manually selected as the first objective. 
Rather, our correlation analysis identifies DD as the objective with the most distinct relationship to the others.
Since DD is negatively correlated with the remaining objectives, it represents a relatively harder and more conflicting reward direction.
Addressing such an objective early allows the model to allocate sufficient learning capacity to this direction before more strongly correlated quality- and consistency-oriented objectives dominate the training signal, thereby leading to a more balanced progressive alignment process.

Importantly, ordering alone cannot fully explain the benefit of ProMoA.
Compared with the grouped Progressive MOA result in main paper Table 5, even the best no-grouping order achieves a lower Avg score.
This indicates that objective grouping provides an additional benefit beyond selecting a favorable order.
By aligning correlated objectives together, ProMoA provides a more coherent learning signal and achieves more effective progressive MOA than individual-objective scheduling.
Therefore, the no-grouping analysis supports both the correlation-guided ordering principle and the meaningful role of objective grouping.

\begin{table*}[!htb]
\centering
\renewcommand{\arraystretch}{1.05}
\setlength{\tabcolsep}{3pt}
\resizebox{0.5\textwidth}{!}{
\begin{tabular}{l|cc|cc}
\toprule
\textbf{Method}
& \multicolumn{2}{c|}{\textbf{WebVid}}
& \multicolumn{2}{c}{\textbf{VBench}} \\
& \textbf{BERTScore$\uparrow$} & \textbf{ViCLIP$\uparrow$}
& \textbf{BERTScore$\uparrow$} & \textbf{ViCLIP$\uparrow$} \\
\midrule

\multicolumn{5}{l}{\textit{\textbf{CogVideoX-2B}}} \\
\midrule
Original         & -- & 0.2699 & -- & 0.2706 \\
LLaMA-3-8B            & 0.8493 & 0.2637 & \underline{0.8521} & 0.2829 \\
Prompt-A-Video   & 0.8435 & 0.2716 & 0.8507 & \underline{0.2853} \\
VPO              & \underline{0.8507} & \textbf{0.2888} & 0.8439 & 0.2819 \\\hline
Ours             & \textbf{0.8770} & \underline{0.2821} & \textbf{0.8776} & \textbf{0.2874} \\
\midrule

\multicolumn{5}{l}{\textit{\textbf{CogVideoX-5B}}} \\
\midrule
Original         & -- & 0.2738 & -- & 0.2674 \\
LLaMA-3-8B            & 0.8493 & 0.2546 & 0.8516 & 0.2665 \\
Prompt-A-Video   & 0.8437 & 0.2782 & 0.8435 & \underline{0.2806} \\
VPO              & \underline{0.8512} & \textbf{0.2849} & \underline{0.8519} & 0.2799 \\\hline
Ours             & \textbf{0.8536} & \underline{0.2826} & \textbf{0.8543} & \textbf{0.2824} \\
\midrule

\multicolumn{5}{l}{\textit{\textbf{Open-Sora}}} \\
\midrule
Original         & -- & \textbf{0.2873} & -- & \underline{0.2825} \\
LLaMA-3-8B            & 0.8442 & 0.2432 & 0.8489 & 0.2534 \\
Prompt-A-Video   & \underline{0.8604} & 0.2760 & \underline{0.8600} & 0.2822 \\\hline
Ours             & \textbf{0.8862} & \underline{0.2836} & \textbf{0.8847} & \textbf{0.2952} \\
\bottomrule
\end{tabular}}
\caption{Comparison of BERTScore and ViCLIP Score on the WebVid and VBench datasets across different video prompt optimization frameworks. Best results are in \textbf{bold}, and second-best results are \underline{underlined}.}
\label{tab:semantic_vclip}
\end{table*}

\noindent\textbf{Analysis of Semantic Preservation and Text-Video Alignment}
We further examine whether ProMoA-VPO preserves the semantic intent of the original prompt while maintaining strong text-video alignment after optimization. As an additional validation beyond the main optimization objectives, we report BERTScore~\cite{bertscore} and ViCLIP Score~\cite{vclip} on the WebVid and VBench datasets. BERTScore measures semantic similarity between the original and optimized prompts using token-level contextual embeddings, allowing us to assess whether refinement preserves the original meaning despite lexical changes. ViCLIP Score, computed using ViCLIP~\cite{vclip}, measures the similarity between the optimized prompt and the generated video in a shared vision-language embedding space, thereby evaluating text-video alignment after refinement. As shown in Table~\ref{tab:semantic_vclip}, our method consistently achieves the highest BERTScore across all video models and remains competitive in ViCLIP Score across all settings, achieving the best performance in several cases. Although some baselines obtain slightly higher ViCLIP Scores for particular models, the overall results suggest that ProMoA-VPO achieves a favorable balance between preserving the original prompt semantics and maintaining strong text-video alignment. These findings are also in line with the human evaluation results in the main paper Fig. 4, suggesting that the improvements observed in these quantitative analyses are also reflected in human preferences.

\begin{figure}[H]
    \centering
    \includegraphics[width=1\linewidth]{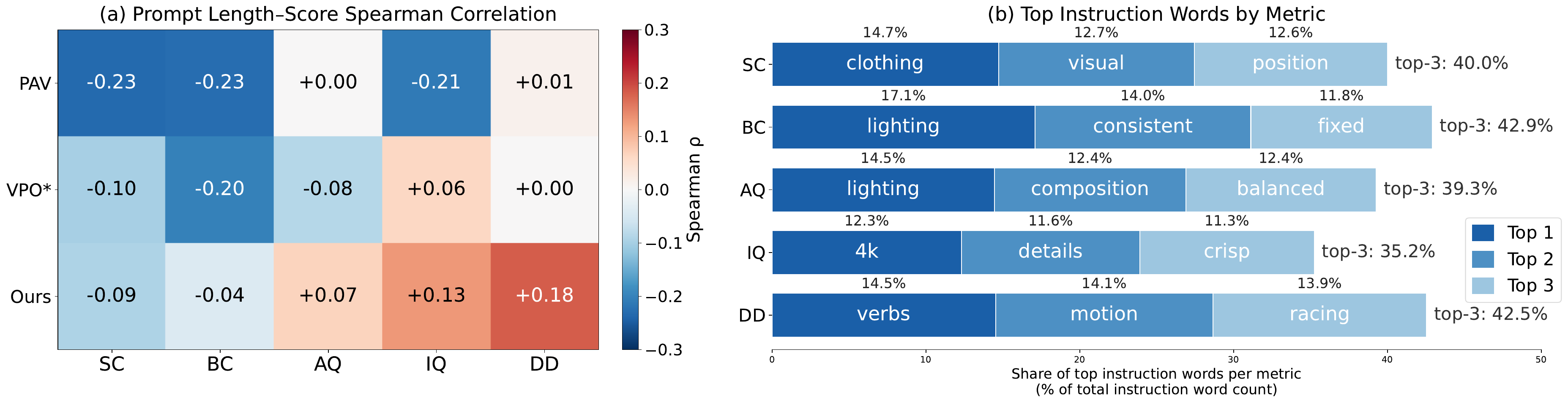}
    \caption{Prompt length-score correlation and metric-specific instruction word analysis. PAV: Prompt-A-Video~\cite{prompt-a-video}, VPO\textsuperscript{*}: \cite{vpo}}
    \label{fig:prompt_analysis}
\end{figure}
\noindent\textbf{Analysis of refined prompt length}
We conduct this analysis to better understand the relationship between prompt refinement, prompt length, instruction quality, and performance. Since prompt refinement often produces longer prompts by adding more detailed instructions, it is important to examine whether the performance gain comes simply from the increased amount of textual information or from genuinely improved instruction quality. Although longer prompts may contain richer details and have the potential to improve generation quality, increased prompt length does not necessarily mean an increase in useful information. A longer prompt may include metric-relevant details, but it can also introduce redundant, irrelevant, or even conflicting instructions. Thus, we aim to distinguish whether the improvement comes from longer prompts themselves or from selecting and utilizing instructions that are truly relevant to each metric.

To investigate this, we analyze the Spearman correlation between prompt length and each evaluation metric, as shown in Fig.~\ref{fig:prompt_analysis}(a). The results show that existing methods, PAV and VPO*, often exhibit negative correlations between prompt length and performance. For example, PAV shows negative correlations for SC, BC, and IQ, while VPO* shows negative correlations for SC, BC, and AQ. This indicates that longer prompts do not necessarily lead to better performance, and that more textual information is not always beneficial. In contrast, Ours mitigates the negative correlations for SC and BC and shows positive correlations for AQ, IQ, and DD, suggesting that our method better utilizes additional information when it is aligned with the target metric.

Additionally, we analyze the top instruction words for each metric to identify the semantic cues emphasized by different evaluation criteria (Fig.~\ref{fig:prompt_analysis}(b)). SC is mainly associated with appearance-related cues such as clothing and visual, while BC is linked to consistency-related cues such as lighting and consistent. AQ focuses on aesthetic composition cues such as lighting and composition, IQ is related to image-quality cues such as 4k and details, and DD is strongly connected to motion-related cues such as verbs and motion. These metric-specific word distributions suggest that performance is not determined simply by prompt length, but by whether the prompt contains instructions that are relevant and well aligned with each metric. Therefore, the improvement of our method can be interpreted as the result of concise yet effective metric-specific instruction construction, rather than prompt verbosity.

\begin{table*}[!t]
\centering
\small
\renewcommand{\arraystretch}{1.05}
\setlength{\tabcolsep}{5pt}
\resizebox{\textwidth}{!}{
\begin{tabular}{l|ccccc|c|ccccc|c}
\toprule
\textbf{Method}
& \multicolumn{6}{c|}{\textbf{WebVid}} & \multicolumn{6}{c}{\textbf{VBench}} \\
& \textbf{SC} & \textbf{BC} & \textbf{DY} & \textbf{AQ} & \textbf{IQ} & \textbf{Avg}
& \textbf{SC} & \textbf{BC} & \textbf{DY} & \textbf{AQ} & \textbf{IQ} & \textbf{Avg} \\
\hline
\multicolumn{13}{l}{\textit{\textbf{CogVideoX-2B}}} \\
\hline
Original         
&0.9388 & 0.9622 & 0.4713 &0.5372 &0.6101& 0.7039 
&{0.9183}&0.9593&{0.5412}&0.5250&0.5492&0.6986 \\
DPO              
&\textbf{0.9433}&\underline{0.9647}&0.4906&\textbf{0.5478}&\textbf{0.6222}&\underline{0.7137}
&0.9323&\textbf{0.9676}&0.5090&0.5468&0.5619&0.7035\\
SimPO            &\underline{0.9393}&\textbf{0.9652}&0.4484&{0.5442}&\underline{0.6146}&0.7023
&\underline{0.9365}&\underline{0.9658}&0.4741&\underline{0.5530}&\underline{0.5857}&0.7030\\
MODPO            &0.9244&0.9589&\underline{0.5086}&0.5399&0.6029&0.7069
&0.9263&0.9621&\underline{0.5537}&0.5521&0.5687&\underline{0.7126}\\
AMoPO            &0.9347&0.9610&0.4931&0.5345&0.6089&0.7064
&\textbf{0.9370}&0.9646&0.4800&0.5518&{0.5834}&0.7034\\\hline
Ours           
&0.9191&0.9522&\textbf{0.5650}&\underline{0.5461}&{0.5960}&\textbf{0.7157}
&{0.9256}&0.9594&\textbf{0.6320}&\textbf{0.5724}&\textbf{0.6021}&\textbf{0.7383}\\
\hline
\multicolumn{13}{l}{\textit{\textbf{CogVideoX-5B}}} \\
\hline
Original         &0.9369&\textbf{0.9730}&0.3381&\underline{0.5488}&\underline{0.5905}&\underline{0.6775}
                 &\textbf{0.9297}&\textbf{0.9729}&0.4016&0.5473&\textbf{0.5821}&{0.6867}\\
DPO              
&\underline{0.9393}&\underline{0.9714}&0.3612&0.5242&0.5626&0.6717
&0.9234&0.9680&\underline{0.5176}&0.5289&0.5309&\underline{0.6938} \\
SimPO            
&0.9347&0.9698&0.3821&0.5200&0.5563&0.6726
&\underline{0.9240}&\underline{0.9697}&0.4804&0.5315&0.5206&0.6852\\
MODPO            
&0.9192&0.9603&\underline{0.3827}&0.5347&0.5504&0.6695
                 &0.9191&0.9662&0.4635&\underline{0.5629}&0.5487&0.6921\\
AMoPO            &\textbf{0.9403}&0.9711&0.3435&0.5464&0.5690&0.6741
&0.9224&0.9668&0.5018&0.5467&0.5180&0.6911\\\hline
Ours             &0.9164&0.9579&\textbf{0.4653}&\textbf{0.5664}&\textbf{0.6090}&\textbf{0.7030}
&0.9162&0.9647&\textbf{0.5582}&\textbf{0.5730}&\underline{0.5777}&\textbf{0.7180}\\
\hline
\multicolumn{13}{l}{\textit{\textbf{Open-Sora}}} \\
\hline
Original          &\underline{0.9146}&\underline{0.9549}&0.2265&\underline{0.4883}&\underline{0.6073}&\underline{0.6383}
                 &0.8710&\underline{0.9458}&\textbf{0.3604}&0.4857&0.5440&\underline{0.6414}\\
DPO              
&0.9060&0.9493&0.1879&0.4743&0.6019&0.6239
&0.8835&0.9437&0.2684&0.4862&\underline{0.5835}&0.6331 \\
SimPO            
&0.9041&0.9478&0.2332&0.4732&0.5957&0.6308
&\underline{0.8855}&0.9434&0.2918&0.4985&0.5660&0.6370\\
MODPO            
&0.8712&0.9339&0.2217&0.4580&0.5864&0.6142
                 &0.8441&0.9322&0.2629&0.4686&0.5367&0.6089\\
AMoPO            &0.9035&0.9496&\underline{0.2385}&0.4658&0.5959&0.6307
&0.8847&0.9453&0.2833&\underline{0.5071}&0.5755&0.6392\\\hline
Ours             &\textbf{0.9248}&\textbf{0.9585}&\textbf{0.2615}&\textbf{0.5309}&\textbf{0.6382}&\textbf{0.6628}
&\textbf{0.9063}&\textbf{0.9546}&\underline{0.3059}&\textbf{0.5298}&\textbf{0.5988}&\textbf{0.6591}\\

\bottomrule
\end{tabular}}
\caption{Comparison of video quality metrics on WebVid and VBench datasets using various multi-objective alignment strategies trained on our DPO dataset. Best results are in \textbf{bold}, second best are \underline{underlined}.}
\label{tab:table_loss_ablation}
\end{table*}

\subsection{Additional Results of Alignment Methods}
\noindent\textbf{Comparison of Alignment Methods} Table~\ref{tab:table_loss_ablation} summarizes the performance of each video quality metric within each objective group presented in the main paper Table 3.
The proposed method achieves the best average performance and remains highly competitive in the WebVid dataset using CogVideoX-2B.
This outcome is further attributed to our progressive alignment strategy, which notably results in high scores for dynamic degree (DY).
These findings are consistent with the main paper Table 3, where our method demonstrates the highest HV and R2 scores, indicating its balanced optimization across diverse objectives without bias.
In contrast, existing alignment methods struggle with the multi-objective nature of video prompt optimization.
Because DPO, SimPO, and MODPO perform single-stage alignment, they tend to over-optimize certain metrics while sacrificing dynamic degree (DY). Although AMoPO introduces sample-specific weights, it still follows a single-stage alignment framework and therefore remains limited in effectively coordinating conflicting objectives.
By grouping correlated objectives and aligning them progressively, ProMoA-VPO achieves more stable and balanced optimization across all metrics.

\noindent\textbf{Training Wall-Clock Time}
For a fair comparison of training efficiency across alignment methods, we measured the total wall-clock time required to complete full alignment training on the same NVIDIA RTX A6000 GPU. DPO and SimPO each took 11 minutes, whereas AMoPO and MODPO required 45 and 28 minutes, respectively.
Under the ProMoA, our method required a total of 65 minutes for full alignment training.



\begin{table*}[!htb]
\centering
\small
\renewcommand{\arraystretch}{1.05}
\setlength{\tabcolsep}{3pt}

\resizebox{\textwidth}{!}{
\begin{tabular}{l|ccccc|c|ccccc|c}
\toprule
\textbf{Method}
& \multicolumn{6}{c|}{\textbf{WebVid}} & \multicolumn{6}{c}{\textbf{VBench}} \\
& \textbf{SC} & \textbf{BC} & \textbf{DY} & \textbf{AQ} & \textbf{IQ} & \textbf{Avg}
& \textbf{SC} & \textbf{BC} & \textbf{DY} & \textbf{AQ} & \textbf{IQ} & \textbf{Avg} \\
\hline
\multicolumn{9}{l}{\textit{\textbf{HunyuanVideo}}} \\
\hline
Original
&0.9559 & \textbf{0.9702} & \underline{0.2314} & 0.5834 & 0.5821 & 0.6646
&\textbf{0.9610} & \underline{0.9683} & 0.1404 & 0.5917 & \textbf{0.6359} & 0.6595 \\
LLaMA-3-8B
&0.9486 & 0.9624 & 0.2259 & 0.6025 & 0.6049 & 0.6689
&0.9352 & 0.9564 & \underline{0.2527} & 0.5935 & 0.6309 & \textbf{0.6737} \\
Prompt-A-Video
&\underline{0.9572} & 0.9666 & 0.1372 & \textbf{0.6688} & \textbf{0.6252} & \underline{0.6710}
&0.9492 & 0.9577 & 0.1412 & \textbf{0.6226} & \underline{0.6347} & 0.6611 \\
VPO
&\textbf{0.9600} & \underline{0.9697} & 0.1600 & \underline{0.6407} & \underline{0.6187} & 0.6698
&\underline{0.9557} & \textbf{0.9689} & 0.1611 & \underline{0.6088} & 0.6328 & 0.6655 \\
\hline
Ours
&0.9384 & 0.9572 & \textbf{0.3225} & 0.6079 & 0.6028 & \textbf{0.6857}
&0.9402 & 0.9547 & \textbf{0.2753} & 0.5781 & 0.6171 & \underline{0.6731} \\
\hline
\multicolumn{9}{l}{\textit{\textbf{Wan2.2}}} \\
\hline
Original
&0.9628 &0.9638 &0.1386 &0.5753 &\underline{0.7247} &0.6730
&0.9595 &0.9652 &0.1152 &0.5838 &0.7226 &0.6693 \\
LLaMA-3-8B
&0.9547&\underline{0.9737}&\underline{0.2173}&0.6026&0.6660&\underline{0.6829}
&0.9469&0.9592&\underline{0.1926}&0.5917&0.6950&0.6771\\
Prompt-A-Video
&\textbf{0.9682}&0.9708&0.0679&\textbf{0.6784}&\textbf{0.7260}&0.6823
&\textbf{0.9697}&\textbf{0.9716}&0.0916&\textbf{0.6350}&\textbf{0.7283}&\underline{0.6793}\\
VPO
&\underline{0.9655}&\textbf{0.9745}&0.0936&\underline{0.6265}&0.7088&0.6738
&\underline{0.9664}&\underline{0.9706}&0.1002&\underline{0.6052}&\underline{0.7051}&0.6695\\\hline
Ours
&0.9395&0.9641&\textbf{0.3357}&0.5788&0.6841&\textbf{0.7004}
&0.9603&0.9693&\textbf{0.2085}&0.5726&0.6917&\textbf{0.6805}\\
\hline
\end{tabular}}

\caption{Comparison of video quality metrics on the WebVid and VBench datasets under zero-shot evaluation. Best results are in \textbf{bold} and second-best are \underline{underlined}.}
\label{tab:zeroshot_table}
\end{table*}

\subsection{Additional Results of Zero-shot Evaluation}{Table~\ref{tab:zeroshot_table} summarizes the performance of each video quality metric within each objective group, following the evaluation perspective in the main paper Table 4. 
In this zero-shot setting, we use prompts refined with CogVideoX-2B and directly evaluate them on unseen T2V models, HunyuanVideo and Wan2.2, without further adaptation. 
This setting allows us to examine whether ProMoA-VPO captures a model-agnostic prompt refinement strategy, rather than improvements tied to a specific video model. ProMoA-VPO achieves the best average performance in most cases and consistently obtains the highest dynamic degree (DY) across all settings. These observations are also consistent with the main paper Table 4, where our method achieves the highest HV and R2 scores, indicating more balanced optimization across diverse objectives. Overall, the results suggest that the proposed progressive alignment strategy generalizes effectively to unseen T2V models without relying on model-specific overfitting.

\section{Prompt Diversity Evaluation Metric}

To evaluate the diversity of generated prompts, we employ four standard metrics that quantify variation from different linguistic and representational perspectives: cosine similarity (Cos), self-BLEU (BLEU), distinct-1 (D1), and distinct-2 (D2). Each metric is explained below.

\noindent\textbf{Cosine Similarity (Cos)} 
Cosine similarity measures semantic closeness between prompt embeddings. Let $h_i$ denote the embedding of the $i$-th prompt among $n$ prompts. The intra-group average cosine similarity is computed as:
\[
\text{Cos} = \frac{2}{n(n - 1)} \sum_{i=1}^{n} \sum_{j=i+1}^{n} \frac{h_i \cdot h_j}{\|h_i\| \|h_j\|}.
\]
Embeddings are typically derived from pretrained language models such as T5. A lower cosine score indicates greater semantic spread across prompts.  
This metric primarily captures semantic diversity.

\noindent\textbf{Self-BLEU (BLEU)} 
Self-BLEU~\cite{BLEU} evaluates how similar each prompt is to the rest within a group. For each prompt $p_i$, BLEU is computed against all other prompts $\{p_j\}_{j \ne i}$ as references:
\[
\text{Self-BLEU} = \frac{1}{n} \sum_{i=1}^{n} \text{BLEU}(p_i, \{p_j\}_{j \ne i}).
\]
A higher self-BLEU score suggests greater overlap and thus less variation among prompts.  
This metric is sensitive to both semantic and syntactic diversity.

\noindent\textbf{Distinct-n (D1, D2)} 
The distinct-$n$ metrics~\cite{Distinct} measure the lexical diversity of a set of prompts by computing the ratio of unique $n$-grams to the total number of $n$-grams. Specifically, we report Distinct-1 and Distinct-2, corresponding to unigrams and bigrams, respectively:
\[
\text{Distinct-}n = \frac{|\text{unique } n\text{-grams}|}{|\text{total } n\text{-grams}|}.
\]
A higher distinct-1 value reflects more varied vocabulary usage, while distinct-2 captures diversity in local phrase structures and word sequences.  
Both metrics quantify syntactic diversity.

\begin{figure}[H]
    \centering
    \includegraphics[width=0.35\linewidth]{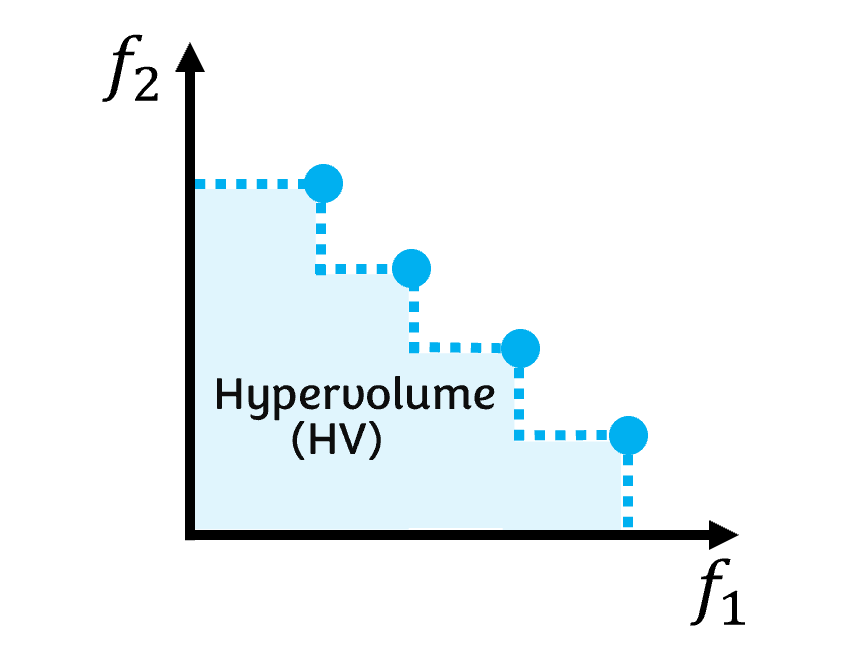}
    \caption{Visualization of the hypervolume (HV) metric.}
    \label{fig:HV}
\end{figure}

\section{Pareto Front Evaluation Metric}

\noindent\textbf{Hypervolume}  The hypervolume (HV) indicator~\cite{hypervolume}, denoted as $I_H$, measures the volume of the objective space that is weakly dominated by a set of non-dominated solutions $\mathcal{P}$ and bounded by a reference point $z^r$. The reference point is chosen to be worse than all solutions in $\mathcal{P}$ along every objective dimension, thereby defining the limit of the region of interest.
Formally, the hypervolume is defined as:
\begin{equation*}
I_H(\mathcal{P}, z^r) = \text{Vol} \left( \bigcup_{p \in \mathcal{P}} [p, z^r] \right),
\end{equation*}
where $[p, z^r]$ denotes the hyperrectangle formed by each solution $p$ and the reference point $z^r$. This formulation captures the union of all such hyperrectangles, effectively representing the portion of the objective space that is simultaneously dominated by $\mathcal{P}$ and lies within the bounding region set by $z^r$.
A higher HV value indicates better overall performance, as it reflects a larger coverage of the objective space. In this study, since all objectives are normalized to the range $[0, 1]$, the reference point is set to the origin (e.g., $(0, 0)$ in 2D or $(0, 0, 0)$ in 3D). Fig.~\ref{fig:HV} illustrates this concept, where the blue points denote the non-dominated solutions and the shaded region corresponds to the hypervolume.

\noindent\textbf{R2} The R2 indicator~\cite{R2} is a performance metric used in multi-objective optimization to evaluate how well a solution set $\mathcal{P}$ approximates the Pareto front, based on a set of predefined weight vectors. In contrast to the HV indicator that measures dominated volume, the R2 indicator assesses how closely $\mathcal{P}$ aligns with an ideal point across various objective weightings. Lower R2 values reflect better alignment with optimal trade-offs.
Formally, given a set of normalized weight vectors $\mathcal{W}$ where each $\mathbf{w} = (w_1, w_2, \ldots, w_m)$ satisfies $w_i \geq 0$ and $\sum_{i=1}^m w_i = 1$, the R2 indicator is computed as:
\[
R2(\mathcal{P}, \mathcal{W}) = \max_{\mathbf{w} \in \mathcal{W}} \min_{\mathbf{p} \in \mathcal{P}} \left( \sum_{i=1}^{m} w_i \cdot \left[ f_i^*(\mathbf{p}) - f_i(\mathbf{p}) \right] \right),
\]
where $f_i(\mathbf{p})$ denotes the value of the $i$-th objective for solution $\mathbf{p}$, and $f_i^*(\mathbf{p})$ corresponds to the ideal value for that objective. This formulation measures the weighted deviation from the ideal point for each weight vector and selects the worst-case (maximum) value across all $\mathbf{w} \in \mathcal{W}$.
In essence, the R2 indicator captures the most unfavorable performance across all trade-off directions defined by $\mathcal{W}$. A smaller R2 value indicates that the solution set $\mathcal{P}$ remains consistently close to the ideal point, thereby offering a more balanced and desirable Pareto approximation.

\section{Implementation Details}
\noindent\textbf{Video Generation Settings}
All CogVideoX experiments generated 6-second videos at 8 FPS with a resolution of 720$\times$480, while Open-Sora experiments generated 2-second videos at 24 FPS with a resolution of 720$\times$1280, following the official inference settings.
For zero-shot evaluation, we generate 3-second, 24 FPS videos using HunyuanVideo~\cite{hunyuanvideo} at $540\times960$, and Wan2.2~\cite{wan2025wan} at $1280\times704$.

\noindent\textbf{SFT Training Configuration}
Our proposed ProMoA-VPO framework employs a learning rate of 1e-4 for SFT training, with 8 epochs for CogVideoX-2B and 10 epochs for CogVideoX-5B. 
The warmup ratio was set to 0.1, and the training batch size was 8.
The Open-Sora model was trained using the same configuration as CogVideoX-2B.

\noindent\textbf{ProMoA Training Configuration}
For DPO training, each stage was trained on around 1000 DPO pairs, with learning rates set to 5e-6, 5e-6, and 1e-6, respectively.
The training batch size was set to 8, the preference coefficient $\beta$ was set to 0.1, and the maximum number of training steps was fixed at 2000 for all stages.
The accuracy threshold was set to 0.9 for CogVideoX and Open-Sora.
The user prompts used during both the SFT and DPO stages were sampled from the VidProM~\cite{vidprom} dataset. To ensure safety and quality, harmful or inappropriate prompts were automatically filtered out using a GLM-9B~\cite{glm}. The random seed was set to 42 for all SFT and MOA experiments.


\noindent\textbf{Evaluation of Video Prompt Optimization Baselines}
For video prompt optimization comparison, Prompt-A-Video and VPO were evaluated using the official model weights released on Hugging Face without further fine-tuning.

\noindent\textbf{Preference Alignment Methods Training Configuration.}

For the comparison between different preference alignment methods, we evaluated DPO, SimPO, AMoPO, and MODPO using their commonly adopted training configurations.
DPO was trained with a preference coefficient $\beta$ of 0.1.
MODPO used the same $\beta$ value.
In this setup, the dynamic degree objective was prioritized with a weight of 0.5, while the remaining objectives were each assigned a weight of 0.1. 
SimPO and AMoPO were both trained with a preference coefficient $\beta$ of 0.8.
Additionally, both methods used an extra hyperparameter $\gamma$, set to 2.

\section{Video Visualization Results}
Figures~\ref{fig:sup_example1}--\ref{fig:sup_example17} show frames from video prompt optimization and zero-shot evaluation, including examples used in the human evaluation.

\section{GPU Details}
All experiments were conducted using 1 NVIDIA H100 GPU and 10 NVIDIA A6000 GPUs. Notably, ProMoA is efficient enough to be trained even on a single A6000 GPU.

\section{Ablation Study}

\begin{table*}[!thb]
\centering
\small
\renewcommand{\arraystretch}{1.05}
\setlength{\tabcolsep}{3pt}
\resizebox{\textwidth}{!}{
\begin{tabular}{l|ccccc|c|ccccc|c}
\toprule
\textbf{Method}
& \multicolumn{6}{c|}{\textbf{WebVid}} & \multicolumn{6}{c}{\textbf{VBench}} \\
& \textbf{SC} & \textbf{BC} & \textbf{DY} & \textbf{AQ} & \textbf{IQ} & \textbf{Avg}
& \textbf{SC} & \textbf{BC} & \textbf{DY} & \textbf{AQ} & \textbf{IQ} & \textbf{Avg} \\
\hline
\multicolumn{13}{l}{\textit{\textbf{CogVideoX-2B}}} \\
\hline
ProMoA (w/ MODPO) & \textbf{0.9266} & \textbf{0.9572} & \textbf{0.5747} & 0.5302 & \textbf{0.5965} & \textbf{0.7170}
      & {0.9238} & \textbf{0.9623} & 0.5524 & 0.5465 & {0.5636} & 0.7097 \\
ProMoA (w/ DPO) &0.9191&0.9522&{0.5650}&\textbf{0.5461}&{0.5960}&{0.7157}
&\textbf{0.9256}&0.9594&\textbf{0.6320}&\textbf{0.5724}&\textbf{0.6021}&\textbf{0.7383}\\
\hline
\multicolumn{13}{l}{\textit{\textbf{CogVideoX-5B}}} \\
\hline
ProMoA (w/ MODPO) & \textbf{0.9288} & \textbf{0.9647} & 0.4325 & 0.5589 & 0.5689 &0.6908
      & \textbf{0.9247} & \textbf{0.9682} & 0.4443 & 0.5643 & 0.5647 & 0.6932 \\
ProMoA (w/ DPO) & 0.9164 & 0.9579 & \textbf{0.4653} & \textbf{0.5664} & \textbf{0.6090} & \textbf{0.7030}
      & 0.9162 & 0.9647 & \textbf{0.5582} & \textbf{0.5730} & \textbf{0.5777} & \textbf{0.7180} \\
\bottomrule
\end{tabular}}
\caption{Impact of integrating MODPO loss into the ProMoA framework, evaluated on WebVid and VBench datasets. Best results are in \textbf{bold}.}
\label{tab:modpo_vs_ours}
\end{table*}

\noindent\textbf{Ablation Results of Integrating MODPO Loss} We further conducted an ablation study to examine the effect of incorporating MODPO loss~\cite{modpo} into our progressive alignment process.
Specifically, we adopt a weighting strategy similar to that used in MODPO, assigning a weight of 0.5 to the newly introduced objective group and 0.1 to the previous groups when computing the MODPO loss.
As shown in Table~\ref{tab:modpo_vs_ours}, although MODPO can handle multiple preference weights, it showed better performance only on the WebVid dataset using CogVideoX-2B and performed worse in other settings, particularly in the dynamic degree (DY).
This underperformance can be attributed to several factors.
First, MODPO performs alignment in a single-stage by jointly optimizing all objectives, which may limit its ability to fully leverage the step-wise structure of our progressive alignment.
Second, our framework already emphasizes the newly introduced objective group during DPO pair dataset construction, assigning it higher importance at each stage.
Applying the MODPO loss with additional weighting for the target group may conflict with this design, resulting in suboptimal learning dynamics.
Therefore, we adopt the standard DPO loss as our primary loss function in all experiments.

\section{Analysis of Gradient Dominance and Progressive Update Control}
\label{app:gradient_analysis}

In this section, we provide theoretical intuition for ProMoA.
We analyze (A) why single-stage alignment can induce objective dominance under preference learning, and (B) why progressive stage-wise alignment provides finer control over trade-offs among conflicting objectives.

\subsection{Objective Dominance under Single-Stage Preference Alignment}


We first clarify that the issue analyzed here does not stem from scalarization itself. 
Aggregating multiple objectives through a weighted reward is a standard and well-established design choice in multi-objective optimization. 
The limitation instead arises from performing preference alignment in a single stage, where all objective trade-offs must be resolved simultaneously under a single scalarized reward. 
The following analysis makes this structural bottleneck explicit.


In DPO-style alignment, a preference label is assigned by comparing two candidate responses for the same prompt. For a prompt $x$, let $y_1$ and $y_2$ denote two candidate responses, and let $f_k(x,y)$ be the reward associated with objective $k \in \{1,\ldots,K\}$. We define the scalarized reward as

\begin{equation}
R(x,y) = \sum_{k=1}^{K} w_k f_k(x,y),
\end{equation}
where $w_k > 0$ are weighting coefficients. If $R(x,y_1) > R(x,y_2)$, then $y_1$ is labeled as the winner $y_w$ and $y_2$ as the loser $y_l$.
The DPO loss for a preference triple $(x, y_w, y_l)$ is
\begin{equation}
\mathcal{L}_{\mathrm{DPO}}(\theta)
=
- \log \sigma \left(
\beta \left[
\log \frac{\pi_\theta(y_w \mid x)}{\pi_{\mathrm{ref}}(y_w \mid x)}
-
\log \frac{\pi_\theta(y_l \mid x)}{\pi_{\mathrm{ref}}(y_l \mid x)}
\right]
\right),
\end{equation}
where $\sigma(\cdot)$ is the sigmoid function and $\beta$ is a temperature parameter.
The corresponding gradient descent update satisfies
\begin{equation}
-\nabla_\theta \mathcal{L}_{\mathrm{DPO}}
\propto
\nabla_\theta \log \pi_\theta(y_w \mid x)
-
\nabla_\theta \log \pi_\theta(y_l \mid x),
\end{equation}
up to a positive scalar factor.
Hence, the update direction is determined by which response is labeled as the winner and which is labeled as the loser.
To make this dependence explicit, define the objective-wise margin for a response pair as
\begin{equation}
\Delta f_k = f_k(x,y_1) - f_k(x,y_2),
\qquad
\Delta R = \sum_{k=1}^{K} w_k \Delta f_k.
\end{equation}
If there exists an objective $j$ such that
\begin{equation}
|w_j \Delta f_j|
>
\sum_{k \neq j} |w_k \Delta f_k|,
\end{equation}
the sign of $\Delta R$ is determined solely by $\operatorname{sign}(w_j \Delta f_j)$, meaning that the pairwise preference label is determined by objective $j$ alone
\begin{equation}
\operatorname{sign}(\Delta R) = \operatorname{sign}(w_j \Delta f_j).
\end{equation}

Importantly, this dominance arises indirectly through the construction of preference labels. The DPO gradient itself does not explicitly contain $\nabla f_j$. However, if objective $j$ repeatedly determines the sign of $\Delta R$, it also repeatedly determines which response is labeled as the winner ($y_w$) and which as the loser ($y_l$).
As a result, the induced update no longer reflects a balanced multi-objective trade-off, but instead approaches a training signal governed primarily by objective $j$.



A related challenge arises when objectives disagree on pairwise ordering.
If $\Delta f_i \Delta f_j < 0$ for some $i \neq j$, then the two responses represent a trade-off, one response is preferred under objective $i$, whereas the other is preferred under objective $j$.
In a single-stage alignment scheme, all such conflicts must be resolved through the same aggregate margin $\Delta R$, which induces only a single winner--loser label for the pair.
Consequently, qualitatively different trade-off patterns can collapse to the same preference label, and the resulting update reflects only the final aggregated ordering.
Objectives that more frequently induce large or decisive scalarized margins can therefore exert disproportionate influence on training, whereas objectives with smaller but still meaningful gains may contribute less often to effective updates.

\subsection{ProMoA and Progressive Update Control}

In ProMoA, objectives are incorporated progressively rather than all at a single-stage.
Let $S_s \subseteq \{1,\ldots,K\}$ denote the set of objectives activated at stage $s$, and define the stage-specific scalarized reward
\begin{equation}
R_s(x,y) = \sum_{k \in S_s} w_k f_k(x,y),
\end{equation}
with $S_1 \subset S_2 \subset \cdots \subset S_N$.
For a pair of candidate responses, the stage-wise scalarized margin becomes
\begin{equation}
\Delta R_s = \sum_{k \in S_s} w_k \Delta f_k.
\end{equation}

Therefore, at stage $s$, the winner--loser assignment and the resulting DPO update are jointly controlled by the active objective set $S_s$ and the stage-specific weights $w_k^{(s)}$. In particular, when newly introduced objectives are assigned relatively larger weights, their contribution becomes more salient in $\Delta R_s$, allowing them to meaningfully influence the local update direction. This gives ProMoA explicit control over not only which objectives are optimized at each stage, but also how strongly newly introduced objectives reshape the trade-off structure. Compared with optimizing all $K$ objectives simultaneously, this stage-wise design avoids forcing every objective to compete with full strength from the beginning and instead enables more targeted adjustment of the policy as new objectives are introduced.


Furthermore, ProMoA promotes the policy obtained at stage $s-1$ to the reference model at stage $s$, i.e., $\pi_{\mathrm{ref}}^{(s)} = \pi_{\theta_{s-1}}$. Because DPO optimizes the current policy relative to a fixed reference policy, this stage-wise re-anchoring regularizes the update around the previously aligned solution. Consequently, newly introduced objectives are incorporated through local adjustment from the preceding policy rather than through unconstrained re-optimization over all objectives at once. This helps limit abrupt behavioral shifts and makes the progression across stages more controlled.



\section{Distinction from Curriculum Learning}
\label{app:curriculum}

Under a broad interpretation, any staged optimization procedure may appear like a curriculum learning. However, ProMoA differs from standard curriculum learning in both \emph{what} is scheduled and \emph{why} it is scheduled. 
In standard curriculum learning, the training objective is typically fixed, and the schedule is applied to the training dataset, which is ordered by estimated difficulty, often from easy-to-hard \cite{bengio2009curriculum, wang2021survey, soviany2022curriculum}. In contrast, ProMoA schedules which objective groups are incorporated into the alignment objective at each stage, while leaving the video prompt optimization task itself unchanged. This staging is introduced not for competence matching, but for progressively controlling multi-objective trade-offs during preference alignment.


Specifically, ProMoA progressively expands the optimization target by introducing additional objective groups.
At stage $s$, the staged reward changes from the previously considered groups to
\(
\mathbf{G}_{[s]}(p) = (g_1(p), \ldots, g_s(p))
\),
and pairwise preferences are recomputed using the corresponding stage-specific reward
\(
R_{[s]}(p)=\sum_{i=1}^{s} w_i g_i(p)
\).
As a result, the stage-wise datasets differ because the \emph{preference labels} are induced by different multi-objective trade-offs, not because later samples are intrinsically harder than earlier ones. From this perspective, curriculum learning primarily reshapes the training distribution under a fixed objective, whereas ProMoA progressively reshapes the reward landscape that defines the objective itself.



Accordingly, ProMoA is not constrained by a difficulty-monotonic training schedule. Its stage order is determined by objective correlation and trade-off structure rather than by sample or task difficulty, and a relatively difficult or highly conflicting objective group may therefore be introduced early if it provides a useful anchor for subsequent trade-off control. This further highlights that ProMoA is best understood as a framework for progressive multi-objective alignment, rather than as a variant of curriculum learning.


\begin{figure}[!t]
    \centering
    \includegraphics[width=0.8\linewidth]{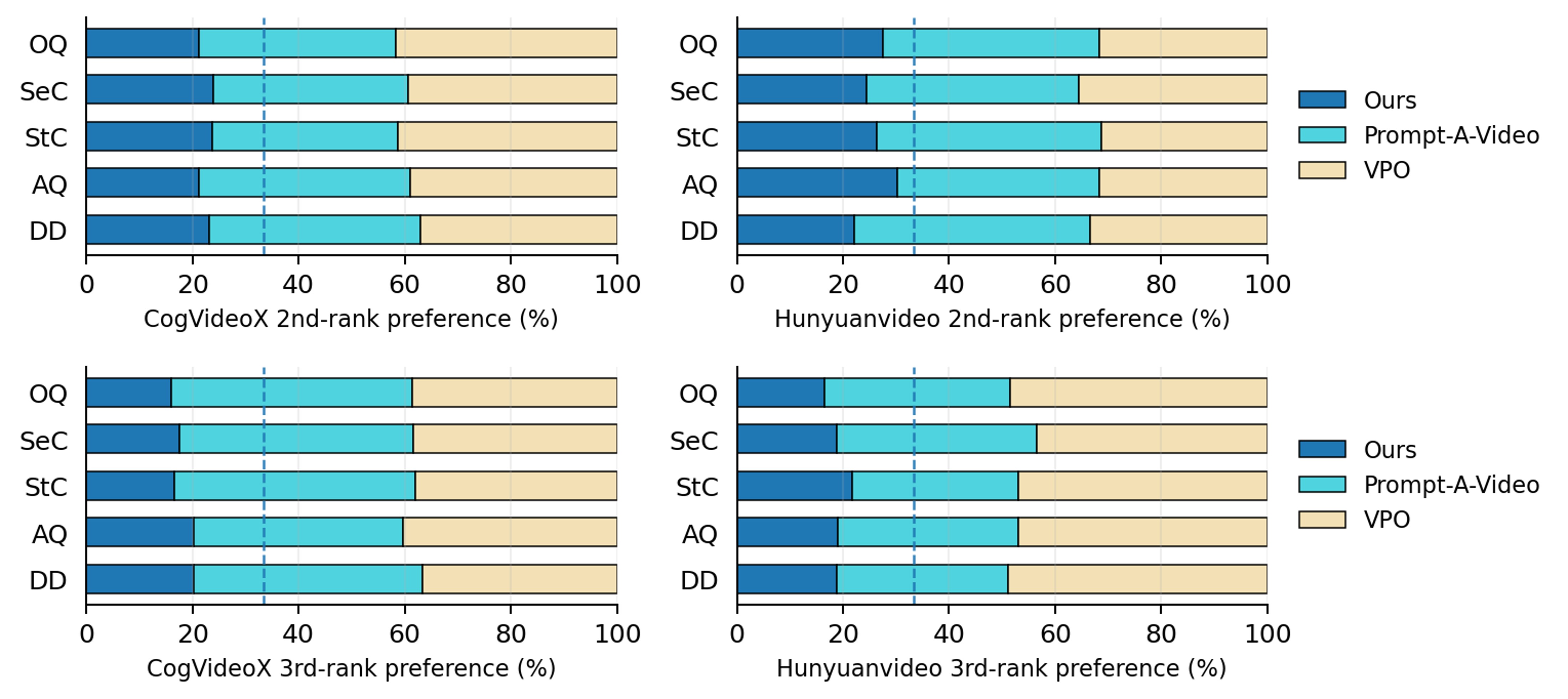}
    \caption{Human evaluation results showing the second- and third-rank preferences across evaluation criteria.}
\label{fig:supp_human_eval}
\end{figure}
\begin{figure}[!t]
    \centering
    \includegraphics[width=0.4\linewidth]{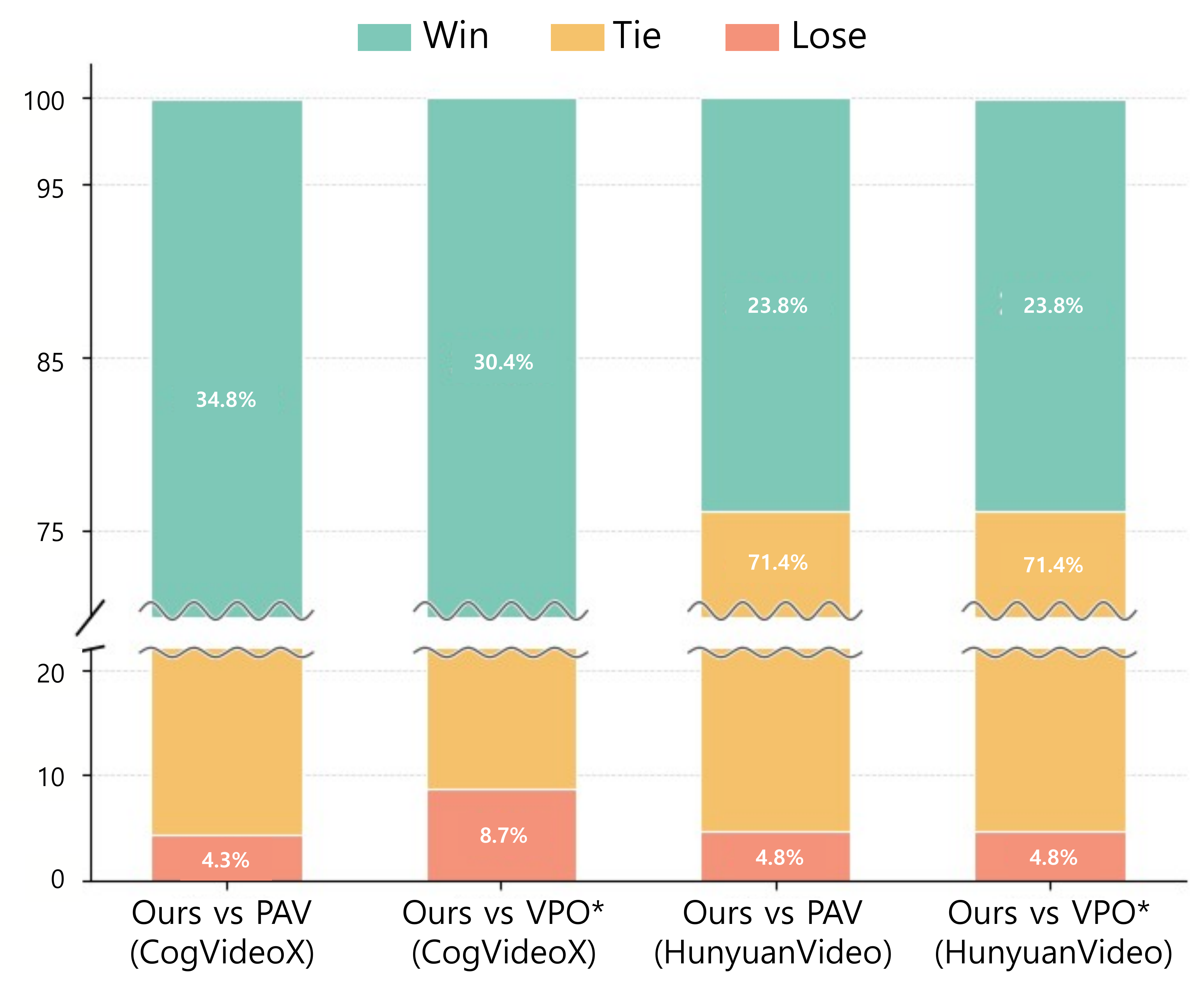}
    \caption{MJ-Bench-Video results. PAV: Prompt-A-Video~\cite{prompt-a-video}, VPO\textsuperscript{*}:\cite{vpo}}
\label{fig:mjbench}
\end{figure}

\section{Human and Benchmark-Based Evaluations}
Beyond the quantitative results reported in the main paper, we conduct two complementary evaluations on the same set of generated videos: a human preference study and MJ-Bench-Video~\cite{mjvideo} evaluation. The human study provides subjective perceptual validation, while MJ-Bench-Video serves as an additional benchmark-based assessment. By applying both evaluations to the identical video triplets, we can examine whether the improvements observed from human preferences are also reflected in benchmark-based judgments under the same original prompts, generation models, and candidate videos.

\subsection{Human Evaluation}
We conducted a human evaluation study with 42 paid participants aged from their 20s to 60s. All participants evaluated the same set of 40 video samples, enabling a consistent within-subject comparison across methods. For each sample, we fixed the original prompt and the frozen video generation model, and compared videos generated from prompts refined from the same original prompt by three video prompt optimization methods: ours, Prompt-A-Video, and VPO. Videos generated by CogVideoX-2B are 6 seconds long, whereas those generated by HunyuanVideo are 3 seconds long. Participants ranked the videos across five criteria: dynamic diversity (DD; diversity and naturalness of motion), aesthetic quality (AQ; visual appeal), structural consistency (StC; shape preservation and absence of distortion), semantic consistency (SeC; alignment with the meaning and context of the prompt), and overall quality (OQ; overall preference among the three videos).
In addition to the first-rank preference results presented in the main paper, we report second-rank and third-rank preference distributions for all evaluation criteria, as shown in Fig.~\ref{fig:supp_human_eval}. These supplementary results further support our main findings. Across both CogVideoX-2B and HunyuanVideo, our method consistently exhibits low third-rank preference proportions and competitive second-rank preference proportions across evaluation criteria. This pattern indicates that our method achieves perceptually balanced improvements across multiple aspects, rather than showing gains only in a narrow subset of criteria. To ensure fairness, the human evaluation was conducted in a blind setting with randomized video presentation order.

\subsection{MJ-Bench-Video Evaluation}
To further validate the results beyond subjective human preference, we evaluate the same set of video samples using MJ-Bench-Video. While the human evaluation measures perceptual preference from human participants, MJ-Bench-Video provides an additional benchmark-based judgment of the generated video outputs. Importantly, MJ-Bench-Video does not directly evaluate the refined prompts themselves. Instead, it evaluates the resulting videos generated from those prompts, conditioned on the same original prompt.
For each original prompt and frozen video generation model, MJ-Bench-Video is applied to the identical video triplets used in the human study, where the three candidate videos are generated from prompts refined by ours, Prompt-A-Video, and VPO. This same-sample setup allows us to compare human preferences and MJ-Bench-Video judgments while controlling for differences in prompt selection, generation model, and candidate videos.
As reported in Fig.~\ref{fig:mjbench}, our method achieves the best overall MJ-Bench-Video performance and remains competitive across individual criteria for both CogVideoX-2B and HunyuanVideo. This trend is consistent with the human evaluation results, suggesting that the improvement of our method is not limited to subjective human preference, but is also supported by an additional benchmark-based evaluation. These results further indicate that our prompt refinement improves the quality of the generated videos in a way that is recognized by both human participants and benchmark-based assessment.}

\clearpage


\begin{figure*}[!h]
    \centering
    \includegraphics[width=\textwidth]{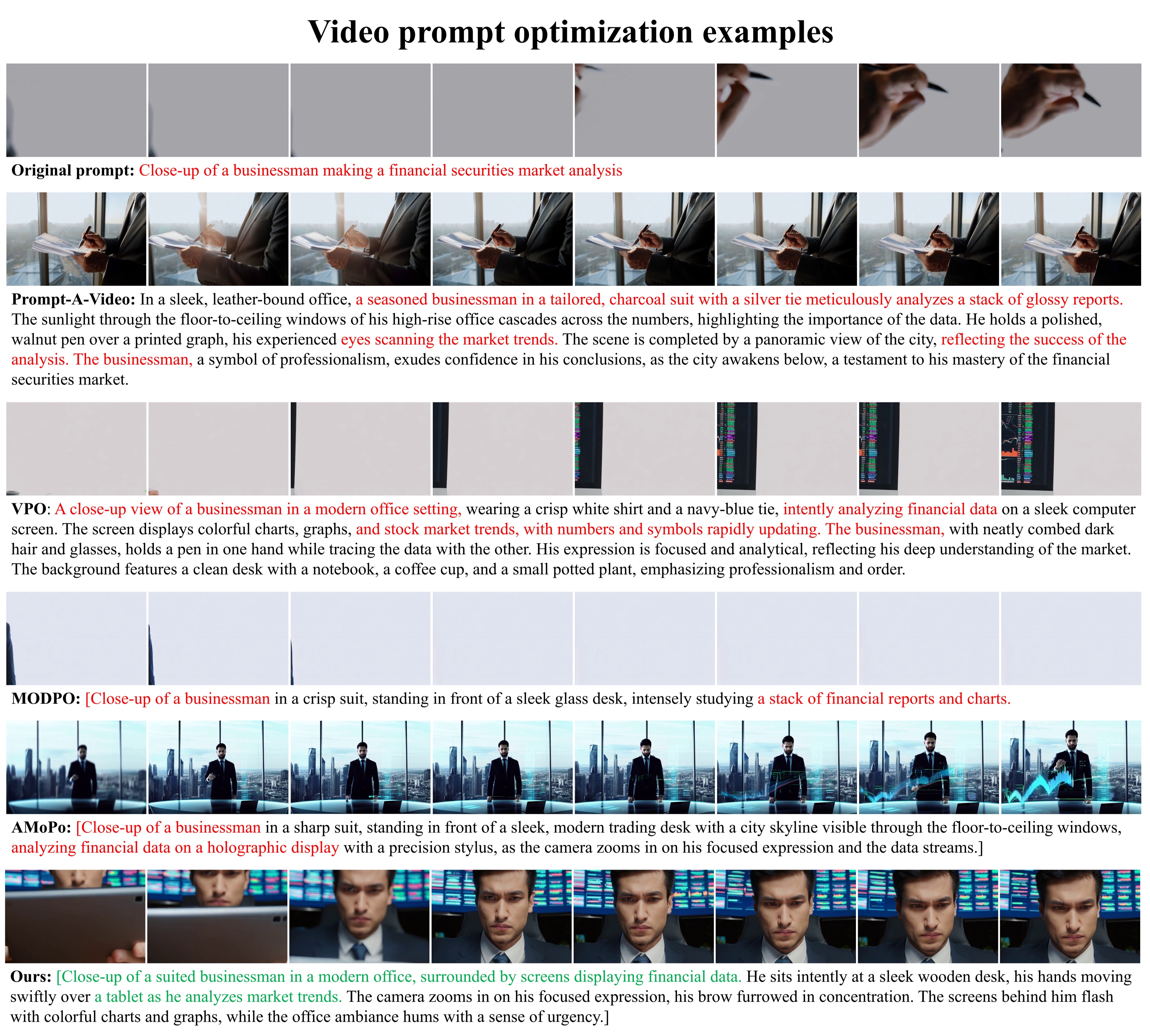}
    \caption{Video prompt optimization examples.}
    \label{fig:sup_example1}
\end{figure*}
\clearpage

\begin{figure*}
    \centering
    \includegraphics[width=\textwidth]{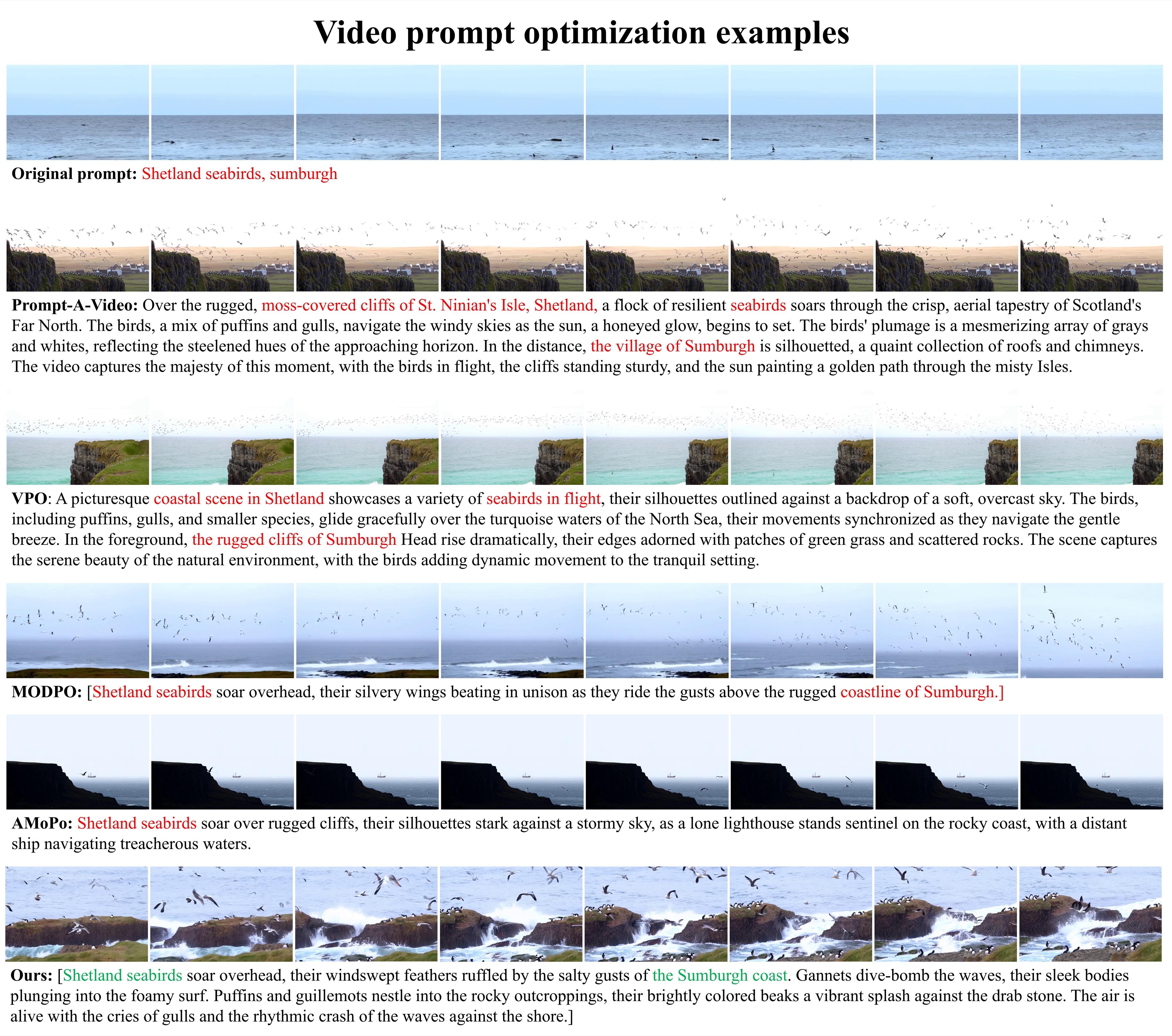}
    \caption{Video prompt optimization examples.}
    \label{fig:sup_example2}
\end{figure*}
\clearpage

\begin{figure*}
    \centering
    \includegraphics[width=\textwidth]{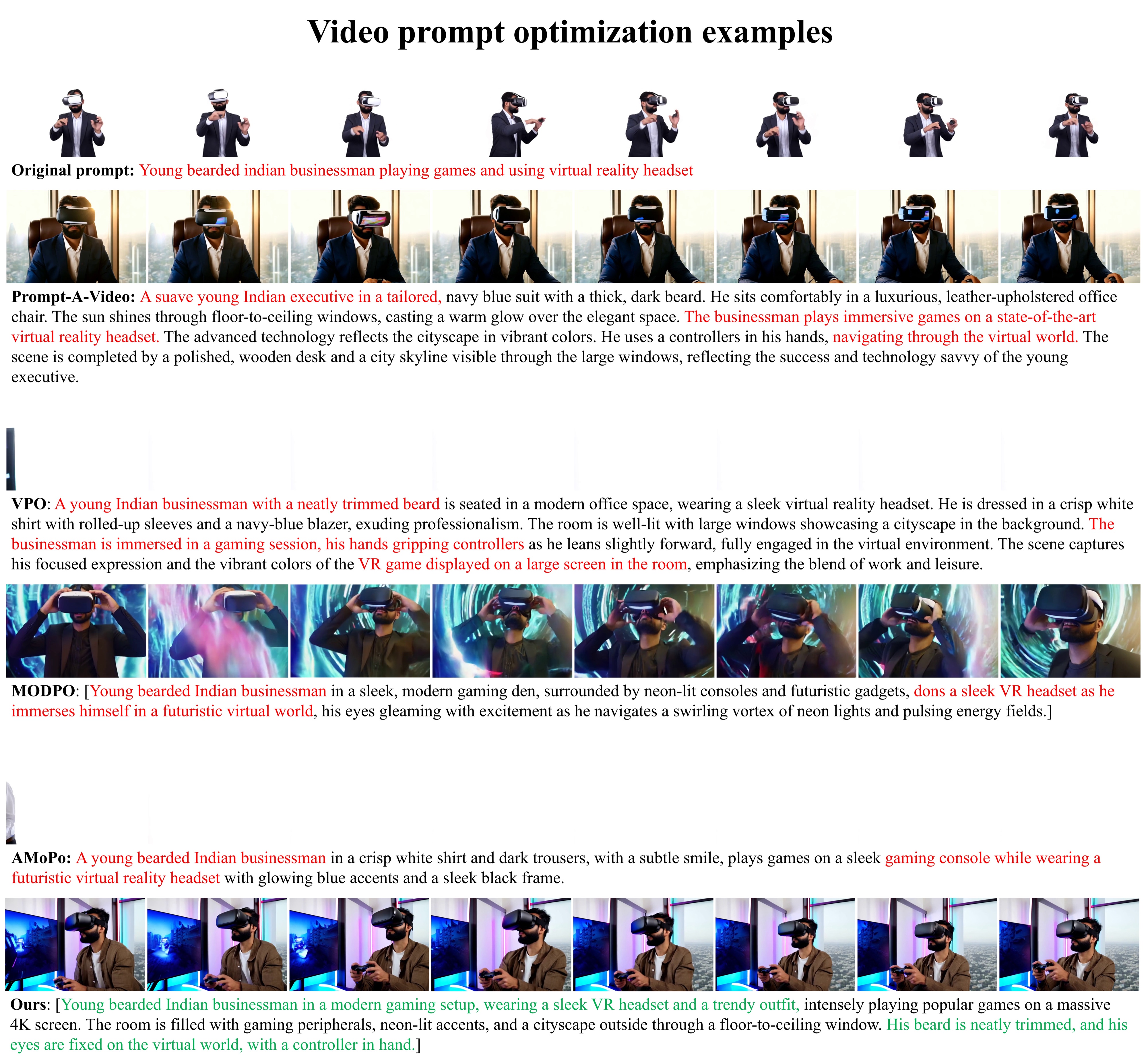}
    \caption{Video prompt optimization examples.}
    \label{fig:sup_example3}
\end{figure*}
\clearpage

\begin{figure*}
    \centering
    \includegraphics[width=\textwidth]{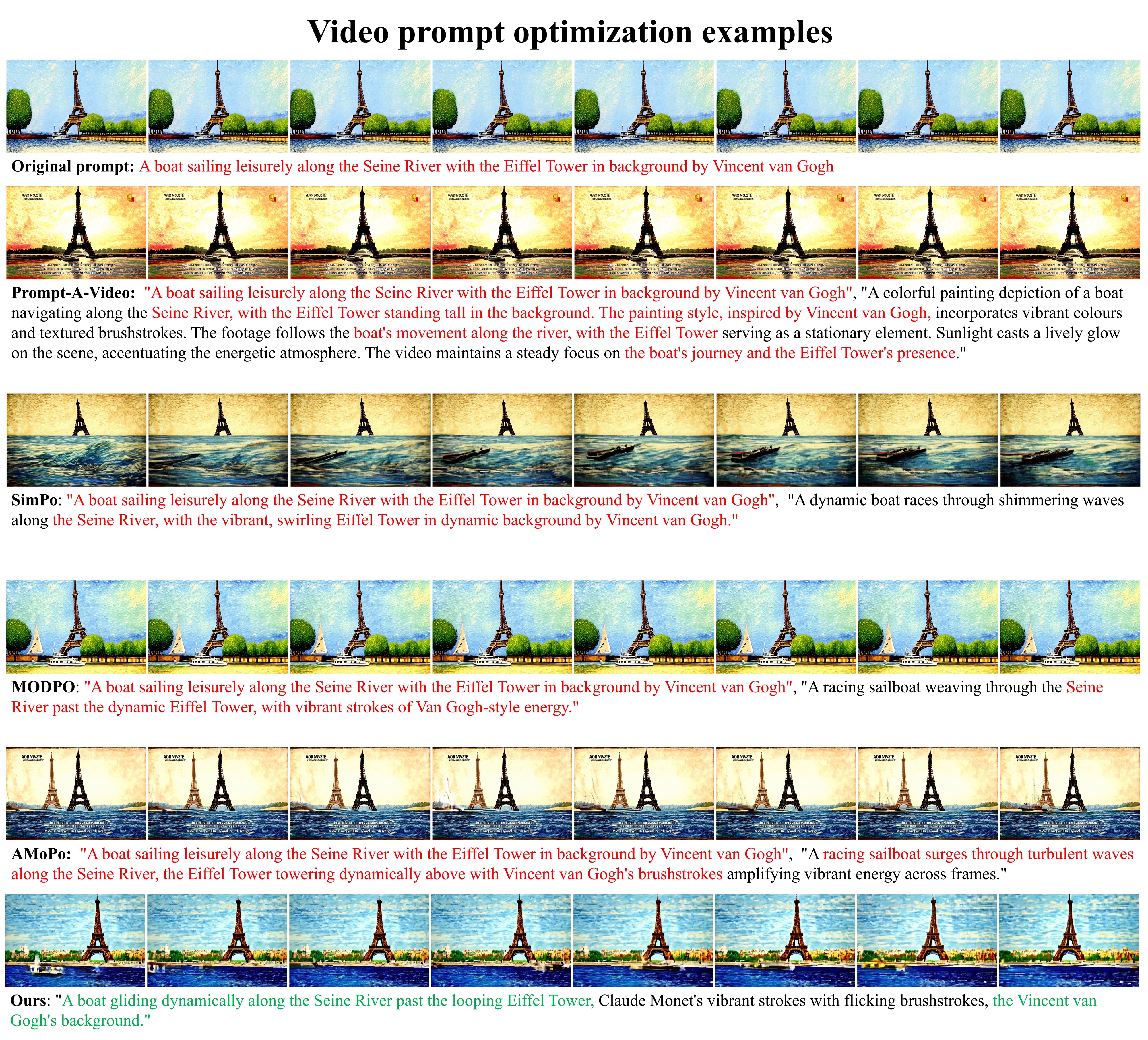}
    \caption{Video prompt optimization examples.}
    \label{fig:sup_example4}
\end{figure*}
\clearpage

\begin{figure*}
    \centering
    \includegraphics[width=\textwidth]{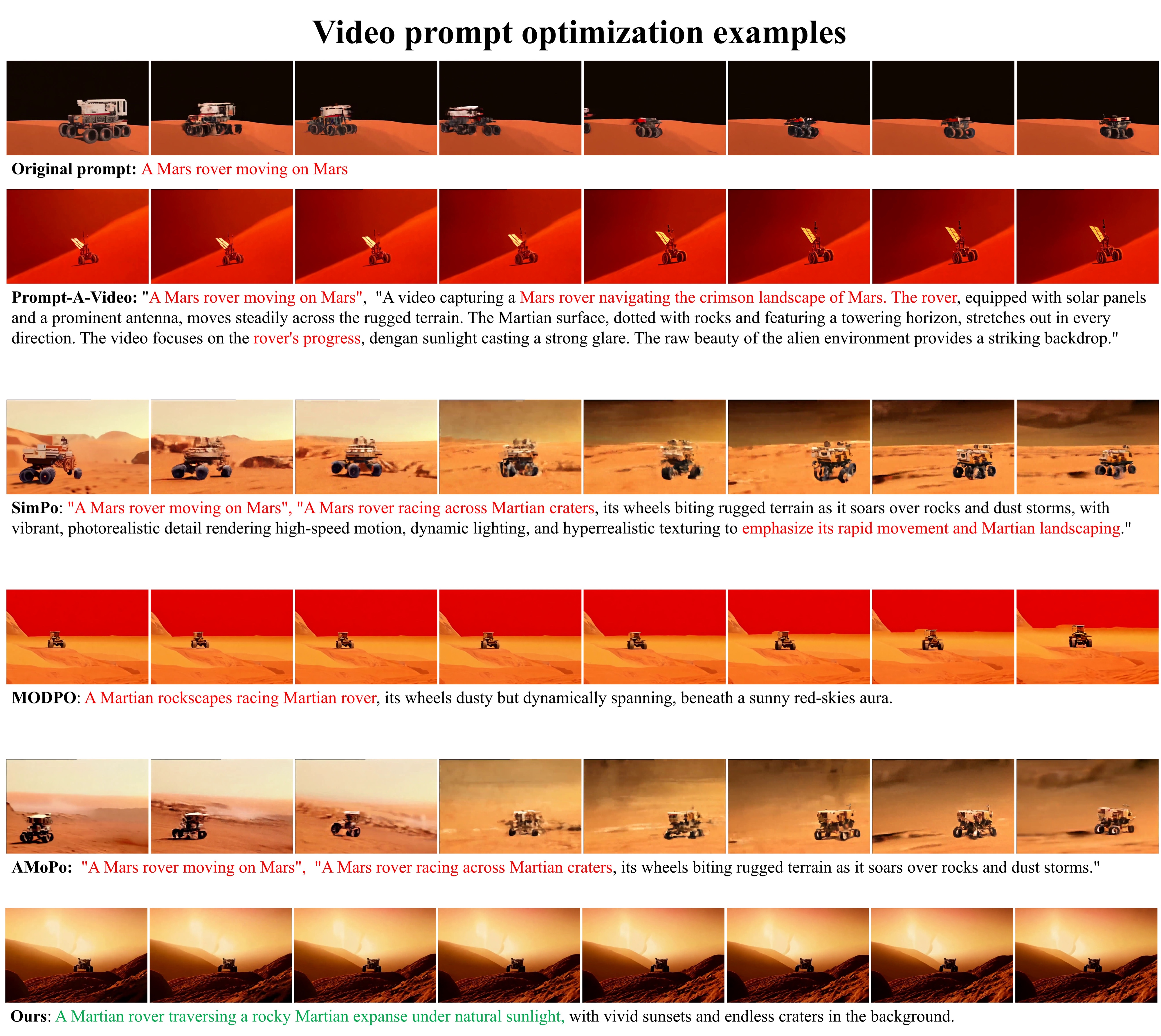}
    \caption{Video prompt optimization examples.}
    \label{fig:sup_example5}
\end{figure*}
\clearpage

\begin{figure*}
    \centering
    \includegraphics[width=\textwidth]{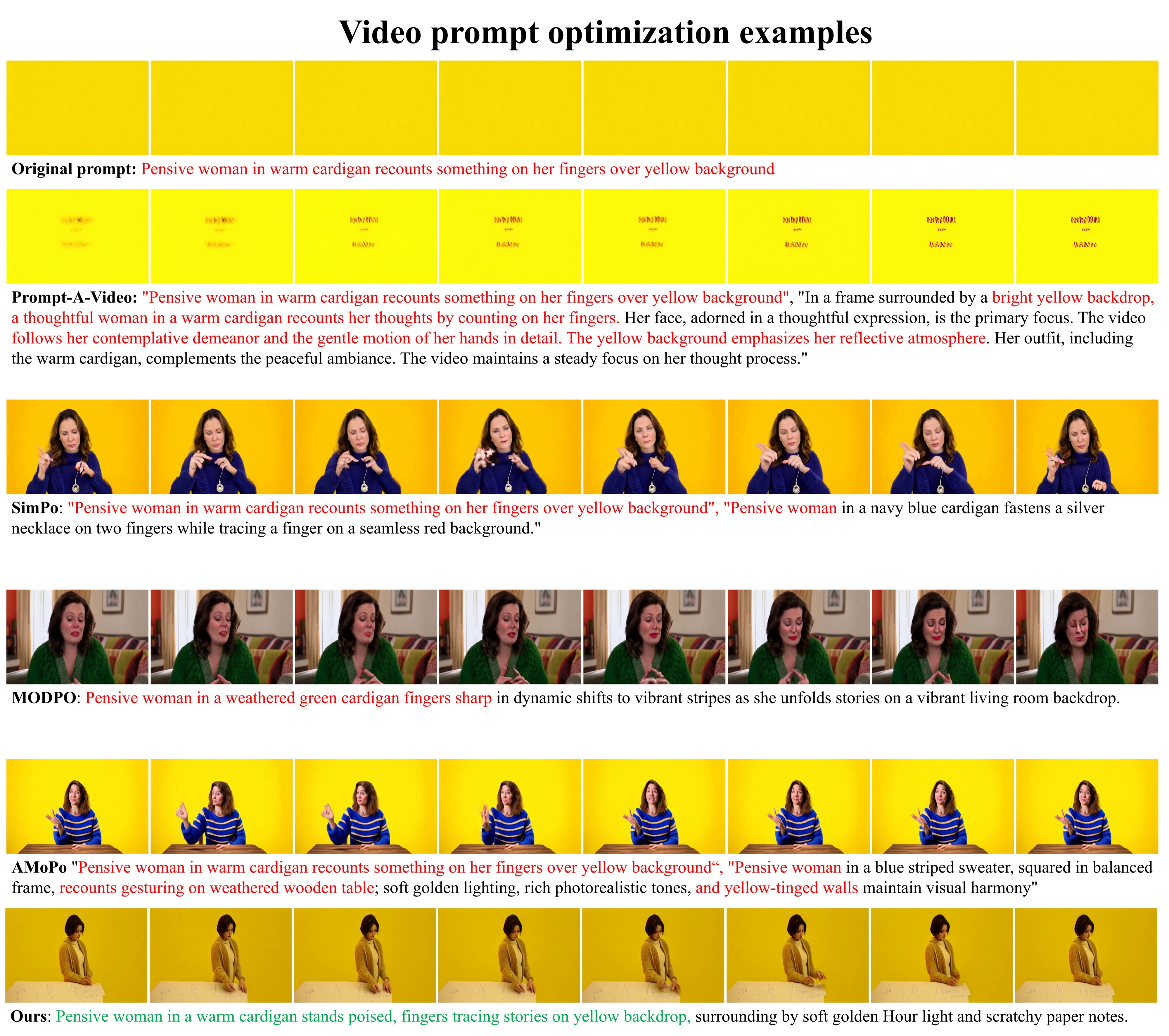}
    \caption{Video prompt optimization examples.}
    \label{fig:sup_example6}
\end{figure*}
\clearpage

\begin{figure*}
    \centering
    \includegraphics[width=\textwidth]{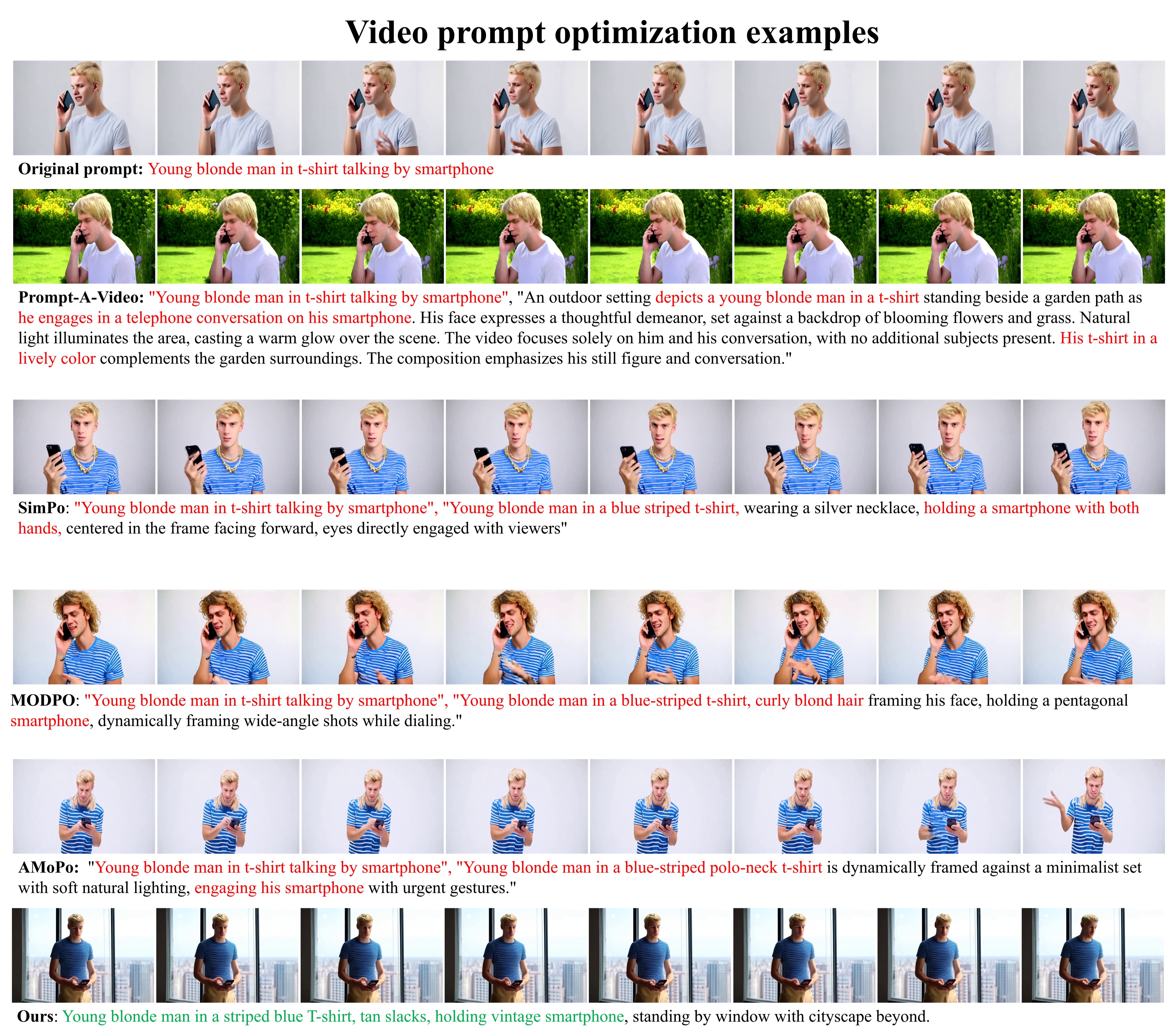}
    \caption{Video prompt optimization examples.}
    \label{fig:sup_example7}
\end{figure*}
\clearpage

\begin{figure*}
    \centering
    \includegraphics[width=\textwidth]{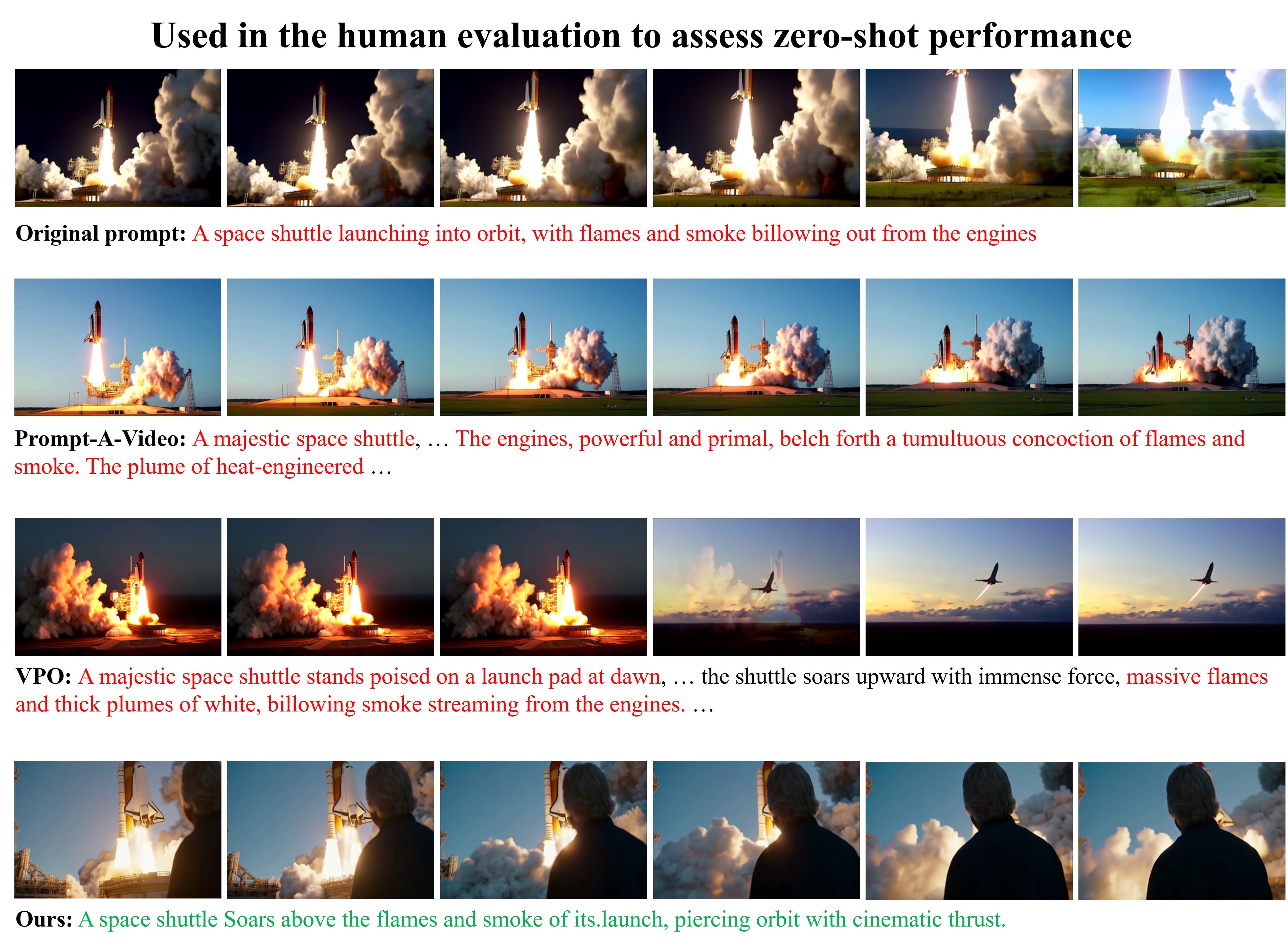}
    \caption{Zero-shot evaluation examples used in human evaluation.}
    \label{fig:sup_example9}
\end{figure*}
\clearpage

\begin{figure*}
    \centering
    \includegraphics[width=\textwidth]{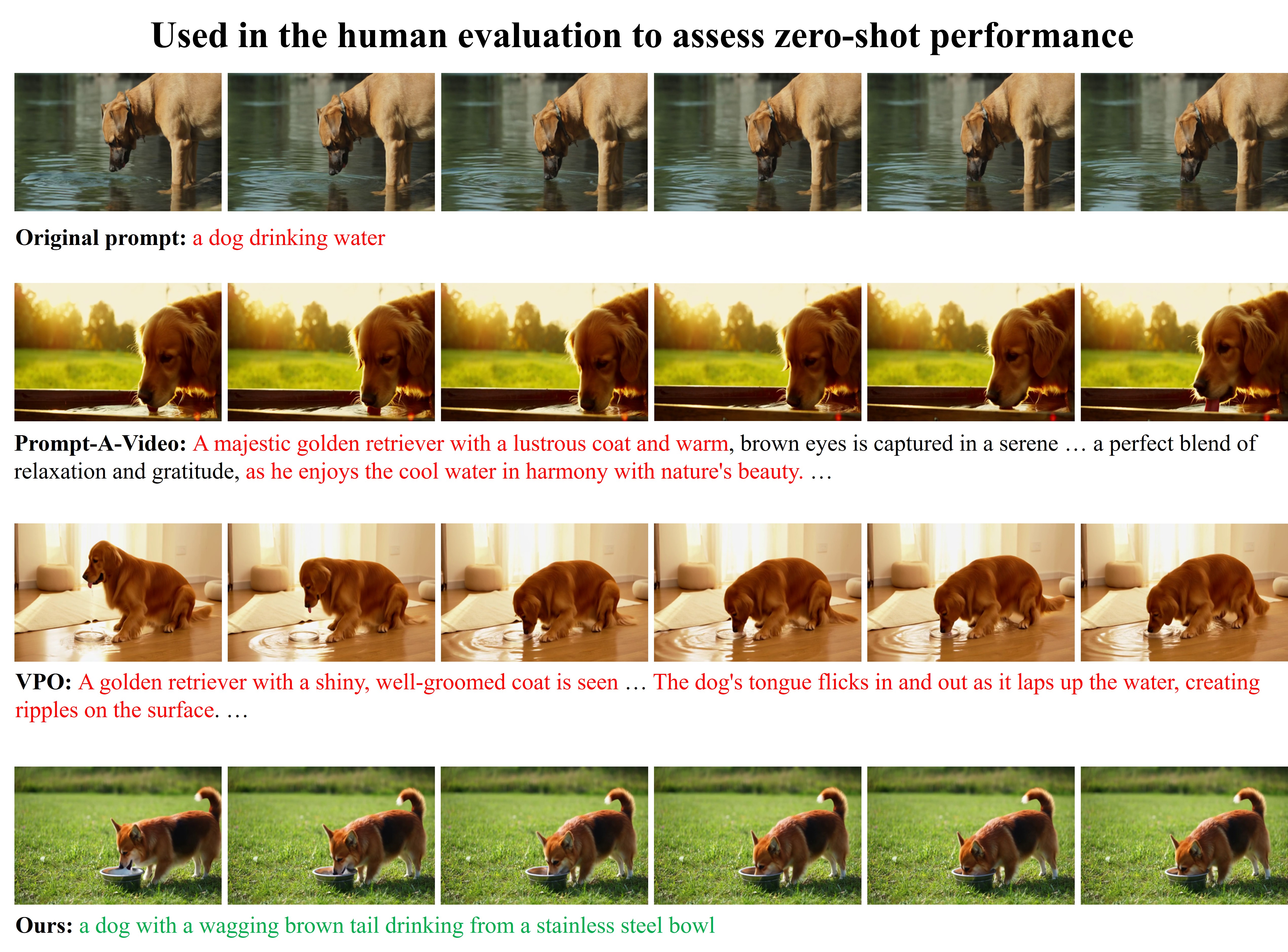}
    \caption{Zero-shot evaluation examples used in human evaluation.}
    \label{fig:sup_example10}
\end{figure*}
\clearpage

\begin{figure*}
    \centering
    \includegraphics[width=\textwidth]{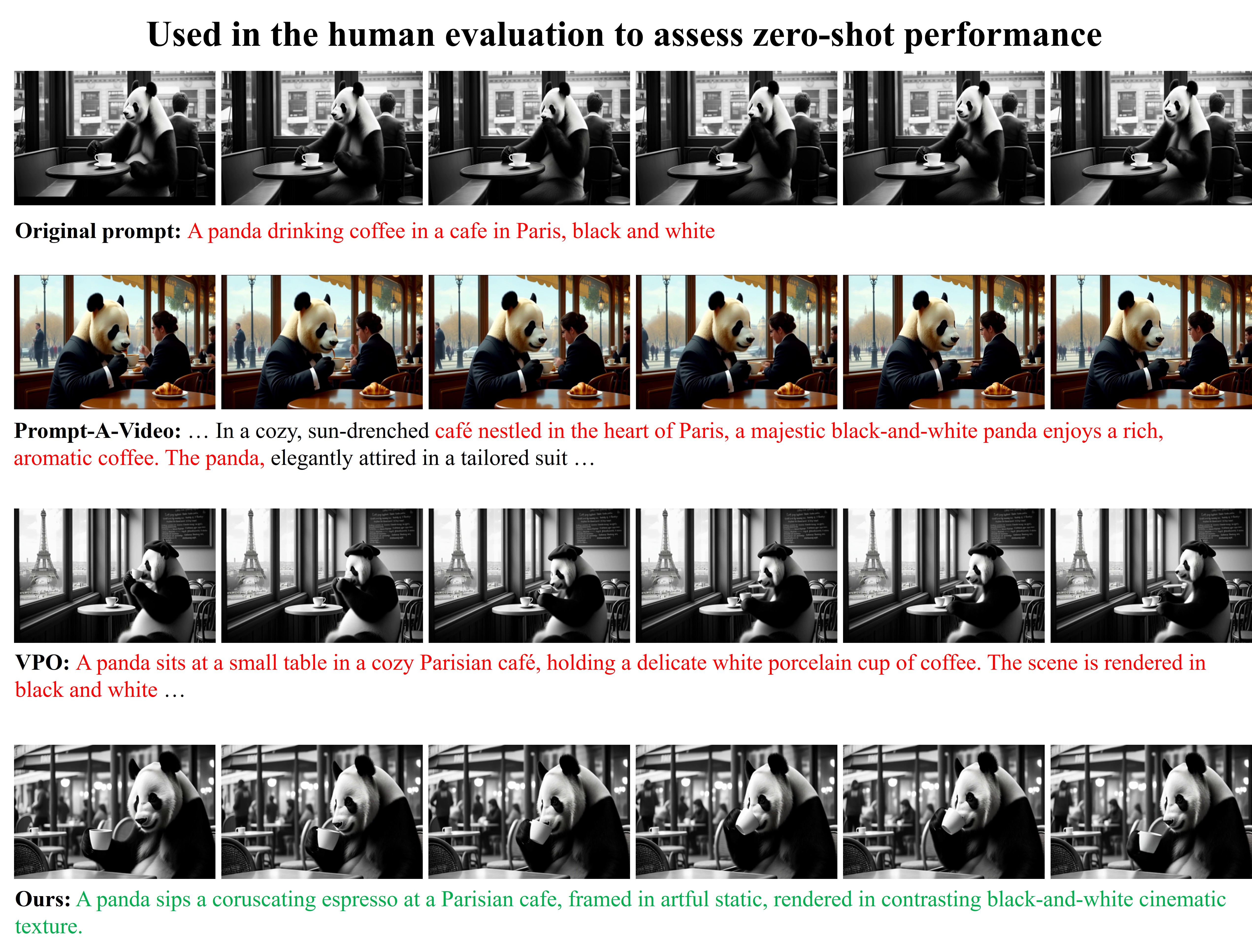}
    \caption{Zero-shot evaluation examples used in human evaluation.}
    \label{fig:sup_example11}
\end{figure*}
\clearpage

\begin{figure*}
    \centering
    \includegraphics[width=\textwidth]{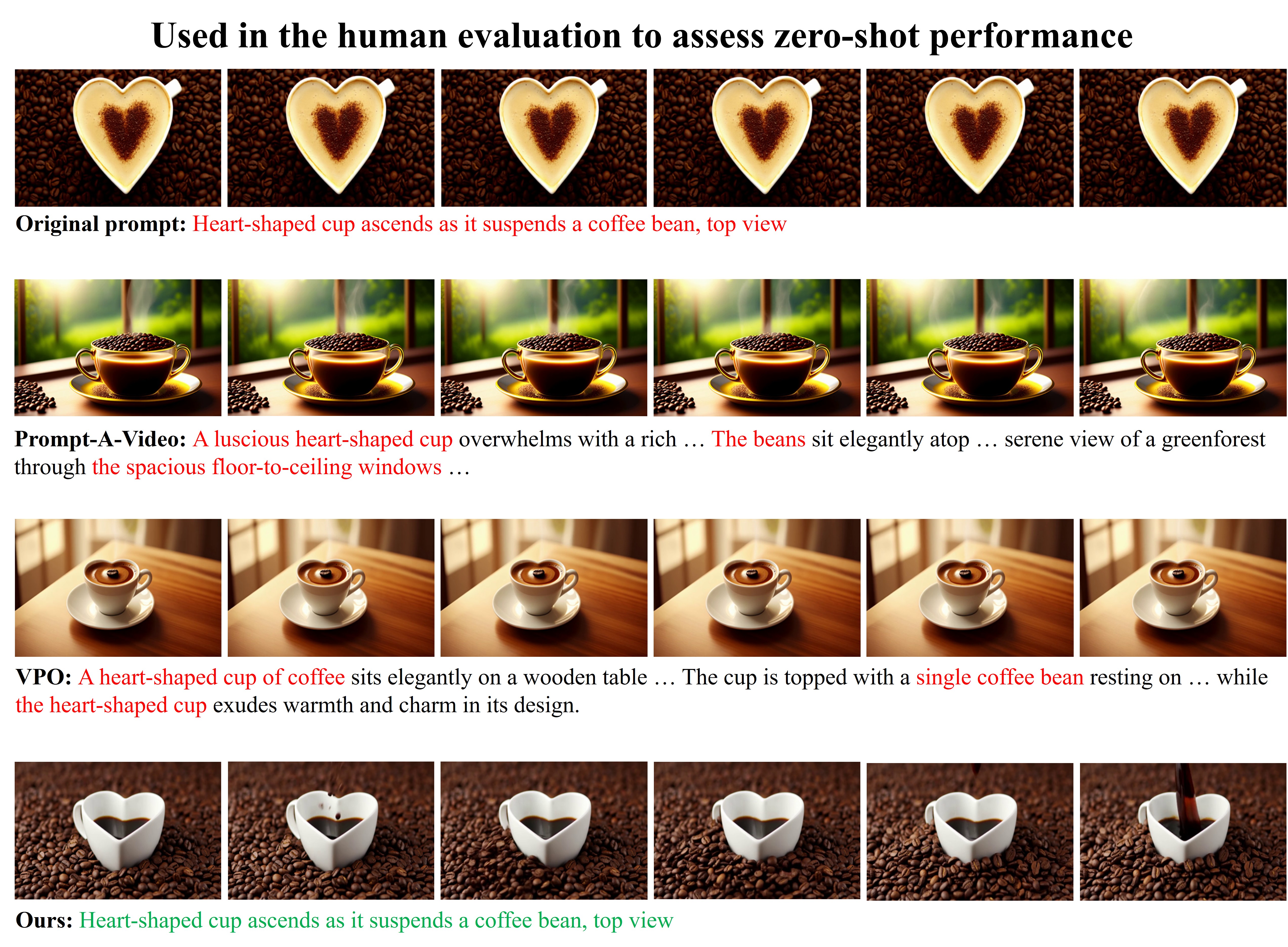}
    \caption{Zero-shot evaluation examples used in human evaluation.}
    \label{fig:sup_example12}
\end{figure*}
\clearpage

\begin{figure*}
    \centering
    \includegraphics[width=\textwidth]{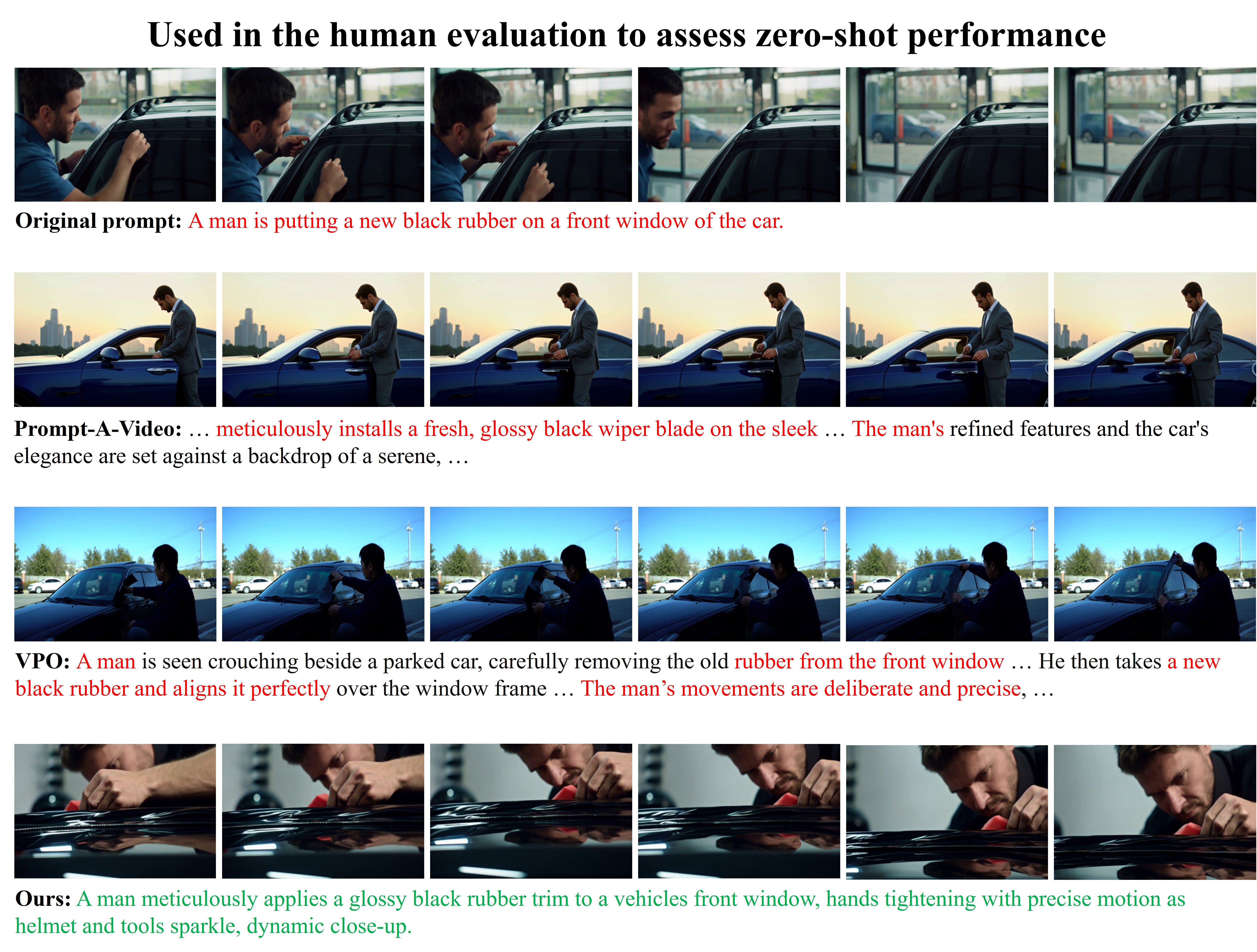}
    \caption{Zero-shot evaluation examples used in human evaluation.}
    \label{fig:sup_example13}
\end{figure*}
\clearpage

\begin{figure*}
    \centering
    \includegraphics[width=\textwidth]{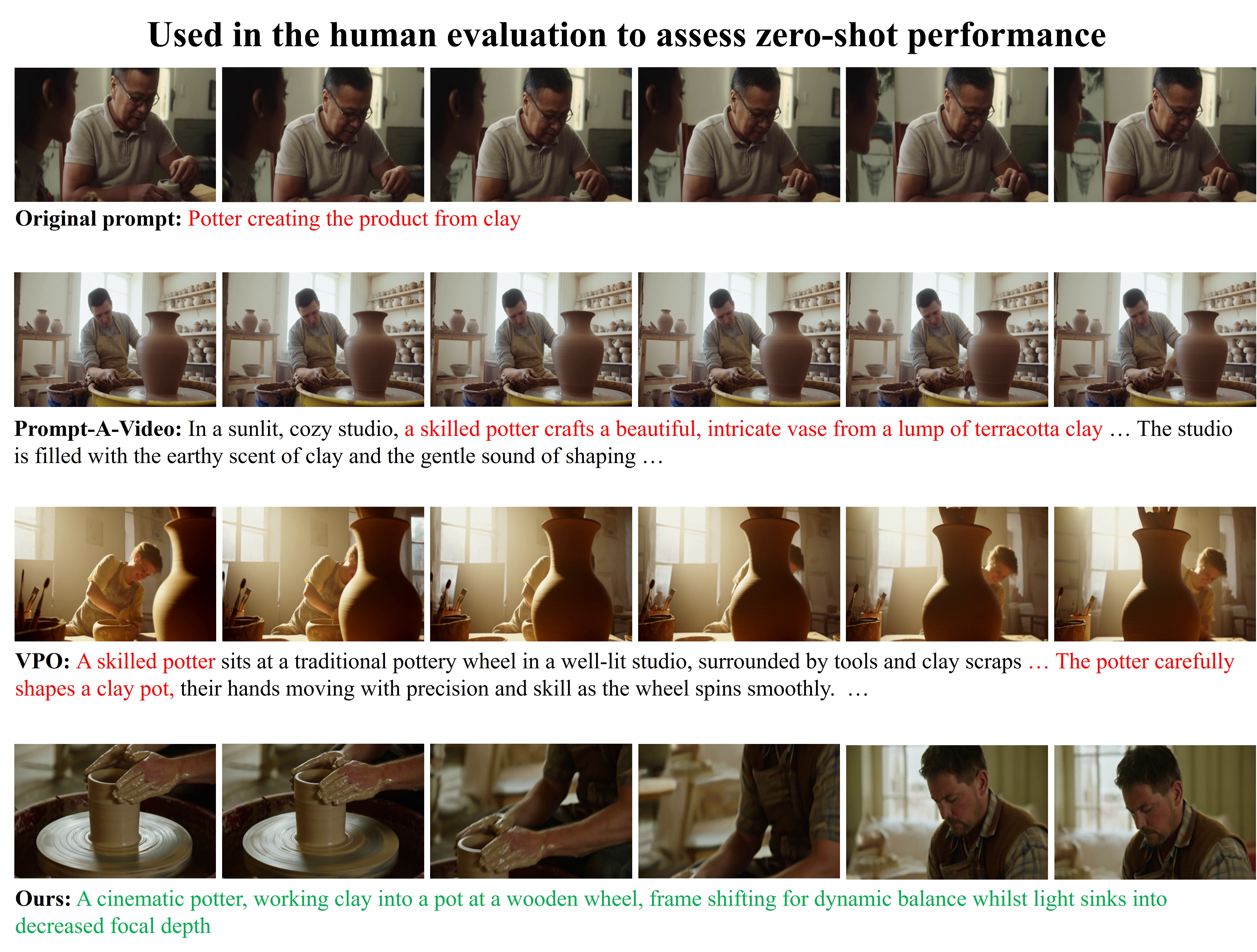}
    \caption{Zero-shot evaluation examples used in human evaluation.}
    \label{fig:sup_example14}
\end{figure*}
\clearpage

\begin{figure*}
    \centering
    \includegraphics[width=\textwidth]{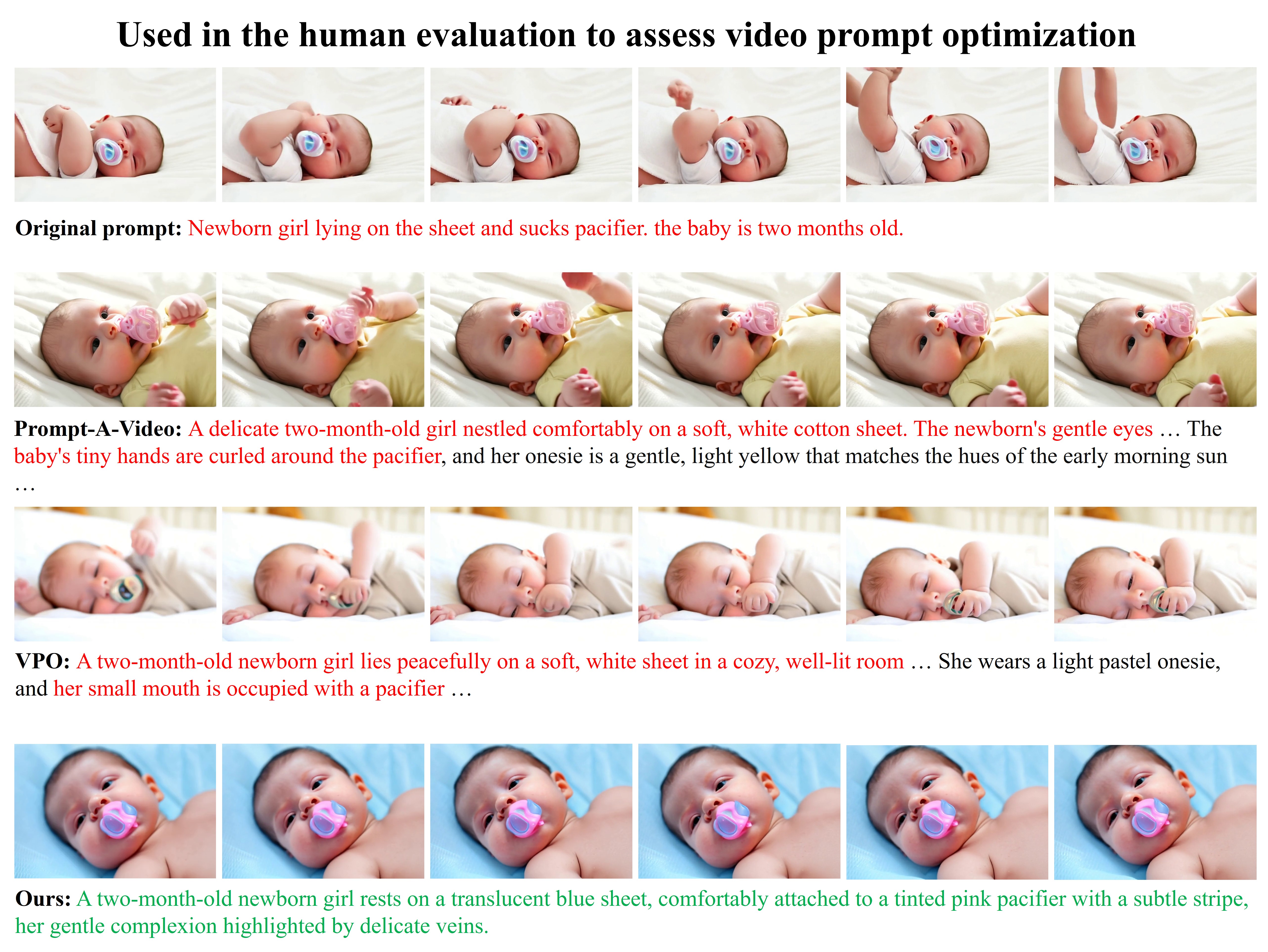}
    \caption{Video prompt optimization examples used in human evaluation.}
    \label{fig:sup_example15}
\end{figure*}
\clearpage

\begin{figure*}
    \centering
    \includegraphics[width=\textwidth]{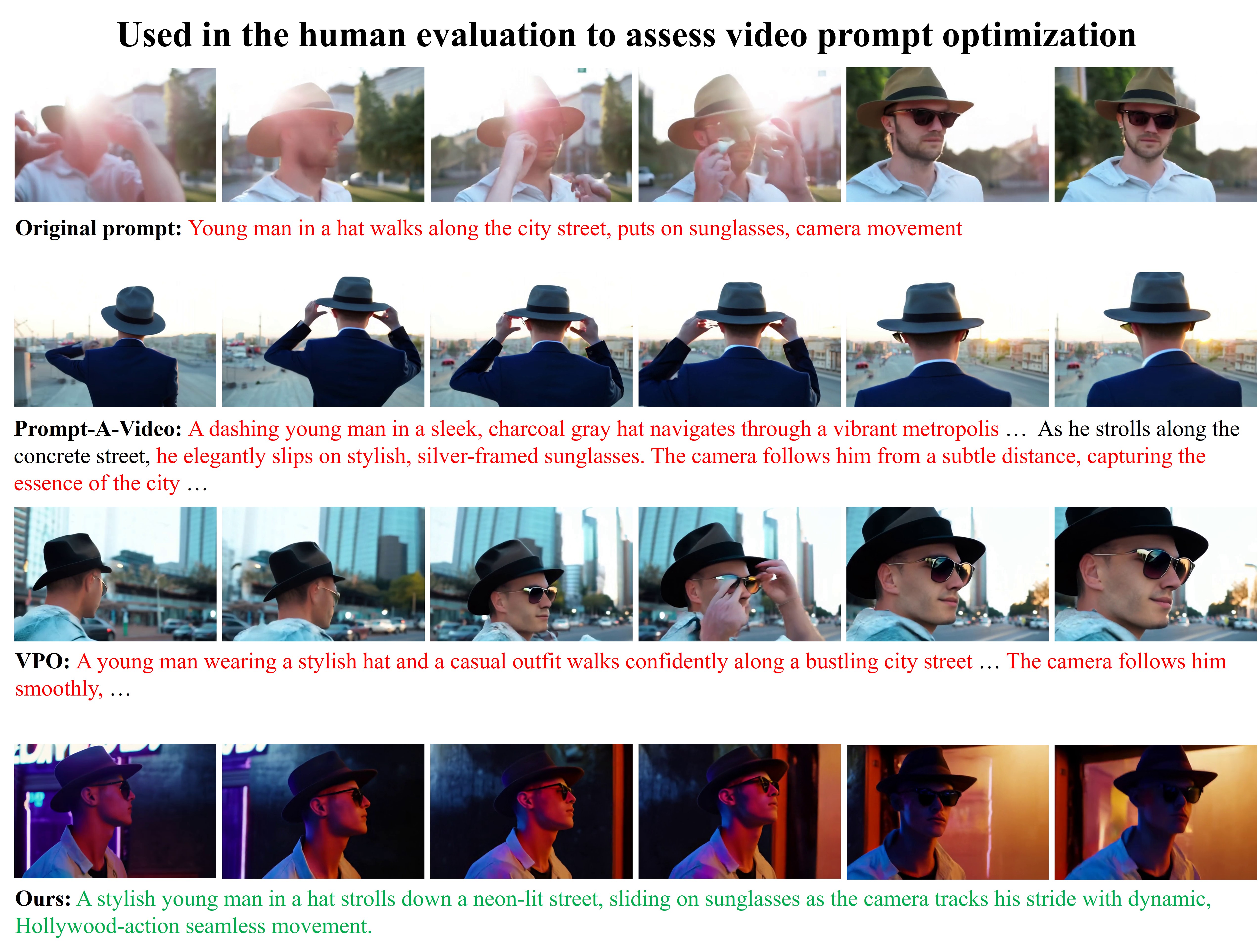}
    \caption{Video prompt optimization examples used in human evaluation.}
    \label{fig:sup_example16}
\end{figure*}
\clearpage

\begin{figure*}
    \centering
    \includegraphics[width=\textwidth]{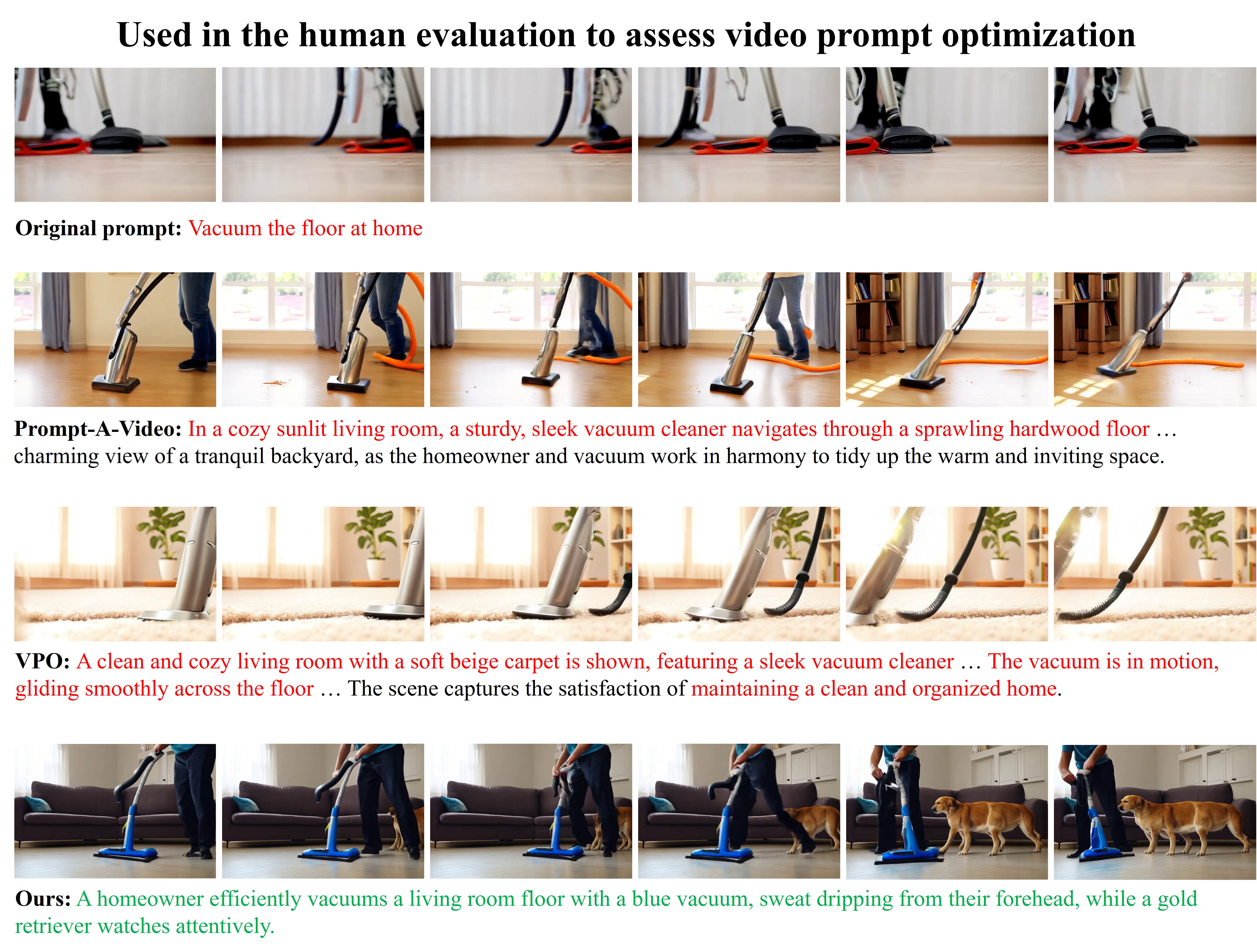}
    \caption{Video prompt optimization examples used in human evaluation.}
    \label{fig:sup_example17}
\end{figure*}
\clearpage

\end{document}